\documentclass[11pt]{article}
\usepackage[letterpaper,margin=1in]{geometry}
\usepackage[T1]{fontenc}
\usepackage{newtxtext,newtxmath}
\usepackage{amsmath}
\usepackage{microtype,booktabs,graphicx,enumitem,array}
\usepackage[super,sort&compress,comma]{natbib}
\usepackage[labelfont=bf,labelsep=period,font=small,skip=6pt]{caption}
\usepackage{xcolor}
\usepackage{tikz}
\usetikzlibrary{arrows.meta,calc}
\usepackage{setspace}
\usepackage[mathlines,switch]{lineno}
\usepackage{xr-hyper}%
\usepackage[hidelinks]{hyperref}
\definecolor{inkblue}{RGB}{24,61,92}
\definecolor{quiet}{RGB}{236,234,228}
\definecolor{cpblue}{HTML}{2A78D6}
\definecolor{cporange}{HTML}{EB6834}
\definecolor{cpaqua}{HTML}{1BAF7A}
\definecolor{cpink2}{HTML}{52514E}
\definecolor{cprule}{HTML}{C9C8C2}
\graphicspath{{figures/}}
\newcommand{\cpyes}{\textcolor{cpblue}{\checkmark}}
\newcommand{\cppart}{\textcolor{cporange}{$\sim$}}
\newcommand{\cpno}{\textcolor{cpink2!70}{$\times$}}
\newcommand{\cpcap}[1]{\textbf{#1}}%

\setlist{itemsep=2pt,topsep=4pt}

\newcounter{edtable}\newcounter{edfigure}
\newenvironment{edtable}[1][t]{\begin{table}[#1]\refstepcounter{edtable}\addtocounter{table}{-1}}{\end{table}}
\newenvironment{edfigure}[1][t]{\begin{figure}[#1]\refstepcounter{edfigure}\addtocounter{figure}{-1}}{\end{figure}}

\title{\textbf{CircuitPERTURB: certifying circuit claims in LLMs beyond their prompt set}}
\author{Lang Liu$^{1,2}$, Minghui Lu$^{3,4}$ and Xin Heng$^{5,*}$\\[6pt]
\small $^1$School of Optoelectronic Information and Physical Science, Jiangnan University, Wuxi, 214122, China.\\
\small $^2$Jiangnan Institute for Advanced Study in Wuxi Liangxi, Wuxi, 214021, China.\\
\small $^3$National Laboratory of Solid State Microstructures, Nanjing University, Nanjing, 210093, China.\\
\small $^4$School of Advanced Manufacturing Engineering, Nanjing University, Suzhou, 215163, China.\\
\small $^5$Tote AI, Redwood City, CA, 94063, United States.\\
\small $^*$Corresponding author: xin@tote.ai}
\date{}

\begin{document}
\maketitle
\onehalfspacing
\begin{abstract}
\noindent Mechanistic interpretability explains LLM behavior through circuit claims, such as ``attention head 9.9 matters more than head 10.0''. Existing techniques give each component one importance score, measured on one prompt set. Yet on an LLM's real traffic, a different component can matter more. CircuitPERTURB checks a claim on every traffic mix the request logs allow. It certifies the claim, or abstains and names what to log next. With perturbation theory from quantum physics, it predicts how the pairing of clean and corrupted prompts changes a component's importance. At 7 billion parameters, its median error is 0.2--3\%. We run 19 studies on dense and mixture-of-experts LLMs and vision transformers, with random, adversarial and real ChatGPT task mixes. On random and single-task mixes, activation and attribution patching name the wrong component in 16--75\% of cases. Overall, CircuitPERTURB answers 87\% of checkable cases, and only 0.3\% are wrong.
\end{abstract}

Mechanistic interpretability explains a model's behavior through its internal components. Its standard tool is activation patching\citep{meng2022,wang2023}. In the classic example, GPT-2 Small\citep{radford2019} reads the clean prompt ``When John and Mary went to the store, John gave a bottle to'' and answers ``Mary''. In a corrupted prompt, Alice takes Mary's place. To score attention head 9.9 (layer 9, head 9), one runs the model on the corrupted prompt with head 9.9's output copied in from the clean prompt. The share of the answer ``Mary'' that comes back is head 9.9's effect (Fig.~\ref{fig:running}a). Averaged over a prompt set, it is head 9.9's importance score. Comparing two heads' scores gives a circuit claim, such as ``name mover 9.9 matters more than name mover 10.0''\citep{wang2023}. Name movers copy a name into the answer. Teams use such claims to decide which component to monitor, edit or steer.

An importance score is an average over prompts. So a circuit claim depends on which prompts are in that average. Three things can each reverse which component matters more (Fig.~\ref{fig:running}b): the mix of requests (Example A: head 9.9 against MLP~9), the pairing of clean and corrupted prompts (Example B: name movers 9.9 and 10.0) and the names in the prompts (Pythia-1.4B\citep{biderman2023}: name movers 17.7 and 14.6). Activation patching ``is always based on prompt distributions''\citep{heimersheim2024}, so it says nothing about model behavior outside them. Yet a deployed LLM answers real users, whose requests differ from the prompt set. Confidentiality rules keep those requests private. The provider's logs show only how many requests of each type arrive, not details that can flip a claim, such as how many requests open with an extra sentence (a preamble).

Existing techniques answer the estimation problem well: how much does a component matter on the prompts it was studied on (Table~\ref{tab:compare}, E1)? Attribution patching and EAP-IG approximate patching with gradients\citep{nanda2023attribution,hanna2024}. CIF (certified interventional fidelity) adds a statistical guarantee\citep{asiaee2026}. A deployed model raises a second problem, identification: given only the logs, does a claim still hold on traffic that nobody patched\citep{manski2003}? No existing technique answers it. Certified circuits come closest, covering small edits of their dataset\citep{anani2026} (Table~\ref{tab:compare}, I1).

Here we introduce CircuitPERTURB, to our knowledge the first framework that certifies circuit claims across prompt distributions. It applies perturbation theory from quantum physics: it starts from the claim measured on the prompt set and computes or bounds how each of the three changes shifts it. For a change of traffic, first-order perturbation theory is exact, because an importance score is an average over request types, weighted by how often each arrives. So CircuitPERTURB can compute the smallest and largest difference between two components' importance scores over every traffic mix the logs allow (Fig.~\ref{fig:running}c). If the difference keeps one sign, it certifies which component matters more. Otherwise it abstains (declines to answer) and names the statistic to log next. For new names, it widens this range by a name margin, measured on other names. A change inside the network, such as copying in a different clean prompt, is not linear. There, CircuitPERTURB expands the activation patch as a perturbation series. Its first-order term is attribution patching\citep{nanda2023attribution}, and the second-order term adds the interactions that attribution patching ``will neglect.'' Summed over pairs, the series predicts how the pairing changes a component's importance score.

CircuitPERTURB is tested in 19 preregistered studies and audits on 14 pretrained networks. They span GPT-2, Pythia, Qwen2.5, two mixture-of-experts (MoE) LLMs and CLIP vision transformers, under random, adversarial and real ChatGPT task mixes (Extended Data Table~\ref{tab:studies}). On random and single-task mixes, the ranking that activation and attribution patching read off the prompt set is wrong on 16--75\% of cases. Over all settings, CircuitPERTURB answers 87\% of checkable cases, those whose true ranking an audit on fresh prompts can decide, and 0.3\% of its answers are wrong (Fig.~\ref{fig:scorecard}; Supplementary Section~S4). We also discover a smart heuristic, Log Reweighting: reweight the measured effects by the logged shares (Table~\ref{tab:compare}, E3). It is rarely wrong, but it cannot tell when. Given the same counts, CircuitPERTURB abstains on every case where Log Reweighting is wrong.

\begin{table}[t]\centering\footnotesize\setlength{\tabcolsep}{2pt}\setlength{\aboverulesep}{0pt}\setlength{\belowrulesep}{0pt}\renewcommand{\arraystretch}{1.25}
\caption{\textbf{Existing methods measure how much a component matters on the prompts studied. CircuitPERTURB also tells whether a circuit claim holds beyond them.} Rows are capabilities, coded E (estimation), I (identification) and D (diagnosis of pairing effects, and cost); the main text cites each code. Existing methods were built for estimation (E rows). \cpyes\ yes, \cppart\ partly, \cpno\ no. E2 counts a confidence interval or sequence, or a certified bound, on the patched prompts. CircuitPERTURB's guarantees beyond the patched prompts assume that each per-category effect carries over to new prompts within a measured margin: the shift margin, or for new names the name margin. Each of its \cpyes\ in I1--I6 rests on Supplementary Propositions: I1, 1, 5 and 6; I2, 5 with the name margin; I3, 3, with logged requests drawn independently; I4, 2 and the pairing linear program; I5, 1, with exact shares and effects; I6, 4, which ranks a given menu of statistics. Partly: attribution patching (to first order) and EAP-IG (along a path between the two prompts) compute each patch's effect from gradients, but they have not been used to predict pairing effects. Certified circuits cover only datasets within an edit radius. Pairing ranges cover only pairings of prompts already patched. $^\ddagger$Log Reweighting, introduced here, is CircuitPERTURB's point estimate without its guarantee. It weights the per-category effects by the logged shares. Where the logs do not record the shares within a category, such as how many name requests carry a preamble, it uses the prompt set's equal shares.}\label{tab:compare}
\begin{tabular}{@{}l@{\hspace{0.3em}}lcccccc|cc@{}}\toprule
\rule{0pt}{8.6ex} & & \shortstack{Activation\\patching\citep{wang2023,heimersheim2024}} & \shortstack{Attribution\\patching\citep{nanda2023attribution}} & EAP-IG\citep{hanna2024} & CIF\citep{asiaee2026} & \shortstack{Certified\\circuits\citep{anani2026,zhang2026}} & \shortstack{Pairing\\ranges\citep{nakhwa2026}} & \shortstack{Log\\Reweight-\\ing$^\ddagger$} & \shortstack{Circuit-\\PERTURB} \\\midrule
\multicolumn{8}{@{}l|}{\emph{Estimation}} & & \\
\cpcap{E1} & Effect on patched prompts & \cpyes & \cppart & \cppart & \cpyes & \cpyes & \cpyes & \cpyes & \cpyes \\
\cpcap{E2} & Guarantee on patched prompts & \cppart & \cpno & \cpno & \cpyes & \cppart & \cpno & \cpno & \cpyes \\
\cpcap{E3} & Estimate for unpatched traffic & \cpno & \cpno & \cpno & \cpno & \cppart & \cpno & \cpyes & \cpyes \\\midrule
\multicolumn{8}{@{}l|}{\emph{Identification: what holds beyond the patched prompts}} & & \\
\cpcap{I1} & Guarantee for unpatched traffic & \cpno & \cpno & \cpno & \cpno & \cppart & \cpno & \cpno & \cpyes \\
\cpcap{I2} & Guarantee on new names & \cpno & \cpno & \cpno & \cpno & \cppart & \cpno & \cpno & \cpyes \\
\cpcap{I3} & Certificate from logged counts only & \cpno & \cpno & \cpno & \cpno & \cpno & \cpno & \cpno & \cpyes \\
\cpcap{I4} & Covers every clean--corrupted pairing & \cpno & \cpno & \cpno & \cpno & \cpno & \cpyes & \cpno & \cpyes \\
\cpcap{I5} & Proves when the logs cannot decide & \cpno & \cpno & \cpno & \cpno & \cpno & \cppart & \cpno & \cpyes \\
\cpcap{I6} & Names the next statistic to log & \cpno & \cpno & \cpno & \cpno & \cpno & \cpno & \cpno & \cpyes \\\midrule
\multicolumn{8}{@{}l|}{\emph{Diagnosis and cost}} & & \\
\cpcap{D1} & Pairing effects from gradients & \cpno & \cppart & \cppart & \cpno & \cpno & \cpno & \cpno & \cpyes \\
\cpcap{D2} & Pairing effect sizes to second order & \cpno & \cpno & \cppart & \cpno & \cpno & \cpno & \cpno & \cpyes \\
\cpcap{D3} & No forward pass on new deployments & \cpno & \cpno & \cpno & \cpno & \cppart & \cppart & \cpyes & \cpyes \\
\bottomrule\end{tabular}
\end{table}

\begin{figure}[tp]
\centering
\begin{tikzpicture}[
  font=\footnotesize,
  ttl/.style={font=\small\bfseries, text=inkblue, anchor=north west, inner sep=0pt},
  prompt/.style={draw=cpink2, fill=white, rounded corners=2pt, line width=0.4pt, font=\footnotesize\itshape, inner sep=3pt, anchor=north west, text width=5.1cm},
  role/.style={font=\footnotesize, text=cpink2, anchor=south west, inner sep=1pt},
  outp/.style={font=\footnotesize, anchor=west, inner sep=1pt, align=left},
  sm/.style={-{Stealth[length=1.5mm]}, draw=cpink2, line width=0.5pt},
]
\node[ttl] at (0,0) {(a) Patching a head in GPT-2};
\node[role] at (0,-0.62) {clean run};
\node[prompt] (d) at (0,-0.64) {When John and Mary went to the store, John gave a bottle to};
\node[role] (rl) at ([yshift=-0.32cm]d.south west) {corrupted run, head 9.9 patched};
\node[prompt] (r) at ([yshift=-0.02cm]rl.south west) {When John and Alice went to the store, John gave a bottle to};
\foreach \n/\o in {d/Mary, r/{Mary, partly}} {
  \draw[sm] (\n.east) -- ++(0.2,0);
  \draw[draw=cpink2, fill=quiet!60, rounded corners=1.5pt, line width=0.4pt] ($(\n.east)+(0.22,0.25)$) rectangle ($(\n.east)+(1.0,-0.25)$);
  \node[circle, fill=cpblue, minimum size=2.2mm, inner sep=0pt] at ($(\n.east)+(0.61,0)$) {};
  \draw[sm] ($(\n.east)+(1.02,0)$) -- ++(0.2,0);
  \node[outp] at ($(\n.east)+(1.24,0)$) {\o};
}
\draw[-{Stealth[length=2mm]}, line width=1pt, draw=cpblue] ($(d.east)+(0.61,-0.13)$) -- ($(r.east)+(0.61,0.13)$);
\node[text=cpblue, anchor=west, inner sep=1pt] at ($(d.east)!0.5!(r.east)+(0.7,0)$) {head 9.9};

\node[ttl] at (9.15,0) {(b) Three things flip which one matters more};
\node[anchor=north west, inner sep=0pt] at (9.15,-0.42) {%
\renewcommand{\arraystretch}{1.1}\setlength{\tabcolsep}{4pt}%
\begin{tabular}{@{}l r@{}}
\multicolumn{2}{@{}l}{\textbf{Example A: the mix of requests}\enspace 9.9 minus MLP~9}\\
\multicolumn{2}{@{}l}{\quad\textcolor{cpink2}{on each kind of request users send:}}\\
\quad name requests & \textcolor{cpblue}{$+0.46$}\\
\quad number requests & \textcolor{cporange}{$-0.59$}\\[2pt]
\multicolumn{2}{@{}l}{\textbf{Example B: the pairing}\enspace 9.9 minus 10.0}\\
\multicolumn{2}{@{}l}{\quad\textcolor{cpink2}{pairing of clean and corrupted prompts:}}\\
\quad its own clean prompt & \textcolor{cpblue}{$+0.33$ to $+0.36$}\\
\quad random pairs & \textcolor{cpblue}{$+0.03$ to $+0.04$}\\
\quad the worst pairing & \textcolor{cporange}{down to $-0.07$}\\[2pt]
\multicolumn{2}{@{}l}{\textbf{The names}\enspace Pythia-1.4B, 17.7 minus 14.6}\\
\quad Mary as the answer & \textcolor{cpblue}{$+0.57$}\\
\quad the other 12 names & \textcolor{cporange}{$-0.22$ to $+0.01$}\\
\end{tabular}};
\end{tikzpicture}

\vspace{8pt}
\begin{tikzpicture}[
  font=\footnotesize,
  panel/.style={draw=cprule, rounded corners=3pt, fill=quiet!40, line width=0.5pt},
  ttl/.style={font=\footnotesize\bfseries, text=inkblue, anchor=north west, inner sep=0pt},
  arr/.style={-{Stealth[length=2.2mm,width=2mm]}, line width=1pt, draw=inkblue},
  note/.style={font=\footnotesize, text=cpink2, align=center, inner sep=1pt},
  layer/.style={draw=cpink2, fill=white, rounded corners=1.5pt, line width=0.4pt},
  head/.style={circle, draw=cpink2, fill=white, minimum size=2.3mm, inner sep=0pt, line width=0.4pt},
  answer/.style={draw=#1, line width=0.8pt, rounded corners=2pt, fill=white, text width=3.15cm, align=left, inner sep=3pt, font=\footnotesize, anchor=north west},
]
\node[font=\small\bfseries, text=inkblue, anchor=south west, inner sep=0pt] at (0,0.15) {(c) How CircuitPERTURB checks a claim};
\foreach \x in {0,3.85,7.7,11.55} {\draw[panel] (\x,0) rectangle ++(3.5,-4.0);}
\node[ttl] at (0.16,-0.18) {1\enspace Measure once};
\node[ttl] at (4.01,-0.18) {2\enspace Read the logs};
\node[ttl] at (7.86,-0.18) {3\enspace Bound the claim};
\node[ttl] at (11.71,-0.18) {4\enspace Three answers};
\foreach \x in {3.52,7.37,11.22} {\draw[arr] (\x,-2.0) -- ++(0.31,0);}

\foreach \y in {-0.72,-1.22,-1.72,-2.22} {\draw[layer] (0.42,\y) rectangle ++(1.26,-0.38);}
\node[note, rotate=90] at (0.15,-1.45) {LLM layers};
\foreach \hx in {0.67,1.05,1.43} {\node[head] at (\hx,-1.41) {}; \node[head] at (\hx,-1.91) {};}
\node[head, fill=cpblue, draw=cpblue] at (1.05,-1.41) {};
\node[draw=cporange, fill=cporange, rounded corners=0.5pt, minimum width=3mm, minimum height=2.6mm, inner sep=0pt] at (1.43,-1.41) {};
\node[anchor=west, inner sep=0pt] at (0.36,-2.88) {\textcolor{cpblue}{$\bullet$}\,9.9\enspace\textcolor{cporange}{\rule{1.5mm}{1.5mm}}\,MLP~9};
\draw[-{Stealth[length=1.6mm]}, draw=cpink2, line width=0.6pt] (1.74,-1.66) -- (2.04,-1.66);
\foreach \r/\c/\v in {0/0/55,0/1/30,1/0/40,1/1/75} {\fill[cpblue!\v] (2.1+\c*0.58,-1.08-\r*0.58) rectangle ++(0.54,-0.54);}
\node[note] at (2.66,-0.86) {effects};
\node[note, text width=3.2cm] at (1.75,-3.55) {patch each component once per category};

\fill[cpblue] (4.3,-0.8) rectangle (4.85,-1.95);
\fill[cporange] (4.3,-1.95) rectangle (4.85,-2.75);
\fill[cpaqua] (4.3,-2.75) rectangle (4.85,-3.1);
\draw[cpink2, line width=0.4pt] (4.3,-0.8) rectangle (4.85,-3.1);
\node[note, anchor=west] at (4.95,-1.38) {name requests};
\node[note, anchor=west] at (4.95,-2.35) {number requests};
\node[note, anchor=west] at (4.95,-2.93) {copy requests};
\node[note, text width=3.2cm] at (5.6,-3.58) {logged counts; no new patching};

\node[note, text width=3.2cm] at (9.45,-0.98) {range over every mix the logs allow};
\draw[cpink2, line width=0.6pt] (7.9,-1.85) -- (11.0,-1.85);
\draw[cpink2, line width=0.6pt] (7.9,-2.6) -- (11.0,-2.6);
\draw[cpink2, dashed, line width=0.6pt] (8.65,-1.5) -- (8.65,-2.78);
\node[note] at (8.65,-2.95) {0};
\draw[cpblue, line width=3.2pt, line cap=round] (9.2,-1.85) -- (10.55,-1.85);
\node[text=cpblue, anchor=south] at (9.88,-1.75) {certified};
\draw[cpink2!70, line width=3.2pt, line cap=round] (8.2,-2.6) -- (9.75,-2.6);
\node[text=cpink2, anchor=south] at (9.65,-2.5) {abstain};
\node[note, text width=3.2cm] at (9.45,-3.6) {each bound is a linear program};

\node[answer=cpblue] (a1) at (11.62,-0.6) {\textbf{\textcolor{cpblue}{\checkmark\ Certified:}} holds for every allowed mix};
\node[answer=cporange] (a2) at ([yshift=-0.12cm]a1.south west) {\textbf{\textcolor{cporange}{Log next:}} the statistic that narrows the range};
\node[answer=cpink2] (a3) at ([yshift=-0.12cm]a2.south west) {\textbf{Abstain:} these logs do not decide the claim};
\end{tikzpicture}
\caption{\textbf{Circuit claims depend on their prompt distribution, and CircuitPERTURB finds what the logs guarantee.} \textbf{a}, Activation patching in GPT-2 Small: the output of head 9.9 (layer 9, head 9) on the clean prompt is copied into a run on a corrupted prompt, and part of the answer ``Mary'' comes back. The share that comes back is the head's effect on this prompt; averaged over a prompt set, it is the head's importance score. \textbf{b}, Three things that can flip which component matters more. Each number is the first component's importance score minus the second's, so a positive number means that the first component matters more. Example A, the mix (how common each kind of request is): head 9.9 against MLP~9, on name requests and on number requests. Example B, the pairing (which clean prompt is copied into which corrupted run): name movers 9.9 and 10.0 under three pairings (each prompt's own, random, and the pairing least favorable to head 9.9); each range spans the four prompt categories. Names (who fills the prompts): Pythia-1.4B's name movers 17.7 and 14.6, with Mary as the answer and with each of the other 12 names studied. \textbf{c}, The four steps of CircuitPERTURB. Two linear programs give the smallest and largest difference over every mix that fits the logs, with each per-category effect widened by a shift margin measured on a second prompt pool. If this range lies on one side of zero, CircuitPERTURB certifies the ranking. Otherwise it abstains and names, from a menu of statistics, the one to log next. With exact shares and effects, a range that straddles zero proves that the logs cannot decide; with measured effects, it means that the evidence does not yet decide the ranking.}\label{fig:running}\label{fig:overview}
\end{figure}
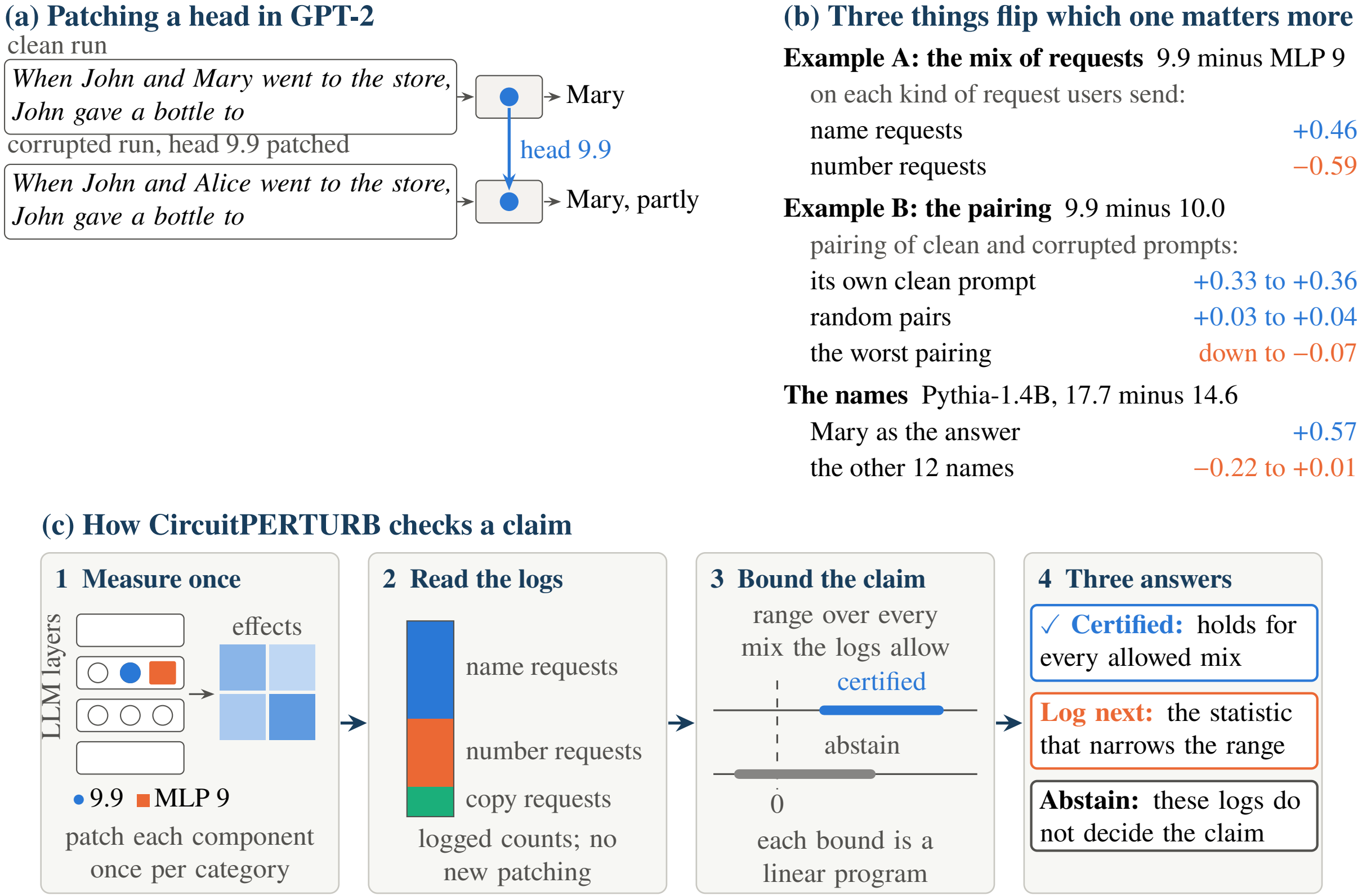

\section*{Results}

\subsection*{Circuit claims depend on traffic, pairing and names}

We reuse the published prompts, components and patching methods, and measure everything ourselves (Methods). Head 9.9 matters more than MLP~9 on name requests, and MLP~9 matters more on number requests (Example A). Head 9.9 comes from Wang et al.'s indirect-object circuit\citep{wang2023}, MLP~9 from Hanna et al.'s greater-than circuit\citep{hanna2023}. A team that can monitor or edit only one component must compare components across circuits in this way. We measured both on name requests (like the John and Mary prompt), number requests (Hanna et al.'s, such as ``The war lasted from the year 1732 to the year 17'') and copy requests (a list of words, repeated\citep{olsson2022}). Each type comes with and without a one-sentence preamble, giving six prompt categories of 300 prompts each (Fig.~\ref{fig:running}b). The preamble raises MLP~9's effect relative to head 9.9's. Suppose half the requests carry the preamble. Then head 9.9 matters more once name requests pass 56\% of the name and number requests (Fig.~\ref{fig:mixed}a). The prompt set itself sits at 50\%, so a team that measures only on it reports MLP~9.

How clean and corrupted prompts are paired can reverse which of name movers 9.9 and 10.0 matters more (Example B). In four categories of Wang et al.'s prompts (a short or long opening, with ``gave'' or ``handed''), we patched each head for every pair of 24 clean and 24 corrupted prompts. In the standard design, each corrupted prompt receives the clean prompt it was made from, and head 9.9's effect exceeds head 10.0's by 0.33--0.36. With random pairs, the difference shrinks tenfold, to 0.03--0.04. Under the pairing least favorable to head 9.9, head 10.0 matters more in every category (Fig.~\ref{fig:gpt2-pert}a; Extended Data Table~\ref{tab:ed-pairing}a). So in interpretability's classic circuit, which head matters more depends on a design choice. EAP-IG\citep{hanna2024} flips too: it favors head 9.9 with the standard pairs and head 10.0 with random ones.

The names in the prompts can decide on their own which name mover matters more. On Pythia-1.4B, published role tests find name movers 17.7 and 14.6\citep{tigges2024,gould2023}. With Example B's design on prompts built from 13 names, head 17.7 matters more on every mix. On new names, head 14.6 matters more on two of the three mixes audited. One name causes the reversal. When Mary is the answer, head 17.7's effect is 0.57 higher than head 14.6's. For the other 12 names, the difference lies between $-0.22$ and $+0.01$.

\subsection*{CircuitPERTURB certifies circuit claims from the logs}

\begin{figure}[tp]\centering\includegraphics[width=\linewidth]{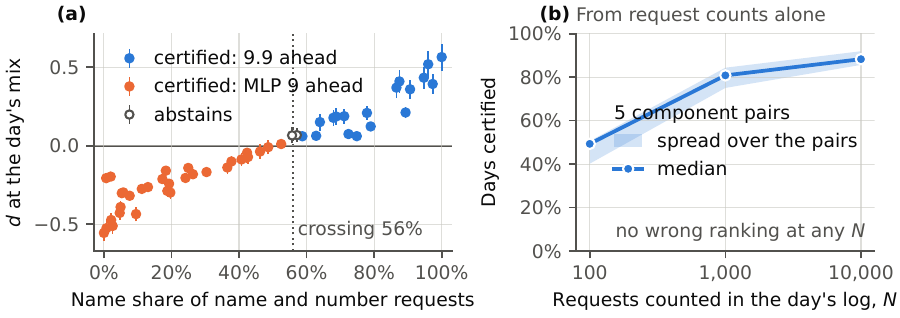}
\caption{\textbf{Example A: which component matters more depends on the mix of requests, and the certificate tracks the change.} GPT-2 Small, head 9.9 against MLP~9, over 53 days, in the prompt set's wording. $d$ is head 9.9's importance score minus MLP~9's. \textbf{a}, Each point is one day, placed by its share of name requests among name and number requests. Copy requests barely change $d$, so the copy-only day is not shown. Height: $d$ measured afterward on the audit pool's new prompts at the day's mix, with its 99\% confidence interval. Color: CircuitPERTURB's answer, computed beforehand from the day's logged task and preamble shares, with no forward pass on the day's prompts. Blue: $L>0$ in equation~\eqref{eq:cert}, so head 9.9 is certified to matter more. Orange: $U<0$, so MLP~9 is certified. Open: the range contains zero, so CircuitPERTURB abstains. Dotted line: the crossing that the prompt set predicts. \textbf{b}, Certificates from logged request counts alone. Line: the median, over the five selected component pairs, of the share of simulated logs that certify, averaged over 50 random days. Band: the spread between the pairs, not an error bar. Details: Supplementary Sections~S1.2, S3.4 and~S1.7.}\label{fig:mixed}
\end{figure}

CircuitPERTURB certifies a circuit claim without rerunning any user prompt (Table~\ref{tab:compare}, D3). It measures each component's effect once per prompt category $\omega$ of the prompt set. For a claim that compares components A and B, let $d(\omega)$ be A's per-category effect minus B's; a positive $d$ means that A matters more. If a share $q_\omega$ of a deployment's traffic falls in category $\omega$, then $d$ on that traffic is the share-weighted average
\begin{equation}\label{eq:mix}
d(q)=\sum_{\omega}q_\omega\,d(\omega)=d^{\top}q .
\end{equation}
Take Example A on one day, when the logs count 34.3\% name, 24.1\% number and 41.6\% copy requests but do not record which requests carry the preamble. Think of three sliders, one per request type, each running from no preamble to all preamble. Each setting is a traffic mix the logs allow, and together they fill a box. In general, the traffic mixes the logs allow form a polytope, $\mathcal Q=\{q\ge0:\ Aq=b\}$: a region with flat sides and corners, such as a triangle or a box. Each row of $Aq=b$ is one number the logs record. Because $d(q)$ is a weighted average, its smallest and largest values are reached at corners. On this day, $d$ is $-0.023$ when every request carries the preamble and $+0.058$ when none does. CircuitPERTURB finds the two ends with two linear programs (Supplementary Propositions~1 and~5):
\begin{equation}\label{eq:cert}
L=\min_{q\in\mathcal Q}\,\underline d^{\top}q,\qquad U=\max_{q\in\mathcal Q}\,\overline d^{\top}q .
\end{equation}
Here $\underline d(\omega)$ and $\overline d(\omega)$ are $d(\omega)$ minus and plus a shift margin. The margin allows for a category's effect changing on new prompts, and it is measured on a second prompt pool before any audit (Methods). If $L>0$, CircuitPERTURB certifies that A matters more. If $U<0$, it certifies that B does. Otherwise it abstains (Fig.~\ref{fig:mixed}a). With exact effects, $[L,U]$ is the claim's partial identification region\citep{manski2003}, not an error bar. Patching more prompts does not shrink it. Only logging more statistics, or logging them more precisely, does. The guarantee assumes that no category's effect changes by more than its margin (Supplementary Propositions~5 and~6). Afterward, a shift check flags shifts larger than noise.

CircuitPERTURB also proves when the logs cannot decide (Table~\ref{tab:compare}, I5). When $L<0<U$ with exact shares and effects, the two mixes at the ends of the range both fit everything the logs record, but they rank the components in opposite orders. CircuitPERTURB's evidence planner then ranks the statistics a team could log by how much each narrows $[L,U]$. On the example day, it asks for the preamble shares of name and number requests. An oracle would pick the same two. The oracle is an imagined helper that knows the day's traffic in advance and tries every combination of statistics, so no planner can do better. With the two shares logged, CircuitPERTURB certifies that head 9.9 matters more, and the audit agrees. No other method names the next statistic to log (Table~\ref{tab:compare}, I6).

For Example B, CircuitPERTURB needs only two logged rates, the shares of long openings and of ``handed''. From them it certifies that head 9.9 matters more than head 10.0, and an audit of 160 new prompts agrees (Extended Data Table~\ref{tab:ed-gpt2}b). To our knowledge, this is the first circuit claim in a pretrained language model certified over every traffic mix its logs allow (Table~\ref{tab:compare}, I1).

From logged request counts alone, CircuitPERTURB certifies Example A's five component rankings in 40--51\% of simulated logs of 100 requests and in 86--92\% of logs of 10,000 (Fig.~\ref{fig:mixed}b). No certified ranking is wrong in the prompt set's wording (audit prompts phrased like the prompt set's). No other method can do this (Table~\ref{tab:compare}, I3). In a small trained transformer, counting four prompt properties in 192 sampled prompts certifies which head matters more 15 times as often as ablating the heads on the same prompts (Extended Data Fig.~\ref{fig:ed-finite}). The planner never sees what a deployment's logs leave out. Even so, where a claim needs more statistics, it asks for as few as the oracle on 1,974 of 1,978 small-transformer targets and on 28 of 30 GPT-2 cases (Supplementary Sections~S1.7 and~S3.4).

\subsection*{Perturbation theory predicts how the pairing matters}

An activation patch acts inside the network: every later softmax, MLP and normalization transforms the change before it reaches the answer. The answer is nonlinear in the patch, so we expand it as a perturbation series. Copying a component's activation $H(v)$ from clean prompt $v$ into a run on corrupted prompt $u$ changes it by $\delta_{uv}=H(v)-H(u)$. Let $s(u,H)$ be the score on $u$ when the component carries $H$, here the logit difference between the correct name and the subject. With $g_u=\nabla_H s(u,H(u))$ its gradient and $K_u$ its Hessian at $H(u)$, Taylor's theorem along the patch gives the patch effect
\begin{equation}\label{eq:series}
h(u,v)=s(u,H(v))-s(u,H(u))=g_u^{\top}\delta_{uv}+\tfrac12\,\delta_{uv}^{\top}K_u\,\delta_{uv}+r_3,\qquad |r_3|\le\tfrac{M}{6}\,\|\delta_{uv}\|^{3},
\end{equation}
where $\|\cdot\|$ is the Euclidean norm and $M$ bounds how fast the Hessian changes along the patch (Supplementary equation~(14)). The first-order term is linear response: attribution patching\citep{nanda2023attribution}. The second-order term is the curvature, the patch interacting with itself across the network's nonlinearities. In a deep network, a change $\delta$ at layer $l$ moves the state $x_L$ of the last layer $L$ in two ways:
\begin{equation}\label{eq:layers}
\Delta x_L=J_{L\leftarrow l}\,\delta+\tfrac12\sum_{k=l+1}^{L}J_{L\leftarrow k}\,D^2F_k\bigl[J_{k-1\leftarrow l}\,\delta,\ J_{k-1\leftarrow l}\,\delta\bigr]+O(\|\delta\|^{3}).
\end{equation}
The first term carries $\delta$ straight through the later layers. In the second, $\delta$ bends once, at layer $k$'s nonlinearity. Here $J_{b\leftarrow a}$ is the product of the layer Jacobians from layer $a$ to $b$ along the unpatched run, and $D^2F_k$ is the Hessian of layer $k$'s map $F_k$ (Supplementary Proposition~7). In physics terms, the Jacobian chains are propagators and the layer Hessians are vertices.

With $h_{uv}=h(u,v)$, a pairing interaction $h_{uv}+h_{u'v'}-h_{uv'}-h_{u'v}$ is a difference-in-differences: how much swapping two clean prompts between two corrupted prompts changes their total effect. When every pairing is allowed, the pairing leaves the average effect unchanged if and only if every pairing interaction is zero (Methods), a criterion a concurrent workshop paper also states\citep{nakhwa2026}. Equation~\eqref{eq:series} predicts each pairing interaction from gradients, without patching. When the first-order term is inserted, the terms $g_u^{\top}H(u)$ cancel, leaving
\begin{equation}\label{eq:rect-first}
h_{uv}+h_{u'v'}-h_{uv'}-h_{u'v}\approx(g_u-g_{u'})^\top\bigl(H(v)-H(v')\bigr),
\end{equation}
with a second-order remainder (Methods; Supplementary Proposition~8). As in a scattering experiment\citep{hofstadter1956}, one factor belongs to the system (the corrupted runs' gradients) and one to the probe (the clean activations). Head 9.9 copies the clean prompt's name into the corrupted run. The run uses that name only when it is the run's own answer. So both factors are large, and the pairing matters.

\begin{figure}[tp]\centering\includegraphics[width=\linewidth]{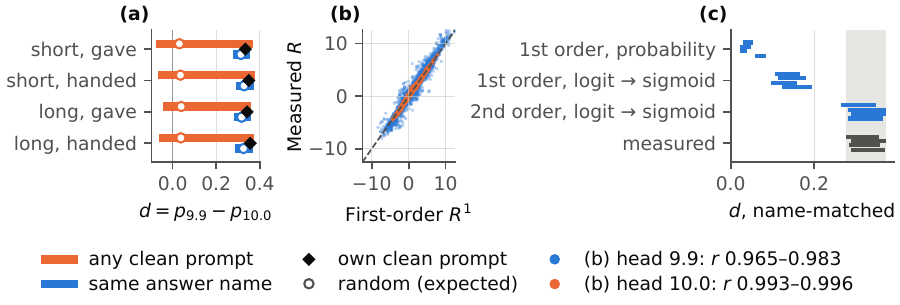}
\caption{\textbf{Example B: perturbation theory explains when the pairing changes the heads' ranking.} GPT-2 Small, name movers 9.9 and 10.0. $d=p_{9.9}-p_{10.0}$, where $p$ is the probability that the model picks the correct name rather than the subject's name after patching: the sigmoid of the logit difference. \textbf{a}, The range of $d$ over every pairing of clean and corrupted prompts. Each category has two bars, one per rule: a corrupted prompt may receive any clean prompt of its template, or only one with its own answer name. Diamonds: each corrupted prompt with its own clean prompt. Circles: the expected $d$ when each corrupted prompt receives an allowed clean prompt at random. \textbf{b}, Measured pairing interactions $R$ against the first-order prediction of equation~\eqref{eq:rect-first}, on the logit scale. $R$ is how much the summed effect of two patches changes when two corrupted prompts swap their clean prompts. Each correlation uses all interactions of one head in one category; the plot shows a random 3,000 per head. Dashed line: $y=x$. \textbf{c}, $d$'s range over name-matched pairings on the probability scale, measured and predicted, one bar per category in panel a's order. ``Probability'': the probability expanded directly. ``Logit $\to$ sigmoid'': the logit difference expanded, then passed through the sigmoid. Details: Supplementary Sections~S3.1 and~S2.4.}\label{fig:gpt2-pert}
\end{figure}

On the logit scale, the first-order term tracks all of Example B's pairing interactions, with correlations of 0.965--0.996 by head and category (Fig.~\ref{fig:gpt2-pert}b). Example B has 48 preregistered pairing verdicts, such as whether some pairing reverses the heads' ranking. From gradients alone, CircuitPERTURB reaches all 48 at one-twelfth of the cost of patching every pair. Second order also recovers the size of $d$: expanding the logit difference to second order and then applying the sigmoid, $\sigma\bigl(s(u,H(u))+g_u^{\top}\delta_{uv}+\tfrac12\,\delta_{uv}^{\top}K_u\,\delta_{uv}\bigr)$, reproduces $d$'s measured range over name-matched pairings (Fig.~\ref{fig:gpt2-pert}c).

Second order stays accurate at scale. A preregistered study repeats Example B's measurement on GPT-2 Small and Qwen2.5-Instruct at 0.5B, 1.5B and 7B, with each model's top two name movers by a published role test. On every model, category and head, second order through the sigmoid predicts the pairing interactions better than attribution patching. On Qwen2.5-7B-Instruct its median error is 0.2--3\%, against 5--26\% (Table~\ref{tab:compare}, D2; Supplementary Section~S2.5). We stop the series at second order for four reasons (Methods). The two main ones are these. First order already reaches every pairing verdict tested. Larger models have not needed a third term: second order's error is smallest at 7B. The certificates never use the series. At an MoE router switch (below), the series fails at every order, but the certificates still hold.

On every model, in every category and on both scores, some pairing reverses which of the top two name movers matters more: 32 cases in all. CircuitPERTURB's first-order range shows the reversal in all 32. Only CircuitPERTURB both covers every clean--corrupted pairing and predicts the pairing's effect from gradients (Table~\ref{tab:compare}, I4 and D1).

\subsection*{Where a prompt-set ranking goes wrong, CircuitPERTURB is right or abstains}

A preregistered comparison ran four existing methods on Example A's five component pairs over 53 days: the prompt-set average (the ranking measured on the prompt set, taken as true every day), CIF's betting confidence sequence\citep{asiaee2026}, attribution patching\citep{nanda2023attribution} and EAP-IG\citep{hanna2024}. They name the wrong component in 38--49\% of their answers. CircuitPERTURB does so in 0--3\% (Extended Data Table~\ref{tab:h2h}). CIF, the only one with a statistical guarantee, is wrong almost as often as the others, because its guarantee covers the prompt set, not the traffic (Table~\ref{tab:compare}, E2). Certified circuits do no better: a circuit\citep{anani2026} certified on prompts with one name order no longer matches the model's accuracy on 89\% of the traffic mixes an audit can decide. CircuitPERTURB answers 42 of these 47 mixes, with no wrong answer (Supplementary Section~S3.5). It also gives no wrong answer under Wang et al.'s attack, which repeats the correct name\citep{wang2023} (Supplementary Section~S3.6).

\subsection*{Dense LLMs, MoE LLMs and vision transformers}

\begin{figure}[tp]\centering\includegraphics[width=.74\linewidth]{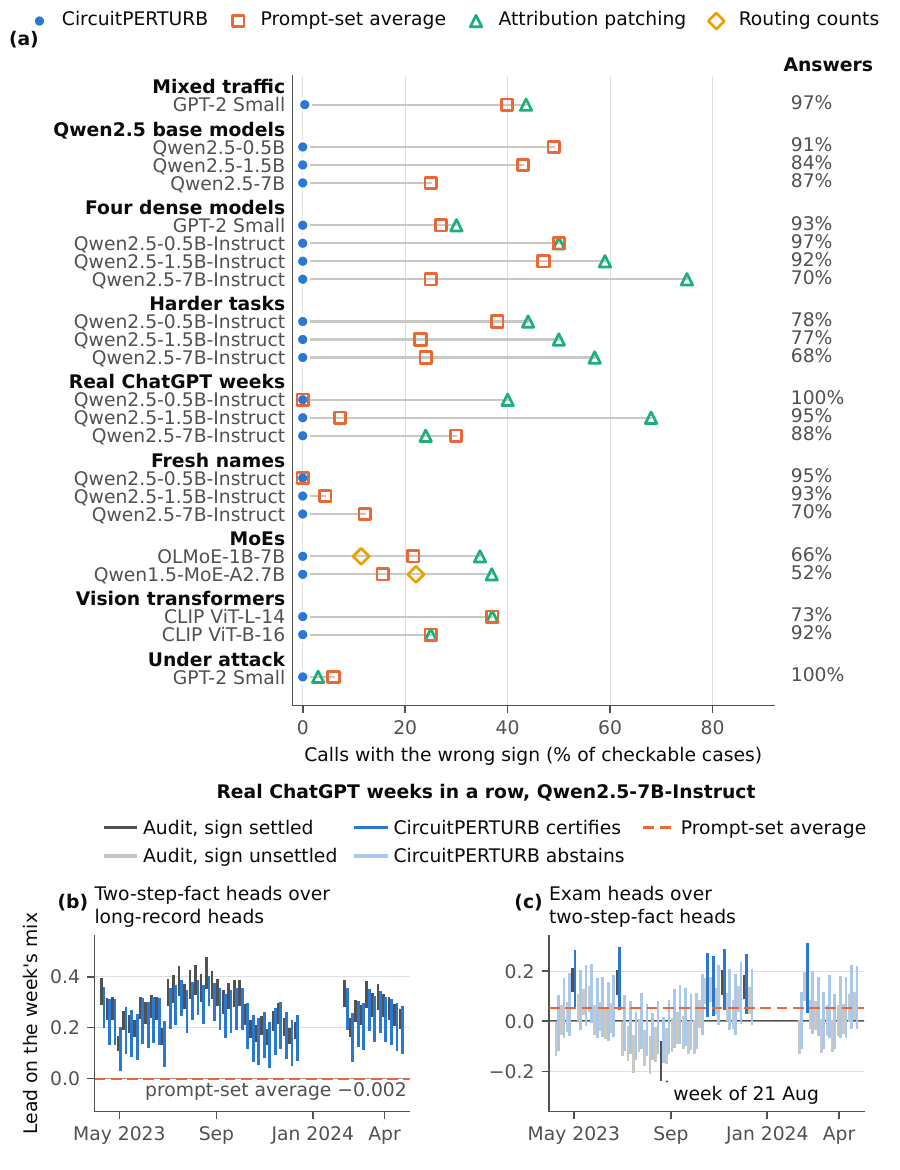}
\caption{\textbf{Where traffic decides which component matters more, today's readings often name the wrong one.} \textbf{a}, One row per setting and model, in the prompt set's wording. Left: the share of checkable cases on which each method names the wrong component. A case is checkable when an audit of fresh prompts decides its sign. Right: the share of checkable cases CircuitPERTURB answers. Existing methods are read off the prompt set; CircuitPERTURB answers each day from its logs. Attribution patching is unclipped, as preregistered. \textbf{b}, \textbf{c}, Two claims on Qwen2.5-7B-Instruct over 47 real ChatGPT weeks. Per week: the audit's 95\% interval (dark when its sign holds over the labels' error range), CircuitPERTURB's certificate (blue: certifies; pale: abstains) and the prompt-set average (dashed). Values and definitions: Extended Data Table~\ref{tab:scale}.}\label{fig:scorecard}
\end{figure}

In the prompt set's wording, CircuitPERTURB is wrong on at most 0.4\% of cases, and Log Reweighting on at most 1.8\% (Fig.~\ref{fig:scorecard}). On mixed traffic in this wording, no certificate is wrong on Pythia or on base and instruction-tuned Qwen2.5\citep{qwen2024}, while the prompt-set average is wrong on a quarter to a half of the Qwen2.5 cases (Fig.~\ref{fig:scorecard}; Extended Data Table~\ref{tab:ed-qwen}). On harder tasks, such as exam questions\citep{hendrycks2021} and two-step facts\citep{yang2024}, CircuitPERTURB is never wrong, while attribution patching is wrong on more than half of the cases at 7B (Extended Data Table~\ref{tab:ed-s12comp}). On 47 weeks of real ChatGPT traffic (the public WildChat log\citep{zhao2024wildchat}, labeled by task), CircuitPERTURB is never wrong at any size and answers 88--100\% of the claim-weeks (one claim in one week) the audit can decide. At 7B, the prompt-set average is wrong on 30\% of them (Extended Data Table~\ref{tab:ed-real}; Fig.~\ref{fig:scorecard}b,c).

In an MoE LLM, a router sends each token to a few of many experts. CircuitPERTURB gives the first certificates for expert claims across text domains: which of two experts matters more. The usual reading of an expert's role counts how often the router picks it\citep{muennighoff2024olmoe}. In OLMoE-1B-7B and Qwen1.5-MoE-A2.7B\citep{qwen2024moe}, which expert matters more depends on the domain. At OLMoE's layer 15, removing expert 17 costs more next-token log-probability than removing expert 57 on arXiv papers, and less on Wikipedia. CircuitPERTURB is never wrong on the 550 checkable cases. When the logs record all five text domains, CircuitPERTURB answers 66\% of cases on OLMoE and 52\% on Qwen1.5-MoE. Our preregistered log recorded only two shares, technical and general text, so it cannot tell which days are Wikipedia-heavy. With this log, CircuitPERTURB answers 9\% and 2\%. Routing counts, the prompt-set average and attribution patching are wrong on 11--37\% (Extended Data Table~\ref{tab:ed-moe}).

Attribution patching is first-order perturbation theory, and knocking out an expert breaks it in two ways. First, a gradient sees only the experts that a token already uses. Removing an expert hands its tokens to the next experts in line. Zeroing an expert keeps its own layer's routing. But read depth as time, as in time-dependent perturbation theory: every later router is a step at which a token can switch to other experts. At a switch the output can jump, and a gradient cannot see a jump. Second, knocking out an expert is a large change: at the last layer, where no router follows, first order's error on single experts is 60--75\% of the exact effect. CircuitPERTURB's certificates are not affected: they use each expert's measured effect, switches included, and equation~\eqref{eq:mix} holds for any network (Supplementary Section~S3.14).

CircuitPERTURB also works unchanged on vision transformers: in CLIP's ViT-L-14 and ViT-B-16\citep{radford2021,cherti2023}, which of two heads, head groups or MLPs matters more depends on the question asked about an image. On synthetic images and public image sets, it is never wrong, while the image-set average is wrong on 37\% and 25\% of checkable cases (Extended Data Table~\ref{tab:ed-vision}).

\subsection*{Name-mover claims are certified on new names}

CircuitPERTURB certifies name-mover claims on names it has never seen (Table~\ref{tab:compare}, I2). The one-name problem of Pythia's head 17.7 also appears on Qwen2.5-Instruct. Certified on 14 names without a name margin, 14 of CircuitPERTURB's own name-mover certificates reverse on new names, 4 at 0.5B and 10 at 7B. At 7B, head 27.21 matters more than head 27.5 on those names only because of one name, Ashley.

Treating names as part of the distribution fixes this: a name margin, measured on a second pool of names, widens each certificate (Methods). A powered, preregistered study at three Qwen2.5-Instruct sizes drew 244 fresh names. Its audit can decide 117 cases. In an exploratory comparison there, certificates built on 14 names without a name margin are wrong on 17. The prompt-set average over 61 names is wrong on 6. Certificates built on 61 names with the margin are right on 102, abstain on 15 and are never wrong on a valid audit (Supplementary Section~S3.11).

\subsection*{Auditing published circuit claims}

We audit five published circuit claims and re-test each result with the authors' own method or definitions (Table~\ref{tab:claims}). For four of them, CircuitPERTURB gives the first certified audit across prompt distributions, with no wrong answer. Four of the five claims hold only on some of the conditions tested; only the refusal direction holds on every mix.

\begin{table}[t]\centering\footnotesize\setlength{\tabcolsep}{3pt}
\caption{\textbf{Four of five published claims hold only on some of the conditions tested.} Each audit was preregistered. ``Holds on'' and ``Fails on'' use the authors' own method: as preregistered for refusal and the indirect-object circuit, and in exploratory re-tests for greater-than and agreement. OLMoE's claim is tested, as preregistered, by removing or zeroing experts on the authors' texts, with their definitions. Refusal is scored at the first generated token, by the published refusal score. ``Claim as read'' takes the published claim as true on every target. The indirect-object claim is tested as stated in arXiv v1. The refusal claim is extended to Qwen2.5-7B-Instruct, with the direction found by the authors' procedure. Wrong answers count the targets whose sign the audit decides: traffic mixes, categories and new-word or held-out variants, or for OLMoE 30 tests over domains and layers. The indirect-object percentages are prompt-set values. The 80\% thresholds, for the indirect-object circuit and for OLMoE's redundancy, are the audit's, not the authors'. MLP: multilayer perceptron. --: not evaluated. $^\dagger$Under the preregistered patching measure, which ranks whole blocks by how much of the answer they restore and, for agreement, credits later layers. Records: Supplementary Sections~S3.16--S3.19; OLMoE: Section~S3.14.}\label{tab:claims}
\begin{tabular}{@{}>{\raggedright\arraybackslash}p{3.4cm}>{\raggedright\arraybackslash}p{2.1cm}>{\raggedright\arraybackslash}p{2.6cm}>{\raggedright\arraybackslash}p{2.6cm}cc@{}}\toprule
 & & \multicolumn{2}{c}{Under the authors' method} & \multicolumn{2}{c}{Wrong answers} \\\cmidrule(lr){3-4}\cmidrule(l){5-6}
Claim as tested (model) & Authors' method & Holds on & Fails on & Claim as read & CircuitPERTURB \\\midrule
The 26-head indirect-object circuit keeps 87\% of the model's logit difference (GPT-2 Small)\citep{wang2022v1,wang2023} & Their code: mean-ablate every head outside the circuit & Subject named first (99--108\%) & Indirect object named first (69--76\%): two of three template families and the held-out template; the third is undecided & 3 of 54 & 0 \\\addlinespace
MLPs 9 and 10 each matter more than head 9.1 (GPT-2 Small)\citep{hanna2023} & Direct path to the logits & 7 of 8 categories, including the main template and the year sequence & The price template, years 02--09, where MLP 10 falls below head 9.1 & 10 of 55$^\dagger$ & 0 \\\addlinespace
Layer 6's attention computes subject-verb agreement (GPT-2 Small)\citep{lepori2024} & Circuit probing, then removal & A noun between subject and verb & No noun between them: accuracy stays 1.000 after removing any one layer's subnetwork & 63 of 63$^\dagger$ & 0 \\\addlinespace
One direction mediates refusal (extended to Qwen2.5-7B-Instruct)\citep{arditi2024} & Remove the direction & All 56 mixes of six harm categories: mean refusal score below zero & None & 0 of 56 & 0 \\\addlinespace
Expert specialization (OLMoE-1B-7B)\citep{muennighoff2024olmoe} & Routing counts; tested by removal (redundancy by zeroing) & Two parts: unused experts can be removed (15 of 15 tests); the most-used expert is the specialist (11 of 12) & The third part, ``little redundancy'': at all three layers tested, single experts' effects add up to less than 80\% of zeroing them together, so experts back each other up & 4 of 30 & -- \\
\bottomrule\end{tabular}
\end{table}

\section*{Discussion}

We recommend reporting each circuit claim with its distribution: the categories it was measured on, the mix it assumes, and its certificate or the statistic that would decide it. Because a new deployment needs only logged counts, LLM providers can audit deployed components without reading a single request, and safety teams can check whether a component they monitor still matters on this week's traffic.

Using CircuitPERTURB takes four steps that any team with patching code can run. First, choose prompt categories that the logs already count, such as request types or text domains. Second, patch each component once per category on a prompt set, and measure the shift margin on a second pool. Third, for each day or week, solve the two linear programs of equation~\eqref{eq:cert} with what the logs record for that period. Fourth, rely on a certified claim, and when the range contains zero, log the statistic the planner names.

A large enough change of wording can move a category's effect by more than the shift margin. For a single deployment whose prompts can be patched, a direct audit costs less. CircuitPERTURB pays off when deployments are many, cannot be patched, or differ in their mix. Certifying statements about the inside of a model turns mechanistic interpretability into an audit tool for trustworthy and responsible AI: each certified statement comes with the traffic on which it is guaranteed to hold, given the shift margin it assumes.

\section*{Methods}

\paragraph{Patching, effects and claims.} A circuit claim compares the effects of two components, like two attention heads. Each effect is measured by patching: in a run on a corrupted prompt $u$, one component's activation is replaced by its activation on a clean prompt $v$. $H$ is the component's activation, for example head 9.9's output at every token. $s(u,H)$ is the model's score on $u$ when the component carries $H$, for example the logit difference between the correct name and the subject. The patch effect is $h(u,v)=s(u,H(v))-s(u,H(u))$. When traffic mixes tasks, a component's effect is CIF's normalized restoration $r$\citep{asiaee2026}: the share of the gap between the clean and corrupted scores that the patch closes, clipped to $[0,1]$ per prompt. A claim about components A and B is the sign of $d=r_A-r_B$; $d>0$ means that A matters more. Each preregistration fixes a practical threshold $\gamma$: 0.01 for differences of restoration or of Example B's probability, 0.10 in the attack study and 0.5 refusal-score units in the safety audit.

\paragraph{Per-category effects, deployment distributions and the evidence.} For each component $c$ and prompt category $\omega$, CircuitPERTURB stores $h_c(\omega)$, the component's mean effect over the category's prompts in the prompt set. It is measured once, never on the target, the traffic a claim is about, such as one deployment day. Let $q_\omega$ be the target's unknown share of category $\omega$. If each category's effect on the target equals its prompt-set value, $c$'s importance score on the target is $h_c^\top q$; the shift margin relaxes this assumption. The logged facts are linear equations in $q$: a logged rate, a joint table, a conditional rate or a ban on impossible combinations. With $\sum_\omega q_\omega=1$, these facts give $Aq=b$, and $\mathcal Q=\{q\ge0:Aq=b\}$ holds every mix that fits them. The range of $c$'s importance score is $[L_c,U_c]=[\min_{q\in\mathcal Q}h_c^\top q,\ \max_{q\in\mathcal Q}h_c^\top q]$, its sharp partial identification region. Equation~\eqref{eq:cert} applies these programs to the difference of two components. Component $c$ has the higher importance score on every allowed mix if and only if $\min_{q\in\mathcal Q}(h_c-h_{c'})^\top q>0$ (Supplementary Proposition~1). On one shared mix, the difference's range lies inside $[L_c-U_{c'},\,U_c-L_{c'}]$. A claim is certified when its range lies strictly on one side of zero. Otherwise CircuitPERTURB declines to answer (abstains). A ranking is practical when its whole range lies above $\gamma$ or below $-\gamma$, and negligible when it lies inside $[-\gamma,\gamma]$.

\paragraph{Certificates from logged counts.} This step keeps a certificate valid when the logs hold only a sample of today's requests. Such logs give counts, not shares. For example, 343 name requests among 1,000 logged requests put today's share of name requests between 31.4\% and 37.3\% with 95\% confidence, not exactly 34.3\%. CircuitPERTURB replaces the exact share by this interval and solves the same linear programs. In symbols, take a group of categories $G$, such as the name requests, fixed before the logs are read. Its share $q(G)=\sum_{\omega\in G}q_\omega$ gets a $1-\alpha$ Clopper--Pearson interval $[m_n^-,m_n^+]$ from the $n$ logged requests. The programs then run over $\mathcal Q_n=\{q\ge0:Aq=b,\ m_n^-\le q(G)\le m_n^+\}$, where $Aq=b$ holds the other logged facts but not $G$'s share. Suppose the logged requests are independent draws from the day's traffic. Then, whatever the true mix $q^\star$ is, the range contains $h_c^\top q^\star$ with probability at least $1-\alpha$, and the same holds for the difference of two components. If each category's effect on the target equals its prompt-set value, the range contains the target's true importance score with the same probability (Supplementary Proposition~3). When several shares come from counts, $\alpha$ is split among them. A certificate from request counts alone puts a $1-\alpha/C$ interval on each of the $C$ category shares, so all the intervals hold together with probability at least $1-\alpha$.

\paragraph{Shift margin and shift check.} A category's effect can differ on the target's new prompts. The shift margin allows for this, and the shift check afterward flags shifts larger than noise. It widens certificates on mixed traffic, such as Example A's, and is measured before any audit. For each task, it is the largest gap, over its categories, between a category's effect on the prompt set and on the discovery prompts. For head 9.9 against MLP~9, it is 0.006 on name and 0.030 on number requests. In the harder-task, MoE and vision studies, it is the largest gap between two halves of the prompt set. The sign is right whenever each category's effect on the target lies within the margin of its measured value (Supplementary Proposition~5). The margin estimates the shift but does not bound it. The range has no stated probability of containing the target's value. In the original wording, the range contains the audited value in 51--98\% of all cases, abstentions included; with held-out wording, in 16--75\% (Supplementary Table~S17). The certificate's sign is right on 99.7\% of answers on checkable cases (Supplementary Section~S4). The shift check compares each category's prompt-set effect with its audit mean and flags gaps larger than sampling noise explains (a Welch test with Bonferroni correction). It cannot confirm that a shift stays within the margin. It flagged the held-out wording on GPT-2 and the new names on Pythia-1.4B.

\paragraph{Evidence planner.} A team has a menu of statistics it could log. The planner ranks them by how much each would narrow the certificate's range, computed from the prompt set alone with its even split inside each request type (Supplementary Proposition~4). Logging stops once the claim is certified (Supplementary Section~S1.5). The planner is compared with an oracle that knows the target's mix and tries every subset of the menu, on small trained transformers and on Example A's days.

\paragraph{Pairing schemes.} A component's mean effect can depend on how clean and corrupted prompts are paired. With corrupted-prompt shares $\mu_u$ and clean-prompt shares $\nu_v$ fixed, a pairing scheme is a coupling $\pi_{uv}$: the share of patches in which $u$ receives $v$, with row sums $\mu_u$ and column sums $\nu_v$. The mean patching effect is $\sum_{u,v}h_{uv}\pi_{uv}$. A design may forbid some pairs; for example, name-matched clean prompts must carry the corrupted prompt's answer name. The allowed pairs form a pairing graph $E$, and the admissible couplings $\Pi_E(\mu,\nu)$ use only allowed pairs. Suppose some admissible coupling is positive on every edge of $E$. Then every admissible coupling gives the same mean if and only if $h_{uv}=a_u+b_v$ on $E$ for some numbers $a_u$ and $b_v$. Equivalently, every alternating cycle sum of $h$ on $E$ is zero. This sum walks a loop of allowed pairs, adding and subtracting effects in turn; with every pairing allowed, it reduces to the pairing-interaction checks (Supplementary Proposition~2). When the mean does depend on the pairing, two transportation linear programs give its smallest and largest value over admissible pairings, and CircuitPERTURB certifies a ranking when the two components' difference keeps one sign over every admissible pairing. A score linear in the activation, $s(u,H)=s_0(u)+w^\top H$, gives $h_{uv}=w^\top H(v)-w^\top H(u)$, of the form $a_u+b_v$. On GPT-2, one such score has pairing interactions of zero within numerical tolerance, a negative control (Supplementary Section~S1.3).

\paragraph{Perturbation series.} Equation~\eqref{eq:series} is Taylor's theorem along the segment from $H(u)$ to $H(v)$, and $M$ is a Lipschitz constant of the Hessian on that segment. This needs a score that is twice differentiable with a Lipschitz Hessian there, so the series uses the logit difference, not the clipped restoration $r$. GPT-2, Pythia and Qwen2.5 are infinitely differentiable everywhere (Supplementary equation~(14)). The two top-$k$ MoE LLMs are not even continuous: when a token moves to another expert, the output can jump, and no finite-order series can follow a jump (Supplementary Section~S3.14). Supplementary Proposition~7 proves equation~\eqref{eq:layers}. For a pairing interaction, the first-order terms give equation~\eqref{eq:rect-first}, with error at most $\tfrac{\kappa}{2}\sum_e\|\delta_e\|^2$ over the four patches $e$, where $\kappa$ bounds the Hessian's operator norm along them (Supplementary Proposition~8 and Section~S2). The bound caps first order's error but does not predict it: contrary to two preregistered predictions, the error does not grow with the patch's size or with its curvature-weighted size (Supplementary Section~S5). Second order lowers it. The constants $\kappa$ and $M$ are not computed. Second-order terms use Hessian--vector products at $H(u)$, computed by double backpropagation. Reported errors are medians of relative errors of pairing interactions. AtP*\citep{kramar2024} repairs two failure modes of first order, saturated attention and cancellation between direct and indirect effects, and stays first order. Its first repair applies when the patched node is an attention query or key; our pairing study patches head outputs, so only its second repair could change that comparison. The second-order term instead adds the curvature of the score along each patch. The series stops at second order for four reasons. First, first order already reaches every pairing verdict tested. Second, the measured second-order error already includes all higher orders of the logit difference. Third, the sigmoid is applied exactly. Fourth, larger models have not needed a third term: second order's error is smallest at 7B. For a category with 24 corrupted and 24 clean prompts, predicting every pairing interaction for both heads takes 96 forward-pass equivalents, counting a backward pass as two forward passes. Patching every pair for both heads takes 1,152 forward passes.

\paragraph{Verdicts that the measured errors guarantee.} An exploratory analysis, not preregistered, asks which verdicts computed from gradients had to be right. A verdict is guaranteed when its predicted margin exceeds a bound built from the measured error of every pair (Supplementary Table~S1). A detection is one of the 32 cases in which CircuitPERTURB reports, from gradients, that some pairing reverses which of two top name movers matters more. At first order, the check guarantees all eight detections at 7B and 20 of the 32. It guarantees none of Example B's 48 verdicts on GPT-2, although all 48 agree with patching every pair. At second order, it guarantees 30 of the 48 and 27 of the 32, including every detection on the three Qwen2.5 sizes. Second order through the sigmoid reproduces 47 of the 48. The check does not guarantee the one miss, a near-threshold call (0.09 against 0.10). Because the bound uses every pair's measured error, a guaranteed verdict cannot be wrong.

\paragraph{Names as part of the distribution.} For claims about new names, each category's name margin, the gap between its means on separate discovery and prompt-set name pools, is measured before any audit and widens every certificate. In the powered name study (Study 17), the names are the 244 most common names in the U.S. Social Security baby-names file that are one Qwen2.5 token, were not used in an earlier study or by Wang et al., and are not ordinary English words. A seeded hash splits them into four pools of 61: discovery, prompt set, audit and an unmeasured pilot pool. Discovery and the prompt set use 182 ordered name pairs per category. The audit uses 1,600 prompts per category, in the original wording. The true ranking is the audit's sign when significant at a Bonferroni-corrected 0.05; otherwise the case is not checkable. For the uniform mixture, the audit uses CIF's betting interval, which assumes random order, so the scores use seeded random orders. On the stored order, four blocks by category, it shrinks to zero width in 25 of 45 cases, and one certified answer at 7B counts as wrong rather than uncheckable (Supplementary Section~S3.11).

\paragraph{Running examples.} Both running examples use GPT-2 Small and published prompts. This paragraph says how each prompt and its corrupted version are built. Name requests are Wang et al.'s indirect-object prompts\citep{wang2023}; the corrupted prompt replaces the answer name with a third name. Number requests are Hanna et al.'s greater-than prompts\citep{hanna2023}, such as ``The war lasted from the year 1732 to the year 17'', whose answer is any year after 32. The corrupted prompt starts in 1701. Copy requests are induction prompts\citep{olsson2022}: ten random words, then the same ten again. The corrupted prompt replaces the first copy with ten other random words. Example A's six categories are the three tasks with and without the preamble ``This passage comes from an old book that I was reading.'' An audit pool of 40 new prompts per category, with unseen names and nouns, checks every answer; each day's true $d$ is its mean, weighted by that day's mix. Supplementary Section~S3.4 gives the components, the prompt pools, the 53 days and the logs, and Supplementary Section~S1.2 works through the example day. Example B uses Wang et al.'s prompts in four categories and scores a head by the probability of the correct name against the subject after patching (Supplementary Section~S3.1).

\paragraph{Models, tasks and data.} The dense LLMs are GPT-2 Small\citep{radford2019}; Pythia-410M, Pythia-1B and Pythia-1.4B\citep{biderman2023} at their final checkpoints; and Qwen2.5-0.5B, 1.5B and 7B with their Instruct versions\citep{qwen2024}. Base models get raw prompts. Instruct models get the chat template and default system prompt in the safety audit and the harder-task study, and raw sentences in the four-model and powered name studies (Supplementary Sections~S3.9 and~S3.10). All run in 32-bit precision at pinned revisions. On Pythia, published role tests\citep{tigges2024,gould2023} find the components for each role, such as name movers (Supplementary Section~S3.7). On Qwen2.5 base models, fact recall\citep{meng2022} replaces greater-than, because the tokenizer splits numbers into digits. The harder-task study (Qwen2.5-Instruct at 0.5B, 1.5B and 7B) adds MMLU exam questions with balanced answer letters\citep{hendrycks2021}, TwoHop two-step facts\citep{yang2024}, in-context patterns with conflicting examples, and lookups in records of 500 to 1,000 tokens. A logged property splits each of these into two categories; the two anchor tasks, the repeated-name task and fact recall, have one category each. Each category has 150 prompts in each of the discovery, prompt-set and audit pools, separate from one another and from every pilot item. Up to ten pairs of heads, MLPs or groups of a task's four top heads are selected whose order reverses between two tasks by at least 0.10 on the discovery pool, plus one control pair (Supplementary Section~S3.12). The refusal study selects the direction by the published procedure\citep{arditi2024}, on prompts outside every study pool, and audits it on HarmBench\citep{mazeika2024} behaviors in six categories (Supplementary Section~S3.19). Real traffic is the public WildChat log\citep{zhao2024wildchat}: 395,867 distinct English first turns, grouped by week. Claude Haiku 5.5 labels every turn with the study's tasks, and Claude Sonnet 5.5 re-reads the turns tagged as a task. A task enters only if blind Claude Opus 5.5 readers find a precision of at least 0.85 on fresh samples. Weekly task counts are corrected for the measured precision and recall, and each certificate holds over their 95\% intervals. The main-text counts use every task that enters. The preregistered primary analysis keeps only the tasks that also pass each model's quality gates, and CircuitPERTURB is never wrong there either (Supplementary Section~S3.13). The MoE study uses OLMoE-1B-7B and Qwen1.5-MoE-A2.7B (base, 32-bit, pinned revisions) on the five domains of OLMoE's released routing texts. Only the first copy of each file's repeated text is used. Each data point is a 2,048-token chunk's mean. Removing an expert sets its router logit to minus infinity before the softmax: its tokens go to the next experts in line, and every token's router weights are renormalized over the remaining experts. Zeroing sets the expert's output to zero and keeps its own layer's routing. An expert's effect is the drop in mean next-token log-probability, in nats per token (Supplementary Section~S3.14). The vision study uses OpenCLIP ViT-L-14 and ViT-B-16\citep{cherti2023} with zero-shot readouts, on synthetic images, Visual Genome object crops\citep{krishna2017}, CLEVR scenes\citep{johnson2017clevr}, ImageNetV2 photos\citep{recht2019} and ImageNet-R sketches\citep{hendrycks2021many}, with 150 pairs per category in the image-set and audit pools; the discovery pool has fewer for synthetic counting, 86 and 61 (Supplementary Section~S3.15).

\paragraph{Comparison methods.} The prompt-set average (on CLIP, the image-set average) is the mean of $d$ over the prompt set's equal mix, taken as true on every day. On MoE LLMs, the routing-count reading says that the expert, or group of experts, with the larger mix-weighted routing share matters more. CIF uses its betting confidence sequence\citep{asiaee2026}. Attribution patching is the gradient times the activation difference\citep{nanda2023attribution}. EAP-IG runs from its authors' code\citep{hanna2024}, changed only to run on a CPU and to read the study's exact tokens. A direct audit patches the day's own prompts, sampled by category, and certifies from their mean with CIF's betting sequence, empirical-Bernstein, Hoeffding or a stratified Welch $t$, depending on the study. For certified circuits\citep{anani2026}, which have no released code, our implementation reproduces the published GPT-2 result qualitatively: at full accuracy, the certified circuit has fewer edges than EAP-IG's (Supplementary Section~S3.5). Wang et al.'s indirect-object identification (IOI) performance and CIF's GPT-2 experiment are reproduced before any comparison.

\paragraph{Preregistration and statistics.} Extended Data Table~\ref{tab:studies} lists the 19 studies and audits. Overall rates such as the 87\% of checkable cases answered count each case once under each logging option and wording, and include control pairs and certificates without a margin (Supplementary Table~S18). Each was preregistered and frozen, with a hash lock on the plan, before any study data were collected. Certificates and scoring code were committed before any audit datum. Amendments were logged, with dates, before the data they concern. Study 17's amendment 1 is an exception: it came after scoring. It re-scores the uniform-mixture audits in random order, and the locked score is reported beside it. Every outcome is reported, including predictions not met. Supplementary Section~S5, lists every preregistered prediction with its outcome, except those of the leave-one-out checks that several studies ran beside their main predictions, which are in the online supplement. Two kinds of work were not preregistered: the evidence planner's study on small trained transformers, and later computations labeled exploratory where they appear. These include the re-tests of the greater-than and subject--verb claims with the authors' methods, the gradient-verdict check and the MoE follow-up on attribution patching. A selected pair's swap is confirmed when one-sided paired $t$ tests on the audit put $d$ above a preset threshold on one task or domain and below its negative on another (0.10 in the harder-task study), with Bonferroni correction over the selected pairs. Benjamini--Hochberg, Benjamini--Yekutieli and Holm are also reported. Each direct audit uses the smallest size on a preset grid that certifies a sign in at least 95\% of resampled or simulated draws. Pairs that need more prompts than the pool holds are reported as underpowered, and no prediction is scored on them, except in the MoE study, whose preregistration scores every pair-day the audit can check. In the harder-task study, an amendment made this stricter: the label sets only the direct audit's size, and wrong signs count on every pair-day the full audit pool can check. Qwen2.5 studies ran on NVIDIA A100 40 GB GPUs with TF32 off. Batched and unbatched patching agree within $10^{-4}$ at every size.

\paragraph{Use of large language models.} The ideas, the experimental designs, the mathematical proofs and the validation of every result are the authors' own. Large language models (Claude, Anthropic) assisted with writing and reviewing code, with reviewing the proofs, and with editing the manuscript. In the real-traffic study, LLMs labeled the WildChat requests by task. Separate LLM instances, blind to the labels, measured the labels' precision and recall on samples. These measured values enter every real-traffic certificate. Every reported number is produced by committed code from stored outputs, and the authors take full responsibility for the content.

\section*{Data availability}
All prompts and images come from public datasets and published templates, except the synthetic graphics of the vision study: the indirect-object, greater-than and induction tasks\citep{wang2023,hanna2023,olsson2022}; known facts\citep{meng2022}; MMLU\citep{hendrycks2021}; TwoHop\citep{yang2024}; HarmBench, AdvBench and Alpaca for the refusal study; the WildChat log\citep{zhao2024wildchat} for real traffic; OLMoE's released routing texts\citep{muennighoff2024olmoe} for the MoE study; the U.S. Social Security baby-names file for the name study; and Visual Genome\citep{krishna2017}, CLEVR\citep{johnson2017clevr}, ImageNetV2\citep{recht2019} and ImageNet-R\citep{hendrycks2021many} for the vision study. The preregistrations, amendment logs, hash records and every stored study output behind the reported numbers are released with the code.

\section*{Code availability}
The code for CircuitPERTURB and for every study, with its tests and stored results, is provided to the editors and reviewers as Supplementary Software. It will be deposited in a DOI-minting repository on publication under an open license.

\begingroup\small
\setlength{\bibsep}{2pt}

\endgroup

\section*{Author contributions}
L.L., M.L. and X.H. conceived the study. L.L., M.L. and X.H. developed the perturbation-theory derivations and proofs and their association with the mechanistic interpretation and identification problem. X.H. performed the experiments and validated the results. All authors wrote the manuscript.

\section*{Competing interests}
The authors declare no competing interests.

\section*{Supplementary information}
The Supplementary Information holds the propositions and their proofs, the perturbation-theory derivations, and the record of every study: design, preregistration, amendments, results and checks. It also holds the tally of every wrong sign. It lists every preregistered prediction with its outcome, except those of the leave-one-out checks, which are in the online supplement. The online supplement is released with the code. It holds material that no sentence of the paper rests on: a longer introduction, related work and conclusion; further notes on the perturbation theory and exact constructions on toy networks; further re-confirmations on small trained networks, beyond the planner study in the Supplementary Information; source calibration and transport, which describe how per-category effects measured on the prompt set carry over to the target; the full stability check of the indirect-object (IOI) head rankings; and the leave-one-name-out check, which the paper does not use.

\clearpage
\section*{Extended Data}

\begin{edtable}[p]\centering\scriptsize\setlength{\tabcolsep}{3pt}\renewcommand{\arraystretch}{0.98}
\caption{\textbf{The 19 preregistered studies and audits at a glance.} An answer is wrong when an audit on fresh prompts finds the opposite sign. A case is checkable when the audit decides its sign. The original wording is the prompt set's own; the held-out wording rephrases it. Counts leave out control pairs, except Study 2's, and cases the audit cannot decide. Both logs: task shares alone, and task and preamble shares. On mixed traffic (Studies 3, 4, 8, 10 and 13, both logs), 1 of 4,224 answers is wrong in the original wording and 15 of 4,065 in the held-out wording (0.4\%). Study~5, a leave-one-name-out check, is in the online supplement. Predictions and outcomes: Supplementary Section~S5; answers by study: Supplementary Table~S18.}\label{tab:studies}
\begin{tabular}{@{}>{\raggedright\arraybackslash}p{0.85cm}>{\raggedright\arraybackslash}p{2.4cm}>{\raggedright\arraybackslash}p{3.9cm}>{\raggedright\arraybackslash}p{7.65cm}>{\raggedright\arraybackslash}p{0.85cm}@{}}\toprule
Study & Model & Prompts and traffic & Main finding & SI \\\midrule
1 & GPT-2 Small\citep{radford2019} & Wang et al.'s\citep{wang2023} name prompts, 4 categories; 160 audit prompts with 21 unseen names & Head 9.9 matters more than head 10.0: the first circuit claim certified over every traffic mix its logs allow. The audit agrees on all 3 mixes, in both wordings &S3.1 \\
2 & GPT-2 Small & Name prompts in 3 variations; 325 pairs of the 26 circuit heads & No pair's ranking flips by more than 0.002; a flip of at least 0.05 was predicted. Control pair 9.9 and 10.0: all 29 answers right, and all 28 in the held-out wording &S3.2 \\
3 & GPT-2 Small & Name, number and copy requests (Wang, Hanna, Olsson)\citep{wang2023,hanna2023,olsson2022}, with and without a preamble; 53 days & Original wording: 1 wrong of 236 answers from task and preamble shares, none from task shares. Four existing methods wrong on 38--49\% of answers &S3.4, S3.5 \\
4 & Pythia-410M, Pythia-1.4B\citep{biderman2023} & Designs of Studies 1 and 3 & Mixed traffic: none wrong from both logs, in both wordings. At 1.4B, a certified ranking of name movers rests on one name, Mary, and reverses on new names &S3.7 \\
6 & GPT-2 Small & Every pairing of 24 clean and 24 corrupted prompts, 4 categories & The pairing alone decides whether head 9.9 or 10.0 scores higher. With name-matched pairs, head 9.9 is certified under every pairing &S3.3 \\
7 & GPT-2 Small & Study 6's 76,176 pairing interactions per category & First order tracks them ($r=0.965$--$0.996$) and matches all 48 verdicts of patching every pair, at 1/12 the cost &S2.4 \\
8 & Pythia-1B, unused in earlier studies & Study 3's design, run prospectively & Original wording: none wrong from both logs &S3.8 \\
9 & GPT-2 Small & Study 6's prompts & Second order predicts $d$'s range over name-matched pairings, $[0.27,0.37]$ (measured: $[0.28,0.37]$) &S2.4 \\
10 & Qwen2.5\citep{qwen2024} base, 0.5B, 1.5B, 7B & Study 3's design; fact recall\citep{meng2022} replaces the number task & Original wording: none wrong from both logs. Prompt-set average wrong on 49\%, 43\%, 25\% of checkable cases (0.5B, 1.5B, 7B) &S3.9 \\
11 & Qwen2.5-7B-Instruct & Arditi et al.'s\citep{arditi2024} refusal direction; HarmBench\citep{mazeika2024}, 6 harm categories & Direction removed: mean refusal score below zero on all 56 mixes; certified on all 56 &S3.19 \\
12 & Qwen2.5-Instruct, 0.5B, 1.5B, 7B & Harder tasks (MMLU\citep{hendrycks2021}, TwoHop\citep{yang2024}, conflicting patterns, long records); 47 real ChatGPT weeks (WildChat\citep{zhao2024wildchat}) & No wrong answer in 1,103 on harder tasks or 1,250 on real weeks. At 7B, attribution patching wrong on 57\% of checkable cases; prompt-set average wrong on 30\% of decided claim-weeks &S3.12, S3.13 \\
13 & GPT-2 Small; Qwen2.5-Instruct, 0.5B, 1.5B, 7B & One design, the same prompts on all four models & Original wording: none wrong from both logs. Without a name margin, 14 name-mover claims reverse on new names. Second order at 7B: median error 0.2--3\% against patching every pair &S3.10 \\
14 & OLMoE-1B-7B\citep{muennighoff2024olmoe}, Qwen1.5-MoE-A2.7B\citep{qwen2024moe} & OLMoE's released texts, 5 domains & Which expert matters more depends on the domain. None wrong of 550 checkable cases; routing counts wrong on 11\%, 22\% &S3.14 \\
15 & OpenCLIP\citep{cherti2023} ViT-L-14, ViT-B-16 & Synthetic graphics and up to 4 public image sets & Which head, head group or MLP matters more depends on the question. None wrong of 815 checkable cases; image-set average wrong on 37\%, 25\% &S3.15 \\
16 & GPT-2 Small & Name prompts with Wang et al.'s attack sentence & Attack reproduced: wrong name on 24.6\% of attacked prompts (published: 23.4\%). Certifies the days on which head 9.9 stays at least 0.10 above head 10.0: none wrong on 63 days &S3.6 \\
17 & Qwen2.5-Instruct, 0.5B, 1.5B, 7B & 244 fresh names (U.S. Social Security list) & With a name margin, none wrong of 117 checkable cases (102 right, 15 abstentions). Without it, 17 wrong & S3.11 \\
Audit & GPT-2 Small & Hanna et al.'s\citep{hanna2023} greater-than prompts & MLPs 9 and 10 each matter more than head 9.1, except MLP 10 at start years ending 02--09. It falls below head 9.1 on the price template under both methods, and on ``started in'' under patching &S3.17 \\
Audit & GPT-2 Small & Lepori et al.'s\citep{lepori2024} agreement sentences & Layer 6's attention is needed only when a noun separates subject and verb (authors' method); by patching, it matters most on none of 63 targets &S3.18 \\
Audit & GPT-2 Small & Wang et al.'s name prompts & The 26-head circuit keeps 99--108\% of the logit difference with the subject named first. With the indirect object first it keeps 69--76\%, a failure confirmed in two of three template families & S3.16 \\
\bottomrule\end{tabular}
\end{edtable}

\begin{edtable}[h]\centering\small
\caption{\textbf{Example B on GPT-2 Small: the pairing can reverse which name mover matters more (a), and the certified ranking holds on fresh prompts (b).} Name movers 9.9 and 10.0. $d=p_{9.9}-p_{10.0}$, where $p$ is the probability of the correct name against the subject after patching. \textbf{a}, Twenty-four corrupted and 24 clean prompts in each of four prompt categories; every clean prompt is patched into every corrupted prompt. ``Any clean prompt'': a corrupted prompt may receive any clean prompt of its template, as in resample ablation. ``Same answer name'': the clean prompt must share the corrupted prompt's answer name. Rows: the share of pairing interactions above the numerical tolerance ($5\times10^{-5}$); each head's range width over the allowed pairings; $d$'s range; and $d$ under two common pairing rules. Spans run over the four categories; brackets give $d$'s extremes over any category. \textbf{b}, The logs record two rates: half the prompts have a long opening, and half use ``handed''. Every audited mix matches both rates. The diagonal-heavy mix puts 0.4 of the prompts on (short opening, ``gave'') and on (long opening, ``handed''), and 0.1 on each other category; the anti-diagonal-heavy mix reverses these weights. ``CircuitPERTURB'': its point prediction from the per-category effects alone, with no shift margin. ``Direct reference'': the audit's mean of $d$ on 160 new prompts with 21 unseen names, with its interval (CIF's betting sequence\citep{asiaee2026} at $\delta=0.05$ for the uniform mix; a 95\% Welch $t$ interval otherwise). ``Inside'': the prediction lies in that interval. ``Agrees'': both put head 9.9 above head 10.0 by more than the 0.01 threshold. The held-out wording rephrases the prompts (``As John and Mary entered the library, \ldots''). Records: Supplementary Sections~S3.3 and~S3.1.}\label{tab:ed-pairing}\label{tab:ed-gpt2}
\textbf{a}\par\smallskip
\begin{tabular}{lcc}\toprule
 & Any clean prompt & Same answer name \\\midrule
Pairing interactions above tolerance & over 99\% & over 99\% \\
Head 9.9, width of the range over pairings & 0.47--0.56 & 0.04--0.05 \\
Head 10.0, width of the range over pairings & 0.16--0.22 & 0.07--0.08 \\
$d$, range over pairings &$[-0.07,\ 0.38]$ & $[0.28,\ 0.37]$ \\
$d$, each corrupted prompt's own clean prompt & 0.33--0.36 & 0.33--0.36 \\
$d$, independent (random) pairing & 0.03--0.04 & 0.31--0.33 \\
\bottomrule\end{tabular}

\bigskip\textbf{b}\par\smallskip
\begin{tabular}{llrrcc}\toprule
Wording & Target mixture & CircuitPERTURB & Direct reference & Inside & Agrees\\\midrule
Original & Uniform & 0.402 & 0.373 [0.268, 0.479] & yes & yes \\
Original & Diagonal-heavy & 0.405 & 0.369 [0.322, 0.416] & yes & yes \\
Original & Anti-diagonal-heavy & 0.399 & 0.378 [0.334, 0.421] & yes & yes \\
Held-out & Uniform & 0.402 & 0.333 [0.227, 0.439] & yes & yes \\
Held-out & Diagonal-heavy & 0.405 & 0.330 [0.281, 0.379] & no & yes \\
Held-out & Anti-diagonal-heavy & 0.399 & 0.335 [0.292, 0.379] & no & yes \\
\bottomrule\end{tabular}
\end{edtable}

\begin{edtable}[h]\centering\small
\caption{\textbf{Existing methods against CircuitPERTURB on Example A's mixed traffic (GPT-2 Small).} Preregistered head-to-head over five component pairs and 53 days; the control pair is not counted. The audit uses 40 new prompts per category, weighted by each day's mix. Each entry counts the cases the audit can check (one component pair on one day) as right / wrong / no answer, then gives the share of answers that are wrong. The held-out wording rephrases all three tasks. CIF uses a 99\% confidence level for each pair; 95\% gives the same answers, and its answers depend on the order in which prompts arrive. ``Task shares'': the logs give each task's share of the day's requests. ``Task and preamble shares'': the logs also give each task's share of requests with the preamble. Record: Supplementary Section~S3.5.}\label{tab:h2h}
\begin{tabular}{lcc}\toprule
Method & Original wording & Held-out wording \\\midrule
Prompt-set average\citep{wang2023,heimersheim2024} & 146 / 97 / 0;\ 39.9\% & 141 / 94 / 0;\ 40.0\% \\
CIF\citep{asiaee2026} & 123 / 74 / 46;\ 37.6\% & 114 / 72 / 49;\ 38.7\% \\
Attribution patching\citep{nanda2023attribution} & 137 / 106 / 0;\ 43.6\% & 120 / 115 / 0;\ 48.9\% \\
EAP-IG\citep{hanna2024} & 137 / 106 / 0;\ 43.6\% & 125 / 110 / 0;\ 46.8\% \\
CircuitPERTURB, task shares & 217 / 0 / 26;\ 0\% & 200 / 0 / 35;\ 0\% \\
CircuitPERTURB, task and preamble shares & 235 / 1 / 7;\ 0.4\% & 217 / 7 / 11;\ 3.1\% \\
\bottomrule\end{tabular}
\end{edtable}

\begin{edfigure}[h]\centering\includegraphics[width=.8\linewidth]{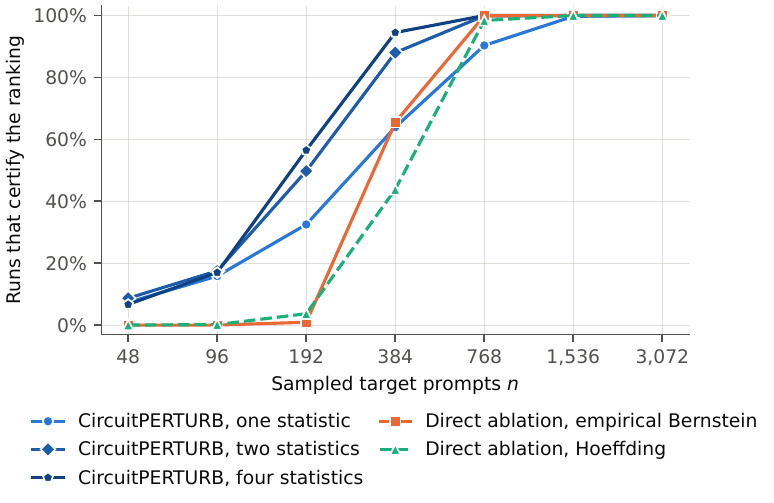}
\caption{\textbf{Logging prompt statistics instead of ablating heads.} One small trained transformer (seed 40) and one target on which the two heads differ clearly; the exact difference is known for every mix. y axis: the share of 1,200 runs that certify which head matters more. x axis: the number of sampled target prompts. CircuitPERTURB counts one, two or four prompt properties in the sample. It is given the target's exact share of each prompt type and a catalog of 1,024 head ablations, paid once, and needs no intervention on the target. Direct ablation needs two interventions per prompt and uses the better of two standard intervals. On a near-tie target, not shown, direct ablation is the better tool (Supplementary Section~S1.7).}\label{fig:ed-finite}
\end{edfigure}

\begin{edtable}[h]\centering\footnotesize\setlength{\tabcolsep}{4pt}
\caption{\textbf{CircuitPERTURB beside existing methods on Qwen2.5 base models at three sizes\citep{qwen2024}.} Example A's design, with fact recall\citep{meng2022} in place of greater-than\citep{hanna2023}: five component pairs and 53 days per model, so 265 cases (one component pair on one day); the control pair is not counted. Flip strength: the smaller of a pair's most positive task mean of $d$ and the size of its most negative one, on the discovery prompts. Checkable cases: those whose sign the audit certifies in the original wording, with 40 audit prompts per category. CircuitPERTURB uses the logged task shares. Prompt-set average: the sign of the average over the six prompt categories, read as true on every day. Count-only: certificates from 10,000 logged requests; a day counts when at least 95\% of 200 simulated logs certify. Patching needs the day's prompts, so it certifies none from counts. Never decided: direct audits of up to 128 of the day's prompts (64 where the audit pool runs short) do not certify these cases in 95\% of 1,000 resamples. Pairing verdicts: Example B's 48 preregistered verdicts, reached from gradients alone. Record: Supplementary Section~S3.9.}\label{tab:ed-qwen}
\begin{tabular}{lccc}\toprule
 & Qwen2.5-0.5B & Qwen2.5-1.5B & Qwen2.5-7B \\\midrule
Pairs that flip with the task mix by at least 0.05 (5 are scored) & 20 & 20 & 8 \\
Strongest flip & 0.30 & 0.27 & 0.09 \\\midrule
Checkable cases: CircuitPERTURB right / abstains / wrong & 186 / 19 / 0 & 173 / 32 / 0 & 133 / 20 / 0 \\
Checkable cases: prompt-set average\citep{wang2023,heimersheim2024} wrong & 101 (49\%) & 88 (43\%) & 39 (25\%) \\
Count-only, share of random days certified (patching certifies none) & 85\% & 81\% & 80\% \\
Cases direct audits never decide & 128 & 130 & 176 \\
\quad CircuitPERTURB decides correctly / wrongly & 52 / 0 & 49 / 0 & 45 / 0 \\
\quad forward passes direct audits spend on them & 55,808 & 55,808 & 74,240 \\
Pairing verdicts reached from gradients alone & 48 of 48 & 48 of 48 & 48 of 48 \\
\bottomrule\end{tabular}
\end{edtable}

\begin{edtable}[h]\centering\footnotesize\setlength{\tabcolsep}{4pt}
\caption{\textbf{Harder tasks on Qwen2.5-Instruct\citep{qwen2024}: existing methods and CircuitPERTURB on the same checkable cases.} Pairs come from the tasks that pass the quality gates at each size: the two anchor tasks (repeated names and fact recall) at 0.5B, four tasks at 1.5B and all six at 7B. A case is one component pair on one day. It is checkable when the audit decides its sign; the control pair is not counted. CircuitPERTURB uses the logged task and property shares. The CircuitPERTURB columns count cases; the next two columns give shares of checkable cases. The last two columns run each method as an audit of the day's own traffic, with 40 prompts per category: each cell is the share of draws that certify a sign, averaged over 10 pairs and 50 random days, with the share that certify the wrong sign in brackets. Record: Supplementary Section~S3.12.}\label{tab:ed-s12comp}
\begin{tabular}{lccccccc}\toprule
 & & \multicolumn{2}{c}{CircuitPERTURB} & \multicolumn{2}{c}{Wrong, computed on the prompt set} & \multicolumn{2}{c}{Certified (wrong) as an audit} \\\cmidrule(lr){3-4}\cmidrule(lr){5-6}\cmidrule(lr){7-8}
Size & Checkable & Wrong & Abstain & Prompt-set avg.\citep{wang2023,heimersheim2024} & Attr.\ patching\citep{nanda2023attribution} & Attr.\ patching & Direct audit \\\midrule
0.5B & 465 & 0 & 102 & 38\% & 44\% & 0.667 (0.111) & 0.780 (0) \\
1.5B & 501 & 0 & 116 & 23\% & 50\% & 0.473 (0.055) & 0.829 (0) \\
7B & 522 & 0 & 167 & 24\% & 57\% & 0.279 (0.126) & 0.792 (0) \\
\bottomrule\end{tabular}
\end{edtable}

\begin{edtable}[h]\centering\footnotesize\setlength{\tabcolsep}{4pt}
\caption{\textbf{Real ChatGPT weeks (WildChat\citep{zhao2024wildchat}; Qwen2.5-Instruct\citep{qwen2024}).} Ten selected claims over the 47 weeks with at least 100 labeled requests: 470 claim-weeks per size. Each week mixes exam questions (two areas) and fact-recall questions, the tasks whose labels pass a blind check. The labels' measured precision and recall allow a range of task mixes for each week. The audit decides a claim-week when it certifies the same sign at every mix in this range; there, an answer is wrong when the audit certifies the opposite sign. Where the audit's sign changes across the range, it cannot decide; an answer there is ``wrong somewhere in the range'' when the audit certifies the opposite sign at some mix. The prompt-set average and attribution patching use the equal mix of all ten categories. The preregistered primary analysis, on the tasks that also pass each model's quality gates, is in Supplementary Section~S3.13.}\label{tab:ed-real}
\begin{tabular}{lccc}\toprule
 & 0.5B & 1.5B & 7B \\\midrule
Claim-weeks the audit decides & 470 & 440 & 408 \\
\quad CircuitPERTURB: right / abstain / wrong & 470 / 0 / \textbf{0} & 419 / 21 / \textbf{0} & 361 / 47 / \textbf{0} \\
\quad CircuitPERTURB answers & 100\% & 95\% & 88\% \\
\quad Prompt-set average\citep{wang2023,heimersheim2024}, wrong & 0 & 32 (7\%) & 122 (30\%) \\
\quad Attribution patching\citep{nanda2023attribution} on the prompt set, wrong & 188 (40\%) & 299 (68\%) & 98 (24\%) \\
Claim-weeks the audit cannot decide & 0 & 30 & 62 \\
\quad CircuitPERTURB: abstains / answers &-- & 30 / 0 & 55 / 7 \\
\quad Prompt-set average / attribution patching, wrong somewhere in the range &-- & 15 / 30 & 38 / 27 \\
Direct audit of 40 prompts per category, share certified (wrong) &1.00 (0) & 0.80 (0) & 0.75 (0) \\
\bottomrule\end{tabular}
\end{edtable}

\begin{edtable}[h]\centering\footnotesize\setlength{\tabcolsep}{4pt}
\caption{\textbf{MoE LLMs: CircuitPERTURB beside existing methods on the same checkable cases.} Five text domains, 55 days per model: 50 random mixes and the five single-domain days. A case is one component pair on one day. It is checkable when the audit on fresh text decides its sign. The domain log records the five domain shares. The technical/general log, the preregistered primary log, records two shares: technical text (arXiv, GitHub) and general text (C4, Books, Wikipedia). Certificates from both logs are widened by the shift margin. A swap is a pair of units whose ranking reverses between two domains. It is confirmed when, on fresh text, removing one unit costs more than removing the other by more than $\tau=0.005$ nats per token on one domain, and less by more than $\tau$ on another, with a Bonferroni correction. The prompt-set average and attribution patching are computed on the prompt set and taken as true on every day. Routing counts are counted on the prompt set and weighted by each day's mix. The count-only row runs over all random pair-days, checkable or not. Record: Supplementary Section~S3.14.}\label{tab:ed-moe}
\begin{tabular}{lcc}\toprule
 & OLMoE-1B-7B\citep{muennighoff2024olmoe} & Qwen1.5-MoE-A2.7B\citep{qwen2024moe} \\\midrule
Selected swaps confirmed on fresh text & 7 of 10 & 5 of 9 \\
Checkable pair-days & 306 & 244 \\
CircuitPERTURB, domain log: right / abstain / wrong & 203 / 103 / \textbf{0} & 126 / 118 / \textbf{0} \\
CircuitPERTURB, technical/general log: right / abstain / wrong & 29 / 277 / \textbf{0} & 5 / 239 / \textbf{0} \\
Routing-count reading\citep{muennighoff2024olmoe}, wrong & 11\% & 22\% \\
Prompt-set average\citep{wang2023,heimersheim2024}, wrong & 22\% & 16\% \\
Attribution patching\citep{nanda2023attribution} on the prompt set, wrong & 35\% & 37\% \\
CIF\citep{asiaee2026}: abstain / wrong & 306 / 0 & 244 / 0 \\
Count-only, domain log: pair-days decided (wrong) & 190 of 500 (0) & 104 of 450 (0) \\
\bottomrule\end{tabular}
\end{edtable}

\begin{edtable}[h]\centering\footnotesize\setlength{\tabcolsep}{4pt}
\caption{\textbf{CLIP vision transformers\citep{radford2021,cherti2023}: CircuitPERTURB beside existing methods.} Question-type mixes over 57 days on ViT-L-14 and 56 on ViT-B-16. On ViT-L-14, the top four counting heads chosen on synthetic and on CLEVR\citep{johnson2017clevr} images are the same four heads, so two of its ten selected pairs coincide; each distinct pair is counted once. The log records only each question type's share, not the image source, so the certificate covers every mix of image sources. Checkable cases are those whose sign the audit on fresh images decides. The image-set average, attribution patching, EAP-IG and CIF are computed on the image set and taken as true on every day. A swap is a pair of units whose ranking reverses between two categories; it is confirmed when the audit on fresh images puts the difference beyond $\pm0.10$ in both directions. G1--G3: the preregistered tests of Gandelsman et al.'s head labels\citep{gandelsman2024}, on ViT-L-14 only. Record: Supplementary Section~S3.15.}\label{tab:ed-vision}
\begin{tabular}{lcc}\toprule
 & ViT-L-14 & ViT-B-16 \\\midrule
Selected swaps confirmed on fresh images & 8 of 8 & 8 of 8 \\
Checkable pair-days & 401 & 414 \\
CircuitPERTURB: right / abstain / wrong & 292 / 109 / \textbf{0} & 380 / 34 / \textbf{0} \\
Image-set average, wrong & 37\% & 25\% \\
Attribution patching\citep{nanda2023attribution} and EAP-IG\citep{hanna2024} on the image set, wrong & 37\% & 25\% \\
CIF\citep{asiaee2026}: abstain / wrong & 251 / 43 & 0 / 103 \\
Head labels (G1--G3): Counting, Shapes, Colors & \multicolumn{1}{>{\raggedright\arraybackslash}p{3.1cm}}{Counting holds; Shapes holds against Colors; Colors holds on photographs only} & -- \\
\bottomrule\end{tabular}
\end{edtable}

\begin{edtable}[h]\centering\footnotesize\setlength{\tabcolsep}{2.2pt}\renewcommand{\arraystretch}{0.74}
\caption{\textbf{CircuitPERTURB beside existing methods, setting by setting.} Fig.~\ref{fig:scorecard} plots a subset of these rows. Original wording; control pairs are not counted. The pairing comparison and the real weeks had no preregistered prediction. Checkable: cases whose sign the audit decides (real weeks: over the labels' error range). Wrong: share of checkable cases (existing methods) or of answers (CircuitPERTURB) with the wrong sign. Brackets: share of checkable cases CircuitPERTURB answers. Log Rew.: Log Reweighting (Table~\ref{tab:compare}). From counts: share of random days certified from 10,000 logged requests. A day counts when at least 95\% of 200 simulated logs certify it. For GPT-2 and Pythia, it is the mean share of simulated logs that certify. In the first block, GPT-2 and Pythia give two values: from task shares / from task and preamble shares. The other mixed-traffic rows use task shares, and the harder tasks task and property shares. MoEs: brackets give the domain log / the technical-general log; From counts uses the technical-general log. Pairing: every case depends on the pairing, so Wrong is the share missed (n/a: single-pairing methods cannot express it). Fresh names: first on the prompt set's own names without a name margin, then on 61-name pools with one. The first 61-name test includes underpowered, unscored Qwen2.5 audits. The powered test counts each distinct case once. It uses amendment 1's score, made after scoring, which puts the audit prompts in random order, as CIF's interval requires. The preregistered order collapses one interval at 7B and counts one answer wrong. Under attack: head 9.9's score at least 0.10 above head 10.0's and MLP~9's (63 days each), and the correct name preferred on at least 90\% of requests (37 days). Attribution patching is unclipped, as preregistered. Clipped, it is wrong on 56 of 63 days (89\%) for the margin over head 10.0. Published claims: the prompt-set average column reads the published claim as true everywhere. Greater-than counts the ranking claim alone, and agreement uses the preregistered patching measure. The IOI row counts four published findings; Table~\ref{tab:claims} counts faithfulness alone. --: not run or not comparable. Records: Supplementary Section~S3.}\label{tab:scale}
\scriptsize\begin{tabular}{llcccccc}\toprule
 & & & \multicolumn{4}{c}{Wrong} & \\\cmidrule(lr){4-7}
Model & Tasks & Checkable & CircuitPERTURB & \shortstack{Log\\Rew.} & \shortstack{Prompt-\\set avg.\citep{wang2023,heimersheim2024}} & \shortstack{Attr.\\patch.\citep{nanda2023attribution}} & \shortstack{From\\counts} \\\midrule
\multicolumn{8}{l}{\emph{Mixed traffic, three model families}}\\
GPT-2 Small & name, number, copy & 243 & 0 / 0.4\% (89 / 97\%) & 1.6\% & 39.9\% & 43.6\% & 86--92\% \\
Pythia-410M & name, number, copy & 241 & 0 / 0\% (86 / 91\%) & -- & -- & -- & 80--84\% \\
Pythia-1.4B & name, number, copy & 235 & 0 / 0\% (79 / 80\%) & -- & -- & -- & 60--87\% \\
Qwen2.5-0.5B & name, recall, copy & 205 & 0\% (91\%) & -- & 49\% & -- & 85\% \\
Qwen2.5-1.5B & name, recall, copy & 205 & 0\% (84\%) & -- & 43\% & -- & 81\% \\
Qwen2.5-7B & name, recall, copy & 153 & 0\% (87\%) & -- & 25\% & -- & 80\% \\
\midrule
\multicolumn{8}{l}{\emph{Four dense models, one design and the same prompts}}\\
GPT-2 Small & name, recall, copy & 222 & 0\% (93\%) & 1.8\% & 27\% & 30\% & 82\% \\
Qwen2.5-0.5B-Instruct & name, recall, copy & 212 & 0\% (97\%) & 0\% & 50\% & 50\% & 78\% \\
Qwen2.5-1.5B-Instruct & name, recall, copy & 211 & 0\% (92\%) & 0\% & 47\% & 59\% & 82\% \\
Qwen2.5-7B-Instruct & name, recall, copy & 162 & 0\% (70\%) & 0\% & 25\% & 75\% & 62\% \\\midrule
\multicolumn{8}{l}{\emph{Harder tasks}}\\
Qwen2.5-0.5B-Instruct & two anchor tasks & 465 & 0\% (78\%) & 0\% & 38\% & 44\% & 66\% \\
Qwen2.5-1.5B-Instruct & four tasks, two harder & 501 & 0\% (77\%) & 0.6\% & 23\% & 50\% & 60\% \\
Qwen2.5-7B-Instruct & six tasks, four harder & 522 & 0\% (68\%) & 0.4\% & 24\% & 57\% & 49\% \\\midrule
\multicolumn{8}{l}{\emph{Real ChatGPT weeks}}\\
Qwen2.5-0.5B-Instruct & exam, fact recall & 470 & 0\% (100\%) & 0\% & 0\% & 40\% & -- \\
Qwen2.5-1.5B-Instruct & exam, fact recall & 440 & 0\% (95\%) & 0\% & 7\% & 68\% & -- \\
Qwen2.5-7B-Instruct & exam, fact recall & 408 & 0\% (88\%) & 0\% & 30\% & 24\% & -- \\\midrule
\multicolumn{8}{l}{\emph{MoEs}}\\
OLMoE-1B-7B & five text domains & 306 & 0\% (66 / 9\%) & -- & 22\% & 35\% & 5\% \\
Qwen1.5-MoE-A2.7B & five text domains & 244 & 0\% (52 / 2\%) & -- & 16\% & 37\% & 0\% \\\midrule
\multicolumn{8}{l}{\emph{Vision transformers}}\\
CLIP ViT-L-14 & color, count, shape, class & 401 & 0\% (73\%) & 0.7\% & 37\% & 37\% & 53\% \\
CLIP ViT-B-16 & color, count, shape, class & 414 & 0\% (92\%) & 0\% & 25\% & 25\% & 78\% \\\midrule
\multicolumn{8}{l}{\emph{Clean--corrupted pairing, every pair patched as truth}}\\
GPT-2 Small & name, pairing & 8 & 0\% (100\%) & -- & n/a & n/a & -- \\
Qwen2.5-0.5B-Instruct & name, pairing & 8 & 0\% (100\%) & -- & n/a & n/a & -- \\
Qwen2.5-1.5B-Instruct & name, pairing & 8 & 0\% (100\%) & -- & n/a & n/a & -- \\
Qwen2.5-7B-Instruct & name, pairing & 8 & 0\% (100\%) & -- & n/a & n/a & -- \\\midrule
\multicolumn{8}{l}{\emph{Fresh names}}\\
GPT-2, Pythia, Qwen2.5 & prompt set's names, no margin & 118 & 14\% (100\%) & -- & 14\% & -- & -- \\
Four dense models & 61-name pools, first test & 11 & 0\% (100\%) & -- & 0\% & -- & -- \\
Qwen2.5-Inst., 3 sizes & 61-name pools, powered & 117 & 0\% (87\%) & -- & 5\% & -- & -- \\\midrule
\multicolumn{8}{l}{\emph{Under attack}}\\
GPT-2 Small & name, with a repeated name & 163 & 0\% (100\%) & -- & 3--6\% & 0--3\% & -- \\\midrule
\multicolumn{8}{l}{\emph{Published claims}}\\
Qwen2.5-7B-Instruct & refusal direction\citep{arditi2024} & 56 & 0\% (100\%) & -- & 0\% & -- & 100\% \\
GPT-2 Small & greater-than ranking\citep{hanna2023} & 55 & 0\% (96\%) & -- & 18\% & -- & -- \\
GPT-2 Small & agreement in layer 6\citep{lepori2024} & 63 & 0\% (100\%) & -- & 100\% & -- & -- \\
GPT-2 Small & the IOI circuit's four published findings\citep{wang2023} & 236 & 0\% (93\%) & -- & 1\% & -- & -- \\
\bottomrule\end{tabular}
\end{edtable}

\end{document}


\begin{center}
{\Large\bfseries Supplementary Information}\\[6pt]
{\large CircuitPERTURB: certifying circuit claims in LLMs beyond their prompt set}\\[6pt]
Lang Liu, Minghui Lu and Xin Heng
\end{center}

\noindent This Supplementary Information holds what the article rests on. It gives the certificates with their
propositions and proofs, and the perturbation theory of patching. It records every study: its design,
preregistration, amendments, results and checks. It ends with every certificate whose sign an audit found wrong, and with every preregistered prediction and its outcome. The predictions about the leave-one-out guard, a check that drops one name, item or chunk and recomputes the certificate, are in the online supplement. The
preregistrations, amendment logs, hash records, code and stored outputs are in the code release. Material that no
sentence of the article rests on is in the online supplement.

{\footnotesize\setlength{\columnsep}{1.5em}\begin{multicols}{2}\tableofcontents\end{multicols}}

\section{Certifying a Circuit Claim}\label{sec:contracts}\label{sec:certificates}\label{sec:gaps}\label{app:proofs}

Head 9.9 and MLP~9 of GPT-2 Small run through this section (Example A): which of the two matters more on today's traffic?

\subsection{Which Component Matters More: The Sharp Certificate}

\paragraph{The catalog.} The catalog holds each component's mean effect in each \emph{condition} $\omega$, a group of prompts. In Example A the conditions are the six prompt categories of Section~\ref{sec:population}. In general a condition can also be a single prompt or one recipient--donor pair (Section~\ref{sec:pairing}). For each condition and each component $c$, the team measures the \emph{effect} $h_c(\omega)$: the change in the model's score caused by intervening on $c$, averaged over the condition's prompts. The article calls this table the per-category effects. The team measures it once, on the prompt set, and never on the \emph{target}, the traffic the claim is about. Let $q_\omega$ be the target's share of traffic in condition $\omega$. This share is unknown. If each condition's effect on today's traffic equals its catalog value, $c$'s importance score on today's traffic is $h_c^\top q=\sum_\omega q_\omega h_c(\omega)$. The shift margin (Section~\ref{sec:shift}) relaxes this assumption.

\paragraph{The evidence.} A claim about today's traffic rests on the evidence: every fact the logs give about that traffic. Each such fact is a linear equation in $q$. It can be a rate, a joint table, a conditional rate or a ban on impossible combinations. For example, ``name requests are 34.3\% of today's traffic'' becomes $q_{\text{name, no preamble}}+q_{\text{name, preamble}}=0.343$. Stack these exact facts, together with the row $\sum_\omega q_\omega=1$, as $Aq=b$. This system is the \emph{evidence contract}. The set $\Q=\{q\ge0:Aq=b\}$ holds every traffic mix that fits the logged facts; we assume it is not empty. Some facts are known only up to noise, such as a share counted from a finite log. Such a fact becomes a band $b^-\le Bq\le b^+$, and its rows join the definition of $\Q$ (Section~\ref{sec:sample}).

\begin{proposition}[Sharp certificates]\label{prop:lp}
In words: today's average effect of a component is a weighted average of its catalog effects, with weights the evidence does not fully fix. Its lowest and highest possible values are the optimal values of two linear programs over every traffic mix the evidence allows. Component $c$ matters more than component $c'$ on every such mix exactly when the smallest possible average difference is positive. When it is negative, the minimizing mix is a concrete traffic mix, consistent with every fact, on which $c'$ matters more. Formally, the sharp range of $c$'s average effect is
\begin{equation}\label{eq:lp}
L_c=\min_{q\in\Q} h_c^\top q,\qquad U_c=\max_{q\in\Q} h_c^\top q,
\end{equation}
and $c$ has the larger average effect for every $q\in\Q$ if and only if
\begin{equation}\label{eq:rank}
\min_{q\in\Q}(h_c-h_{c'})^\top q>0.
\end{equation}
The programs in~\eqref{eq:lp} attain their optima, because $\Q$ is nonempty and bounded. The lower endpoint has the dual $L_c=\max_\lambda\{b^\top\lambda: A^\top\lambda\le h_c\}$, with one multiplier per fact, the row for the shares' sum included; a band adds one nonnegative multiplier per side.
\end{proposition}

\begin{proof}
Every population consistent with the evidence is a point $q\in\Q$, and its average effect is $q^\top h_c$. The extremes over the nonempty polytope $\Q$ are the linear programs~\eqref{eq:lp}, attained by compactness. The same argument applied to $h_c-h_{c'}$ gives~\eqref{eq:rank}; when the minimum is negative, its optimizer is a feasible population in which $c'$ has the larger effect. Strong duality for feasible linear programs gives the dual, with free multipliers for the equality constraints.
\end{proof}

\noindent In Condition~\eqref{eq:rank}, the two components are compared on one shared traffic mix. This comparison is never looser than subtracting their separate ranges: $\min_{q\in\Q}(h_c-h_{c'})^\top q\ge L_c-U_{c'}$. Each dual multiplier gives the price of one fact: how far the bound moves per unit change in that fact, when the dual optimum is unique. A team can therefore see which fact the certificate rests on.

\paragraph{Certify or abstain.} A claim is \emph{certified} when its whole range lies strictly on one side of zero. Otherwise CircuitPERTURB \emph{abstains}: it declines to answer. With exact shares and exact effects, if the range strictly straddles zero, the components rank in opposite orders on the two mixes at its ends, and both mixes match every logged fact. The claim then cannot be decided from the logs, and this pair of mixes is the proof. If the range only touches zero, the two components may tie. If the range crosses zero only because of the shift margin (an allowance for prompt shift, defined below) or the intervals on the effects, no such pair of mixes exists. The uncertainty is then too large for an answer. Each study fixed a practical threshold $\gamma$ before any analysis; Example A uses $\gamma=0.01$. A ranking is \emph{practical} when its whole range lies above $\gamma$ or below $-\gamma$. It is \emph{negligible} when its range lies inside $[-\gamma,\gamma]$.

\subsection{Under the Same Counts, Either Component Can Matter More}\label{sec:population}

In Example A, head 9.9 and MLP~9 of GPT-2 Small are compared on six prompt categories: name, number and copy requests, each with or without a one-sentence preamble. A component's effect $r$ is the share of the task's answer that patching the component restores. The claim is $d=r_{9.9}-r_{\mathrm{MLP}9}$, which is positive when head 9.9 matters more. The catalog of Section~\ref{sec:mixed} measures each category on 300 prompts. On name requests head 9.9 matters more: $d=+0.549$ without a preamble and $+0.380$ with one. On number requests MLP~9 matters more: $d=-0.542$ without a preamble and $-0.636$ with one. On copy requests neither matters more: $d=0.000$.

On one random day (Section~\ref{sec:mixed}), which component matters more depends on how many requests carry a preamble, which the logs do not count. The logs count 34.3\% name, 24.1\% number and 41.6\% copy requests. If every request carries a preamble, $d=0.343\times0.380-0.241\times0.636=-0.023$, and MLP~9 matters more. If no request carries one, $d=0.343\times0.549-0.241\times0.542=+0.058$, and head 9.9 matters more. Under the same counts \emph{either} component can matter more, so no method can certify a ranking from them. CircuitPERTURB abstains and gives the two traffic mixes as proof. The claim needs two more logged shares: the preamble share of name requests and the preamble share of number requests. The evidence planner described below asks for exactly these two. So does an oracle that knows the day's traffic and tries every combination of statistics. On this day the true preamble share is one half. With that share, $d=+0.0177$ (computed from unrounded inputs). Widened by the shift margin, the certified range of $d$ is $[+0.008,+0.027]$, so head 9.9 matters more. Patching the audit prompts, weighted by the day's mix, agrees: $d=+0.060$ $[+0.028,+0.092]$. The audited $d$ lies above the range. On the audit's new names, $d$ in the two name-request categories is 0.07 and 0.13 above the catalog's values; the shift check does not flag these gaps. These gaps exceed the margin, so the guarantee does not cover this day. The sign is still right.

\paragraph{What a certificate assumes.} The effect difference $d$ in each category may not be the same on the target as on the prompt set. Call the effect the catalog measures on the prompt set $d_S(\omega)$. Call the effect on the target's own prompts $d_T(\omega)$. The logs constrain only the mix $q$, not these effects. So a certificate needs one assumption: each category's effect on the target stays within a \emph{shift margin} $\tau_\omega$ of its measured value, $|d_T(\omega)-d_S(\omega)|\le\tau_\omega$. Under this assumption the certificate guarantees the claim's sign on every traffic mix that fits the logs. This is Proposition~\ref{prop:double} with each effect widened to $[d_S(\omega)-\tau_\omega,\,d_S(\omega)+\tau_\omega]$. The margin is the gap between two disjoint prompt pools, measured before any audit. It estimates the shift; it does not bound it. The audits test this assumption. The shift check flags only shifts larger than sampling noise, so it cannot confirm that a shift stays within the margin. The range is not a confidence interval for the target's own prompts, and it carries no stated coverage level. In the original wording, the audited effect falls inside the range in 51--98\% of all cases, abstentions included. This share is 97--98\% when the audit's prompts are new prompts of the same kinds as the prompt set's (Studies 11, 12 and 15, and Study 12's real ChatGPT weeks). It is 51--73\% when they carry fresh names. With a held-out wording, it is 16--75\%. On new names, for certificates built on 13 or 14 names with no name margin (no allowance for the difference between names), it is 0--33\% (Table~\ref{tab:coverage}). On checkable cases, those whose sign an audit decides, the claim's sign is right in 99.7\% of the answers given (Section~\ref{sec:review}).

\paragraph{Against standard practice.} Standard practice says that MLP~9 matters more, which is wrong for this day. It averages the six prompt categories, which are equal in size. This prompt-set average gives $d=(0.549+0.380-0.542-0.636)/6\approx-0.04$; the two copy categories add zero. Section~\ref{sec:mixed} has 265 cases, each one pair of components on one day. On 44 of them, the pair's ranking stays open on task counts alone, and CircuitPERTURB abstains. Once the preamble shares are logged, 30 of these are certified; the other 14 fall on days near a pair's crossing, the mix at which the pair's ranking reverses (Section~\ref{sec:mixed}; online supplement).

\subsection{When a Component's Effect Depends on the Donor Pairing}\label{sec:pairing}

A component's patching effect can depend on how two runs of the model are paired. The recipient is the run that gets patched (the article's corrupted prompt). The donor is the run that supplies the activation (the clean prompt). Study~6 (Section~\ref{si:study6}) runs Example B. In each prompt category it has 24 recipients $u$, built from six answer names, each with four subjects. Their 24 clean counterparts serve as donors $v$. Each recipient and each donor has share $\mu_u=\nu_v=1/24$. The experiment fixes these shares, the \emph{marginals}. The pairing rule sets the \emph{coupling} $\pi_{uv}$: how often recipient $u$ receives donor $v$. The standard design puts all the mass on the 24 own pairs, so each recipient receives its own clean prompt. Random donors spread the mass evenly, $\pi_{uv}=\mu_u\nu_v$. Let $h_{uv}$ be the effect of donor $v$ on recipient $u$. The mean patching effect is then $\sum_{u,v}h_{uv}\pi_{uv}$. A design may forbid some pairs. For example, name-matched donors must carry the recipient's answer name, which leaves four allowed donors per recipient. The allowed pairs form a \emph{pairing graph} $E$. The admissible couplings keep the marginals and use only allowed pairs:
\begin{equation}
 \Pi_E(\mu,\nu)=\Bigl\{\pi\ge0:\ \textstyle\sum_v\pi_{uv}=\mu_u,\ \sum_u\pi_{uv}=\nu_v,\ \pi_{uv}=0\text{ for }(u,v)\notin E\Bigr\}.
\end{equation}

\begin{proposition}[Cycle test for pairing invariance]\label{prop:cycle}
In words: when some admissible pairing uses every allowed pair, changing the pairing rule cannot move the mean patching effect exactly when each effect splits into a recipient part plus a donor part, $h_{uv}=a_u+b_v$: what a donor adds does not depend on which recipient receives it. The check is the alternating cycle sum over allowed pairs. When every pairing is allowed, it is the rectangle sum: for any two recipients and two donors, matched minus swapped must be zero. Formally, suppose some $\pi^0\in\Pi_E(\mu,\nu)$ is positive on every edge of $E$. These are equivalent:
\begin{enumerate}[leftmargin=1.7em]
\item Every coupling in $\Pi_E(\mu,\nu)$ gives the same mean patching effect.
\item There are numbers $a_u$ and $b_v$ with $h_{uv}=a_u+b_v$ on $E$.
\item Every alternating cycle sum of $h$ is zero: walking recipient, donor, recipient, donor around a loop of allowed pairs, adding and subtracting effects in turn, gives zero.
\end{enumerate}
When every pairing is allowed, condition 3 reduces to the rectangle checks
\begin{equation}\label{eq:rect}
 h_{uv}+h_{u'v'}-h_{uv'}-h_{u'v}=0\qquad\text{for all }u,u',v,v'.
\end{equation}
\end{proposition}

\begin{proof}
Let $B$ be the vertex--edge incidence matrix of the bipartite pairing graph on $E$. Every $\pi\in\Pi_E(\mu,\nu)$ satisfies $B\pi=(\mu,\nu)$, so feasible directions lie in $\ker B$. Because $\pi^0>0$ on every edge, $\pi^0\pm\epsilon z$ is feasible for every $z\in\ker B$ and small $\epsilon>0$. (1)$\Rightarrow$(2): if the mean is the same for all couplings, then $h^\top z=0$ for every $z\in\ker B$, so $h\in(\ker B)^\perp=\operatorname{row}(B)$, which says $h_{uv}=a_u+b_v$ on $E$. (2)$\Rightarrow$(1): any coupling gives $\sum_{uv}(a_u+b_v)\pi_{uv}=\sum_ua_u\mu_u+\sum_vb_v\nu_v$. (2)$\Leftrightarrow$(3): the alternating cycle vectors span $\ker B$, so $h\perp\ker B$ exactly when every alternating cycle sum vanishes. In a complete bipartite graph the 4-cycles span the cycle space, which gives~\eqref{eq:rect}.
\end{proof}

\noindent In Example B, head 9.9 fails this test. The head copies the donor's name. This helps a recipient only when the copied name is the recipient's own answer. So over 99\% of this head's rectangle sums are nonzero. When a component's mean effect depends on the pairing, two transportation linear programs give its range over all admissible pairings. CircuitPERTURB certifies a ranking when it holds over that whole range. With any donor allowed, head 9.9's effect minus head 10.0's ranges over $[-0.07,0.38]$. With name-matched donors, it ranges over $[0.28,0.37]$, so head 9.9 is certified to matter more (Section~\ref{si:study6}). The criterion comes from the linear algebra of transportation problems. A concurrent workshop paper states the same criterion, and also the range of mean effects over pairings \citep{nakhwa2026}. Proposition~\ref{prop:pert-cycle} predicts each rectangle sum from gradients (Section~\ref{sec:perturbation}).

\paragraph{Effects read through fixed weights cannot depend on the pairing.} Suppose the score reads the component's activation $H$ through fixed weights, $s(u,H)=s_0(u)+w^\top H$. Then the component's mean effect is the same under every pairing that uses each recipient and each donor as often as before. One such case patches GPT-2's final normalized residual stream and scores the logit difference between two fixed names. Its rectangle sums are zero within numerical tolerance, so it serves as a ready negative control.

\begin{proof}
With $s(u,H)=s_0(u)+w^\top H$, the patching effect is $h(u,v)=w^\top H(v)-w^\top H(u)$. This is condition (2) of Proposition~\ref{prop:cycle} with $a_u=-w^\top H(u)$ and $b_v=w^\top H(v)$, and the mean $\sum_u a_u\mu_u+\sum_vb_v\nu_v$ does not involve the coupling, for any admissible set $E$.
\end{proof}

\subsection{Certifying a Claim from Sampled Logs}\label{sec:sample}

A claim can also be certified from shares counted in a finite log. Fix the exact facts $Aq=b$. Before reading the logs, choose a group of categories $G$, such as ``name requests''. Let $q^\star$ be today's true traffic mix. From $n$ logged requests, let $[m^-_n,m^+_n]$ be a $1-\alpha$ Clopper--Pearson interval for the group's true share $q^\star(G)$.

\begin{proposition}[Certificate with one sampled statistic]\label{prop:sample}
In words: replace an exact share by its confidence interval and solve the same linear programs. Their range contains today's average of the catalog effects with at least the interval's confidence, whatever the true mix; it covers today's true average effect when the catalog effects equal today's effects; Proposition~\ref{prop:double} relaxes this (Section~\ref{sec:shift}). Formally, suppose today's traffic satisfies the exact facts, $Aq^\star=b$; these facts do not include $G$'s share; and the $n$ logged requests are independent draws from $q^\star$. Then, with $\Q_n=\{q\ge0:Aq=b,\ m^-_n\le q(G)\le m^+_n\}$, the interval $[\min_{q\in\Q_n}h^\top q,\ \max_{q\in\Q_n}h^\top q]$ contains $\mathbb E_{q^\star} h$ with probability at least $1-\alpha$, and likewise for a ranking difference.
\end{proposition}

\begin{proof}
On the event $q^\star(G)\in[m^-_n,m^+_n]$, which has probability at least $1-\alpha$, the true population is feasible in $\Q_n$, so $\mathbb E_{q^\star}h=h^\top q^\star$ lies between the extremes over $\Q_n$. The group $G$ is fixed before the logs are read, so no selection correction is needed.
\end{proof}

\noindent A claim that rests on $k$ sampled shares, with $k$ fixed before the logs are read, needs each interval at level $1-\alpha/k$. By the union bound, all of them cover their shares at once with probability at least $1-\alpha$, and the proposition holds unchanged. Every certificate in the paper that uses counts alone is computed this way. This computation treats the logged requests as independent draws from the day's traffic. If no traffic mix fits all the intervals, CircuitPERTURB reports the logs as inconsistent.

\subsection{Choosing the Evidence a Claim Needs}\label{sec:planning}

A claim's range can narrow with each statistic the team logs. Proposition~\ref{prop:partition} says by how much. Suppose the logs give each request type's share $m_g$. On Example A's day (Section~\ref{sec:population}) these are 0.343 name, 0.241 number and 0.416 copy. The logs do not say how a type's traffic splits among its conditions $\omega$, here with and without a preamble. A type's \emph{spread} $\operatorname{range}(d\mid g)$ is the largest $d$ inside the type minus the smallest. A candidate statistic $k$ splits one type $g_k$ into two parts, such as name requests without and with a preamble. It reports $\beta_k$, the share of the type's traffic in the second part.

\begin{proposition}[Partition bounds and evidence planning]\label{prop:partition}
In words: when the logs fix each type's share, the claim's lowest possible value puts each type's traffic on the condition where $d$ is smallest, and its highest possible value on the condition where $d$ is largest. Logging a statistic that splits one type narrows the gap between them by that type's share times the spread the split removes. This holds whichever other such statistics are logged, as long as each splits a different type. So the $J$ statistics with the largest gains give the narrowest range that any $J$ statistics can. Formally, let the evidence consist of the shares $m_g$ of the types $g$ in a partition $\mathcal G$ of the conditions, and nothing else. For any effect difference $d$,
\begin{equation}\label{eq:partition}
L=\sum_{g\in\mathcal G}m_g\min_{\omega\in g}d(\omega),\qquad U=\sum_{g\in\mathcal G}m_g\max_{\omega\in g}d(\omega).
\end{equation}
If statistic $k$ splits type $g_k$ into parts $g_k^0$ and $g_k^1$ with shares $m_{g_k}(1-\beta_k)$ and $m_{g_k}\beta_k$, with at most one statistic per type, releasing it narrows $U-L$ by
\begin{equation}\label{eq:gain}
\Delta_k=m_{g_k}\Bigl[\operatorname{range}(d\mid g_k)-(1-\beta_k)\operatorname{range}(d\mid g_k^0)-\beta_k\operatorname{range}(d\mid g_k^1)\Bigr]\ \ge\ 0,
\end{equation}
regardless of the other statistics, and releasing the $J$ statistics with the largest $\Delta_k$ minimizes the width among all $J$-statistic releases.
\end{proposition}

\begin{proof}
Every feasible population places mass exactly $m_g$ on member $g$, and nothing constrains the mass inside $g$. Its contribution to the mean of $d$ therefore lies in $[m_g\min_g d,\ m_g\max_g d]$, and placing all of $g$'s mass on a minimizing (maximizing) condition attains the bound independently in every member, which gives~\eqref{eq:partition}. The width is $U-L=\sum_g m_g\operatorname{range}(d\mid g)$. Releasing statistic $k$ replaces $g_k$ by two members with shares $m_{g_k}(1-\beta_k)$ and $m_{g_k}\beta_k$, which changes the width by $-\Delta_k$ in~\eqref{eq:gain}. The range of $d$ on a subset is at most its range on $g_k$, and $(1-\beta_k)+\beta_k=1$, so $\Delta_k\ge0$. Distinct statistics refine distinct members, so a release $S$ has width $W(\emptyset)-\sum_{k\in S}\Delta_k$. Minimizing the width over releases of size $J$ is maximizing $\sum_{k\in S}\Delta_k$, which the $J$ largest gains achieve.
\end{proof}

\noindent In the example, $d$ lies in $[-0.023,+0.058]$ before any statistic is logged. This range is 0.081 wide. Name requests have spread $0.549-0.380=0.169$. Logging their preamble share leaves single conditions, so the gain is $\Delta=0.343\times0.169=0.058$. Logging the number requests' preamble share gains $0.241\times(0.636-0.542)=0.023$. Logging the copy requests' preamble share gains nothing. With the two useful statistics logged, the range closes and the claim is decided. The proposition ranks statistics by the range's width, and this has two limits. The statistic that narrows the range most need not be the first to move the whole range to one side of zero. Also, a gain uses the target's share $\beta_k$, which is unknown until it is logged (online supplement).

\paragraph{The source-only planner.} The planner orders the candidate statistics before any of them is logged. In Example A, it does not know the day's preamble share of name requests. It evaluates~\eqref{eq:gain} with the prompt set's shares in place of the unknown $\beta_k$. The team then logs statistics in that order until the claim is certified. The LLM studies use one order for all days, ranked by spread alone. This order is~\eqref{eq:gain} at the prompt set's equal type shares. In the example it is name, number, copy. By Proposition~\ref{prop:partition}, this order gives the narrowest ranges when the target's shares match the prompt set's. With this order, a claim also needs as few statistics as with an \emph{oracle} that knows the target and searches every subset of the menu of candidate statistics. This holds on 1,974 of the 1,978 small-transformer targets that need a statistic (Section~\ref{sec:source-only}). It holds in 28 of the 30 GPT-2 cases that need a statistic (Section~\ref{sec:mixed}). An exploratory check put each day's logged shares into~\eqref{eq:gain}. With these shares, the planner matches the oracle in all 2,226 LLM cases, each one pair of components on one day (online supplement).

\subsection{Noisy and Shifted Component Effects}\label{sec:shift}\label{app:more-certs}

\paragraph{Measured effects.} A component's effect in each condition is often known only up to an interval. Write $\underline h_\omega\le h_\omega\le\overline h_\omega$ for bounds on the effect in condition $\omega$ that hold together on an event $\mathcal E$. In the studies, each category's bounds are its measured mean minus and plus the shift margin. Statistical intervals such as CIF's \citep{asiaee2026} can be used directly.

\begin{proposition}[Certificate with measured effects]\label{prop:double}
In words: when each catalog effect is known only up to an interval, use the intervals' lower ends where the certificate takes a minimum and their upper ends where it takes a maximum. The certificate then holds for every traffic mix the evidence allows and every effect value the intervals allow. Formally, on $\mathcal E$, for every $q\in\Q$,
\begin{equation}\label{eq:double}
\min_{q\in\Q}\underline h^\top q\ \le\ h^\top q\ \le\ \max_{q\in\Q}\overline h^\top q.
\end{equation}
For a ranking of components $c$ and $c'$, use the bounds $\underline d_\omega=\underline h^c_\omega-\overline h^{c'}_\omega$ and $\overline d_\omega=\overline h^c_\omega-\underline h^{c'}_\omega$ on the difference. A positive lower bound certifies the ranking for every consistent population and every consistent effect. The endpoints are sharp over the Cartesian product of the effect intervals and the admissible set $\Q$: when every effect vector in $\prod_\omega[\underline h_\omega,\overline h_\omega]$ may occur with every mix in $\Q$, each endpoint is attained.
\end{proposition}

\begin{proof}
On $\mathcal E$, every nonnegative $q$ satisfies $\underline h^\top q\le h^\top q\le \overline h^\top q$, and taking the extremes over $\Q$ gives~\eqref{eq:double}. The ranking bounds follow coordinatewise from $h^c-h^{c'}\in[\underline h^c-\overline h^{c'},\,\overline h^c-\underline h^{c'}]$. When every effect vector in the product of the intervals may occur with every $q\in\Q$, setting $h=\underline h$ (or $h=\overline h$) together with an optimizing $q$ attains each endpoint.
\end{proof}

\noindent A claim can rest on statistical effect bounds and statistical logged shares at once. A union bound then combines their confidence levels. The online supplement derives, in closed form, each reason a claim can stay undecided, on small networks whose effects are known exactly.

\paragraph{Prompt shift.} A component's effect can also move when the prompts inside a category shift. Such a shift acts like a change of traffic mix inside a category. By~\eqref{eq:state}, moving a share of prompts moves the average by at most that share times the spread. Split the traffic into \emph{leaves} $\ell$, the finest categories in use, with target shares $m_\ell$. For the GPT-2 claim, the leaves are the four combinations of opening and verb. Inside leaf $\ell$, the catalog's prompts $z$ differ only in their names: the subject, the answer name and the corrupting name. They have a known mix $p_\ell$ and effect differences $h_\ell(z)\in[-1,1]$. The target's mix $q_\ell$ may differ from the catalog's in at most a share $\varepsilon_\ell$ of the leaf's prompts. This distance is the total variation: $\mathrm{TV}(q_\ell,p_\ell)=\tfrac12\sum_z|q_\ell(z)-p_\ell(z)|\le\varepsilon_\ell$.

\begin{proposition}[Certificate robust to prompt shift]\label{prop:tv}
In words: if the mix of the catalog's prompts inside each category may shift by up to a share $\varepsilon$, the worst case moves that share from the prompts that favor the claim most onto the catalog prompt that hurts it most, and the best case does the reverse. The sharp range adds up these per-category cases, weighted by the categories' shares, and the critical radius is the smallest share at which the certificate can fail, because a tie becomes possible. If the evidence leaves the categories' shares open, the worst case is also taken over the shares, and it sits at an extreme mix. Formally, with known shares the sharp range is
\begin{equation}\label{eq:tv}
\Bigl[\sum_\ell m_\ell\min_{\mathrm{TV}(q_\ell,p_\ell)\le\varepsilon_\ell}q_\ell^\top h_\ell,\ \
\sum_\ell m_\ell\max_{\mathrm{TV}(q_\ell,p_\ell)\le\varepsilon_\ell}q_\ell^\top h_\ell\Bigr].
\end{equation}
Each extremum is attained by a greedy mass transfer. With a common radius $\varepsilon$, the \emph{critical radius} $\varepsilon_*$ is the smallest radius at which zero enters the range. If zero never enters, the ranking holds under every within-leaf redistribution over the support. For a claim with a practical threshold $\gamma$, replace zero by $\gamma$ for a positive claim and by $-\gamma$ for a negative one. When the evidence fixes the shares only up to a polytope $\mathcal M$ of share vectors $m$, write $a_\ell(\varepsilon)$ and $b_\ell(\varepsilon)$ for the per-leaf minimum and maximum in~\eqref{eq:tv}. The sharp range then runs from $\min_{m\in\mathcal M}\sum_\ell m_\ell a_\ell(\varepsilon)$ to $\max_{m\in\mathcal M}\sum_\ell m_\ell b_\ell(\varepsilon)$, both ends are attained at corners of $\mathcal M$, and, if the range excludes zero at $\varepsilon=0$, the critical radius is the smallest critical radius among the corners.
\end{proposition}

\begin{proof}
With the leaf masses fixed, every admissible law factors as $q(\ell,z)=m_\ell q_\ell(z)$ with a separate TV constraint per leaf. The objective $\sum_\ell m_\ell q_\ell^\top h_\ell$ separates across leaves, so the extremes add, which gives~\eqref{eq:tv}. Within one leaf, maximizing $q^\top h$ over $\mathrm{TV}(q,p)\le\varepsilon$ is a finite linear program. Move mass $\varepsilon$ to a point of maximal effect, taking it first from the points of smallest effect, until the budget is spent or the maximal point holds all the mass. Swapping any removed unit of mass for one taken from a larger-effect point cannot raise the objective, so the transfer is optimal; the reverse transfer gives the minimum. The argument never uses $p(z)>0$, so it holds unchanged when the support includes points of zero catalog mass, which gives the replacement version. The TV balls grow with $\varepsilon$, so the ranges are nested and the critical radius is well defined. If the shares are known only to lie in a polytope $\mathcal M$, the admissible laws are the union over $m\in\mathcal M$ of the fixed-share sets, so the sharp range is the union of the ranges~\eqref{eq:tv}. This union is an interval, because the admissible laws form a convex set: with $m_\ell=\sum_z q(\ell,z)$, the constraint $\tfrac12\sum_z|q(\ell,z)-m_\ell p_\ell(z)|\le\varepsilon m_\ell$ is convex in $q$. Each end of~\eqref{eq:tv} is linear in $m$, and a linear function on a polytope takes its extremes at corners. Each corner's lower end falls and its upper end rises as $\varepsilon$ grows, so zero first enters the union at the smallest corner radius. On 15 random instances, five each with support sizes 4, 8 and 64, and both extrema of each, the greedy extrema match an independent HiGHS linear program.
\end{proof}

\paragraph{Replacement by new prompts.} A claim must also survive new prompts, such as new names or a new wording, that replace a share $\varepsilon$ of each leaf. The effect differences of these new prompts can lie anywhere in $[-1,1]$. To cover this case, add to each leaf one point with zero catalog mass: at $-1$ for the lower end and at $+1$ for the upper end. The same greedy transfer and the same proof then give the sharp range. Take the GPT-2 claim of Section~\ref{sec:gpt2} and every mix its two logged rates allow. Its critical radius is $\varepsilon_*=0.378$. Its replacement radius, the share of new prompts at which a tie becomes possible, is 0.229. So the claim's sign survives any reweighting of less than 37.8\% of every category among the catalog's prompts. It also survives replacing less than 22.9\% of every category with new prompts. Both radii are later computations, not preregistered (online supplement).

\subsection{Head Rankings in Small Transformers, Checked against the Exact Truth}\label{sec:showcases}

In small trained transformers, every claim about a head pair can be checked against the exact truth. The task has few enough prompts to list them all. This study was not preregistered.

\paragraph{Model and task.} Eight two-layer transformers, trained from scratch with seeds 40--47, each answer all 512 prompts of a small task correctly. Each prompt has nine tokens: a start token, the request's urgency $U$, whether the retrieved documents conflict ($C$), the previous policy value $O$, the current value, three filler tokens and a query. The model should answer an urgent request with the current value and any other request with the previous one. The 512 prompts fall into four \emph{types} given by $(U,C)$. For each model, a fixed rule applied to a separate pilot sample picks the head pair whose ranking is most at risk from the prompt mix. A head's effect is the drop in the probability of the correct answer when its attention output is set to zero.

\paragraph{Head rankings certified with as few statistics as an oracle.}\label{sec:source-only}\label{sec:checkpoints} Beyond the type shares, a head ranking can draw on four candidate statistics, the menu: the share of prompts with $O=1$ in each type. The planner ranks them by~\eqref{eq:gain}, assuming the prompt set's even split inside each type. The oracle searches all 16 subsets of the menu. We drew 500 random targets for each of the eight models, 4,000 in all. With the whole menu logged, the head ranking is certified on 3,978 of them. On seeds 41, 44, 45 and 47, the type shares alone certify all 2,000 targets, so no statistic is needed. The other 1,978 certified targets need at least one statistic. On 1,974 of them, the planner logs as few statistics as the oracle. Seeds 42, 43 and 46 need exactly one statistic on each of their 1,500 targets. The planner's first pick certifies every one of them. On seed 40, the planner matches the oracle on 474 of 478 targets. On the other four, it needs one more. Averaged over the certified targets, the planner logs 0.546 statistics per target. The oracle logs 0.544. A fixed order logs 1.37, and the whole menu holds 4. On the remaining 22 targets, all on seed 40, no subset certifies the ranking, and CircuitPERTURB says so. CircuitPERTURB is the first method that chooses which statistic to log next for a circuit claim. It also certifies the size of the heads' difference, not only its sign. For seed 45 with all four statistics logged, the two heads differ by $[-0.0017,-0.0009]$. Their difference is certified \emph{negligible} at $\gamma=0.01$. On four fixed targets the planner again matches the oracle, in all 32 cases (online supplement, with a breakdown by model).

\paragraph{Ranking heads by buying statistics instead of running ablations.}\label{sec:finite}\label{fig:finite} Two heads can be ranked on sampled target prompts in two ways. One way ablates the heads on those prompts, which is a direct audit. The other counts a few prompt properties and certifies from the counts, with no intervention. Take seed 40 with exact type shares. CircuitPERTURB counts the planner's first one, two or four statistics in $n$ sampled target prompts. It puts Clopper--Pearson intervals on the counts and certifies with Proposition~\ref{prop:sample}. Each count is a rate within one type. With exact type shares, its interval $[\beta^-,\beta^+]$ bounds that part's share between $m_g\beta^-$ and $m_g\beta^+$. The interval is valid given how many of the type's prompts were sampled, so the proof of Proposition~\ref{prop:sample} applies unchanged. Its catalog costs 1,024 head ablations, paid once. Direct ablation ablates both heads on every sampled prompt and puts an empirical-Bernstein or Hoeffding interval on the mean. Each setting runs 1,200 times. With four statistics and 192 target prompts, CircuitPERTURB certifies the head ranking in 56.5\% of runs; direct ablation certifies it in at most 3.7\%. With 384 target prompts, CircuitPERTURB certifies the ranking in 94.5\%; direct ablation certifies it in at most 65.5\%. The two methods match from 768 prompts on. At that size, direct ablation costs 1,536 head ablations per target. With one statistic and 384 target prompts, CircuitPERTURB certifies about as many runs as direct ablation, 63.9\% against at most 65.5\%. From 768 prompts on, direct ablation certifies at least as many, because a certificate can be no narrower than the range its statistics allow. No certificate named the wrong head in 50,400 runs. On a near-tie target, where the heads truly differ by $+0.025$, CircuitPERTURB abstains in at least 91\% of runs. With 3,072 prompts, direct ablation certifies 68.5\% of runs, so it is the better tool there.

\section{Physics for AI: Interventions on Components Are Perturbations}\label{sec:perturbation}\label{app:physics}

A component's role shows in how the network's output responds when something inside the network changes. Activation patching, ablation and attribution patching work this way. Physicists probe a nucleus the same way: they fire particles at it and measure how they scatter. Two kinds of change, or perturbation, appear in this paper. A patch changes the signal that one component carries. New traffic changes the mix of prompts the model receives.

A deep neural network embeds an input $u$ as $x_0(u)$, passes it through layers $x_k=F_k(x_{k-1};u)$, $k=1,\ldots,L$, and ends in a scalar score $s=\phi(x_L)$. In a transformer, each attention or MLP sublayer counts as one layer, and $x_k$ is the residual stream at every token position after it. The second argument $u$ lets a layer read the input directly; a transformer layer needs only $x_{k-1}$. The readout $\phi$ can also depend on $u$, for example through the two names whose logits it compares. Nothing below changes, because $u$ is held fixed in every expansion. An intervention site is one part of layer $l$: a block of coordinates of $x_l$, or a component whose output is added to $x_l$, such as an attention head. On input $u$ the site carries the signal $H(u)\in\mathbb R^m$. The linear map $E_l$ writes a change of this signal into layer $l$. For a block of coordinates, $E_l$ puts the change into the block and zeros elsewhere. For an attention head, $E_l$ adds the change to the residual stream, where the head's output is added. Forcing the site to carry $H$ sets layer $l$ to $\iota_u(H)=x_l(u)+E_l[H-H(u)]$. The later layers then run as usual, and
\begin{equation}
s(u,H)=\phi\circ F_L(\,\cdot\,;u)\circ\cdots\circ F_{l+1}(\,\cdot\,;u)\,\bigl(\iota_u(H)\bigr)
\end{equation}
is the patched score. In Example B, the \emph{recipient} $u$ is a corrupted prompt and the \emph{donor} $v$ is a clean one. The signal $H$ is the output vector of attention head 9.9 at every token position. The score $s$ is the probability of the correct name against the subject: the sigmoid of their logit difference. Throughout, $\|\cdot\|$ is the Euclidean norm on vectors and the operator norm it induces on matrices.

\textbf{Interventions as perturbations.} The site's signal moves by a finite amount, $\delta_{uv}=H(v)-H(u)$, when a donor $v$ is patched in. Zero-ablation is the change $\delta=-H(u)$. Mean-ablation is the change $\delta=\bar H-H(u)$, where $\bar H$ is the site's mean signal over a set of prompts. The \emph{patch effect} is the change in score that a patch causes:
\begin{equation}\label{eq:s-effect}
h(u,v)=s\bigl(u,H(u)+\delta_{uv}\bigr)-s(u,H(u)).
\end{equation}

\textbf{Smoothness.} A component's signal must enter the score smoothly for the exact identities and bounds of Sections~\ref{sec:s-linear} and~\ref{sec:s-pairing} to hold. The score $s(u,\cdot)$ must be twice continuously differentiable on each patch segment used, $\{H(u)+t\delta_{uv}:t\in[0,1]\}$. The bound~\eqref{eq:s-third} needs its Hessian to be Lipschitz along the whole segment, not only near the unpatched run. The $O(\|\delta\|^3)$ remainder of Proposition~\ref{prop:s-series} needs one degree more: near the unpatched run, every layer map $F_k$ after the site, and the readout $\phi$, must have a locally Lipschitz second derivative. Three continuous derivatives guarantee both, and two do not (online supplement). GPT-2, Pythia and Qwen2.5 meet both conditions everywhere. Their activations and softmaxes are infinitely differentiable, and so are their normalizations, because the small constant $\epsilon$ under the square root keeps the denominator positive. On a bounded segment the constant $M$ of~\eqref{eq:s-third} is therefore finite. In ReLU networks the expansions hold only when the whole segment stays inside one activation region. The series applies to the logit difference and the probability, not to the clipped restoration score of the article's Methods, which is not smooth. The exact results of Section~\ref{sec:contracts} hold everywhere, in ReLU networks too.

\subsection{How a Component's Change Reaches the Output: The Perturbation Series}\label{sec:s-series}

A change at the component travels along the \emph{clean trajectory}: the layer states of the unpatched run on the recipient $u$. Here ``clean'' means unpatched; it does not refer to the clean prompt. Write $J_k=\partial F_k/\partial x_{k-1}$ for the Jacobian of layer $k$ along it. The product $J_{b\leftarrow a}=J_b J_{b-1}\cdots J_{a+1}$ carries a perturbation from layer $a$ to layer $b$, with $J_{a\leftarrow a}=I$. Let $D^2F_k[\cdot,\cdot]$ be the second derivative (Hessian tensor) of layer $k$ along the clean trajectory. A perturbation $\delta$ of the site enters layer $l$ as $E_l\delta$. As shorthand, $J_{k\leftarrow l}\,\delta$ means $J_{k\leftarrow l}E_l\,\delta$.

\begin{proposition}[Second-order series]\label{prop:s-series}
In words: a small patch at one layer reaches the output in two ways. At first order it is carried straight through the later layers by their Jacobians; at second order it is bent once on the way, by one layer's nonlinearity, and the second-order term sums over the layer where the bend happens. What is left shrinks like the cube of the patch, provided each layer's curvature changes at a bounded rate. Formally, let every layer map after the site have a locally Lipschitz second derivative near the clean trajectory. Then, for small $\delta$, perturbing the site by $\delta$ changes the last layer by
\begin{equation}\label{eq:s-series}
\Delta x_L=J_{L\leftarrow l}\,\delta+\tfrac12\sum_{k=l+1}^{L}J_{L\leftarrow k}\,D^2F_k\bigl[J_{k-1\leftarrow l}\,\delta,\;J_{k-1\leftarrow l}\,\delta\bigr]+O(\|\delta\|^3).
\end{equation}
If the layer maps are only twice continuously differentiable, the same expansion holds with remainder $o(\|\delta\|^2)$.
\end{proposition}

\begin{proof}
Expand each layer to second order. Because $D^2F_k$ is locally Lipschitz, Taylor's theorem gives $\Delta x_k=J_k\Delta x_{k-1}+\tfrac12D^2F_k[\Delta x_{k-1},\Delta x_{k-1}]+O(\|\Delta x_{k-1}\|^3)$, with $\Delta x_l=E_l\delta$; with a second derivative that is only continuous, the remainder is $o(\|\Delta x_{k-1}\|^2)$. Every $\Delta x_k$ is $O(\|\delta\|)$, since each layer map is locally Lipschitz, so every layer's remainder is $O(\|\delta\|^3)$, or $o(\|\delta\|^2)$ in the weaker case, and stays so when the later Jacobians carry it forward. Collect orders in $\delta$. At first order, $\Delta x_k^{(1)}=J_k\Delta x_{k-1}^{(1)}$, so $\Delta x_k^{(1)}=J_{k\leftarrow l}\delta$. At second order, $\Delta x_k^{(2)}=J_k\Delta x_{k-1}^{(2)}+\tfrac12D^2F_k[\Delta x_{k-1}^{(1)},\Delta x_{k-1}^{(1)}]$ with $\Delta x_l^{(2)}=0$. Unrolling this linear recursion gives the sum in~\eqref{eq:s-series}: the second-order term generated at layer $k$ is then carried forward by $J_{L\leftarrow k}$.
\end{proof}

\noindent The component's effect on the score follows from one more expansion, of the readout at $x_L$: $\Delta s=\nabla\phi^\top\Delta x_L+\tfrac12\Delta x_L^\top\nabla^2\phi\,\Delta x_L+O(\|\delta\|^3)$. Physicists know \eqref{eq:s-series} as the tree-level perturbation series of a deterministic nonlinear map; systems theory calls the same series a Volterra series. Depth plays the role of time, and the patch is the initial condition. The Jacobian chains $J_{b\leftarrow a}$ are linearized propagators around the unpatched run: they carry a perturbation forward linearly, with no interaction. Each layer Hessian $D^2F_k$ is a vertex, where two first-order perturbations meet. The second-order term sums over the layer where this single interaction happens. Higher orders follow from the Fa\`a di Bruno formula. The analogy is one of structure only. There is no Hamiltonian or unitarity, and the ``time'' is discrete.

\paragraph{Routing switches in MoE LLMs, read with depth as time.} Study 14 fits this picture. Zeroing an expert perturbs the run at its layer, and every later router is a step at which a token can be sent to other experts. In time-dependent perturbation theory, a perturbation can move a system into another state, and that transition changes smoothly with the perturbation, so a series can follow it. A routing switch is different: the output jumps, and no series built around the original route can follow a jump. Where no later routing changes, attribution patching's error is 4--31\% of the size of the zeroing effect; where one changes, it is 58--88\% (Table~\ref{si:tab:moe-ap}). Switches grow with the routers ahead. From the last layer there are none, because no router follows. From a middle layer they occur in 88\% and 98\% of tests (OLMoE's layer 7, with 8 routers ahead; Qwen1.5-MoE's layer 11, with 12), and from the first layer in 98\% and 99.7\% (15 and 23 routers ahead). This is a structural reading, like the rest of this section, not a physical model of the network.

\textbf{First order is linear response.}\label{sec:s-linear} A component's linear response is set by the gradient $g_u=\nabla_H s(u,H(u))=E_l^\top J_{L\leftarrow l}^\top\nabla\phi$ of the score with respect to its signal. One backward pass computes it. The component's patch effect then splits exactly into a gradient term and a curvature term:
\begin{equation}\label{eq:pert}
h(u,v)=s(u,H(v))-s(u,H(u))=g_u^\top\delta_{uv}+\tfrac12\,\delta_{uv}^\top K\,\delta_{uv},
\end{equation}
where $K$ is the Hessian of the score, its curvature, at a point between $H(u)$ and $H(v)$. Taylor's theorem in Lagrange form, applied to $t\mapsto s(u,H(u)+t\delta)$ on $[0,1]$, gives the exact identity
\begin{equation}\label{eq:s-lagrange}
h(u,v)=g_u^\top\delta_{uv}+\tfrac12\,\delta_{uv}^\top K_u(\xi)\,\delta_{uv},\qquad K_u(\xi)=\nabla_H^2 s\bigl(u,H(u)+\xi\delta_{uv}\bigr),
\end{equation}
for some $\xi\in(0,1)$. Studies 9 and 13 take the Hessian at $H(u)$ instead. Their second-order predictions are therefore approximations. Equation~\eqref{eq:s-third} below bounds their error in principle. Its constant $M$ is not computed, so the error is measured against exhaustive patching. The first-order term $g_u^\top\delta_{uv}$ is the score's linear response. Attribution patching computes this term, with one forward and one backward pass per recipient and one forward pass per donor, instead of one forward pass per patch \citep{nanda2023attribution}. Response theory of the residual stream treats single patch effects the same way \citep{olivieri2026}. If $\|K_u\|\le\kappa$ on the segment, the curvature term is at most $\tfrac{\kappa}{2}\|\delta_{uv}\|^2$. Linear response is therefore least accurate for large patches (such as zero-ablation of a strongly active head) and across a ReLU kink, where no finite $\kappa$ exists. It also fails, in relative terms, where a patch moves the score out of a saturated softmax or sigmoid: the gradient there is nearly zero, so the first-order term misses most of the change (Section~\ref{sec:first-order}).

\paragraph{Why the series stops at second order.}\label{sec:s-third} The second-order form~\eqref{eq:s-lagrange} is exact, but only at an unknown intermediate point $\xi$ that depends on $u$ and $v$ and cannot be computed. This form holds for a scalar score. The predictions take the Hessian at $H(u)$ instead. Their error is then controlled by how fast the curvature changes along the patch. Let $K_u(t)=\nabla_H^2s\bigl(u,H(u)+t\delta_{uv}\bigr)$, and let $M$ satisfy $\|K_u(t)-K_u(0)\|\le M\,t\,\|\delta_{uv}\|$ for $t\in[0,1]$, in operator norm. A Lipschitz constant of $H\mapsto\nabla_H^2 s(u,H)$ on the segment is such an $M$. Then
\begin{equation}\label{eq:s-third}
\Bigl|\,h(u,v)-g_u^\top\delta_{uv}-\tfrac12\,\delta_{uv}^\top K_u(0)\,\delta_{uv}\Bigr|\le\frac{M}{6}\,\|\delta_{uv}\|^{3}.
\end{equation}
\emph{Proof.} Taylor's theorem with integral remainder gives $h(u,v)-g_u^\top\delta_{uv}=\int_0^1(1-t)\,\delta_{uv}^\top K_u(t)\,\delta_{uv}\,dt$. Because $\int_0^1(1-t)\,dt=\tfrac12$, the left side of~\eqref{eq:s-third} equals $\bigl|\int_0^1(1-t)\,\delta_{uv}^\top\bigl(K_u(t)-K_u(0)\bigr)\delta_{uv}\,dt\bigr|\le M\|\delta_{uv}\|^3\int_0^1(1-t)\,t\,dt=\tfrac M6\|\delta_{uv}\|^3$. $\square$

\noindent Three facts make a third-order term unnecessary here. First, every pairing verdict the paper computes from gradients matches exhaustive patching at first order: the 48 verdicts of Studies~7 and~9 and the 32 pairing-dependence detections of Study~13 (Sections~\ref{sec:first-order} and~\ref{sec:study13-physics}). A higher-order term can change a verdict only where it exceeds the verdict's margin. Margins can be thin: through the sigmoid, second order reproduces 47 of the 48 verdicts, and its one miss is a verdict measured at 0.09, close to its threshold of 0.10 (Section~\ref{sec:first-order}). Table~\ref{tab:verdict-safety} shows which verdicts the measured errors guarantee. Second, each second-order prediction is compared with exhaustive patching. On the logit-difference scale, its error is the total contribution of the third and all higher orders. On the probability scale, that contribution passes through the sigmoid. The reported errors are medians of relative errors of pairing interactions. A pairing interaction adds two patch effects and subtracts two, so their errors can partly cancel. Through the sigmoid, the median second-order error is 0.2--2.8\% at 7B, and 1.2--11.4\%, 7.4--10.1\% and 3.9--23.1\% on GPT-2, Qwen2.5-0.5B and Qwen2.5-1.5B (Table~\ref{tab:s13-physics}). Third, the sigmoid is applied exactly, so the only truncation is in the logit difference. Because the sigmoid's slope is at most $\tfrac14$, the probability error of one patch is at most a quarter of its logit-difference error. A third-order term, $\tfrac16D^3s[\delta,\delta,\delta]$, is computable with one more nested derivative; it was not computed. No finite order helps where the score is not smooth. In an MoE LLM, zeroing an expert at the first or a middle layer can switch a later router, and the score can jump. At the last layer no router follows, and the error comes from the curvature of a large patch (Section~\ref{sec:moe-details}).

\paragraph{Which gradient verdicts the measured errors guarantee (exploratory, not preregistered).}\label{sec:verdict-safety} Agreement with exhaustive patching shows that the gradient verdicts were right, not that they had to be. Whether they had to be right depends on their margins. Let $e_{uv}=h_{uv}-\hat h_{uv}$ be the error of a prediction $\hat h$ for the pair $(u,v)$, and let $E$ be the allowed pairing graph. Take any admissible coupling $\pi\in\Pi_E(\mu,\nu)$ (Section~\ref{sec:pairing}): $\pi\ge0$, supported on $E$, with the fixed marginals $\mu$ and $\nu$. The marginals each sum to one, so $\sum_{u,v}\pi_{uv}=1$, and
\begin{equation}\label{eq:s-verdict}
\Bigl|\sum_{u,v}\pi_{uv}h_{uv}-\sum_{u,v}\pi_{uv}\hat h_{uv}\Bigr|\le\sum_{u,v}\pi_{uv}|e_{uv}|\le A_E:=\max_{\pi\in\Pi_E(\mu,\nu)}\sum_{u,v}\pi_{uv}|e_{uv}|\le\varepsilon_E:=\max_{(u,v)\in E}|e_{uv}|.
\end{equation}
$A_E$ is the optimum of an assignment problem on $|e|$. Because $|\max f-\max g|\le\max|f-g|$, the predicted largest and smallest mean effects over allowed pairings each differ from the measured ones by at most $A_E$. Each verdict has a slack $\eta$, its margin. The verdict holds when $\eta>0$ or when $\eta\ge0$, as its own rule states. For example, the verdict ``of the two heads, 9.9 has the higher importance score under every name-matched pairing'' has $\eta=\min d-\epsilon_{\rm tol}$ over name-matched pairings, where $\epsilon_{\rm tol}=5\times10^{-5}$ is the numerical tolerance on the probability scale. The bound for $\eta$ adds the bounds of the range ends and pairing means that $\eta$ uses, weighted by the absolute values of their coefficients. For a verdict on pairing interactions, the bound is the largest sum of $|e|$ over the four pairs of a rectangle. A verdict is guaranteed when the size of its predicted slack exceeds that bound. The inequality is strict, so the measured slack is then nonzero and has the predicted sign, under either rule at zero. A predicted slack equal to the bound guarantees nothing. Computing the bounds requires patching every pair.

\begin{table}[htbp]\centering\footnotesize\setlength{\tabcolsep}{4pt}
\caption{Which gradient verdicts the measured errors guarantee (exploratory, not preregistered). A verdict is guaranteed when the size of its predicted margin exceeds the error bound for its statistic, built from the largest single-pair error $\varepsilon_E$ or the largest pairing-average error $A_E$ of Equation~\eqref{eq:s-verdict}. Example B's first order is taken on the probability. The 32 detections are scored on the probability and on the logit difference; on the probability, both of their predictions pass through $\sigma$, and on the logit difference neither does.}\label{tab:verdict-safety}
\begin{tabular}{@{}>{\raggedright\arraybackslash}p{4.2cm}lcccc@{}}\toprule
Verdicts & Prediction & Verdicts & \begin{tabular}[b]{@{}c@{}}Agrees with\\ exhaustive patching\end{tabular} & By $\varepsilon_E$ & By $A_E$ \\\midrule
Example B, GPT-2 Small (Studies 7 and 9) & first order & 48 & 48 & 0 & 0 \\
 & first order through $\sigma$ & 48 & 47 & 4 & 9 \\
 & second order through $\sigma$ & 48 & 47 & 15 & 30 \\\addlinespace
Pairing dependence on four models (Study 13) & first order & 32 & 32 & 7 & 20 \\
 & second order (through $\sigma$ for $p$) & 32 & 32 & 13 & 27 \\\bottomrule
\end{tabular}
\end{table}

No guaranteed verdict is wrong. The one second-order miss fails the check: its margin is $7.8\times10^{-5}$, against a bound of 0.087. Of the four models, the guarantee is strongest at 7B, where both orders guarantee all 8 detections. With $A_E$, first order guarantees 0, 7, 5 and 8 of the 8 detections on GPT-2 and Qwen2.5-Instruct at 0.5B, 1.5B and 7B, and second order 3, 8, 8 and 8. At first order on GPT-2, no verdict is guaranteed. On the probability scale, the per-pair errors are heavy-tailed: the largest is 9 to 1,500 times the median. At first order, Example B's largest single-pair errors are 0.49--0.91 in probability. The margins are 0.0001--0.07, except for the eight cycle-test verdicts, whose margins of 0.4--1.8 fall below their bound of four times the largest error. The 48 first-order verdicts match because a pairing averages 24 pairs and the large errors do not line up along one pairing. That is an empirical fact, not a guarantee. Two close verdicts are guaranteed at neither order. One says that the pairing with the largest mean effect lies inside the name-matched blocks; the predictions put the best pairing outside them only 0.00002--0.002 lower. The other is head 9.9's ``matched near the maximum'' item: the matched pairing's mean effect lies within a tenth of the width of the head's range over pairings, below its maximum.

The check needs every pair's error, because a sample maximum does not bound the true maximum. Of 576 pairs, a random sample must hold 548 pairs to contain the largest error with probability 0.95. To contain an error at or above the 99th, 95th or 90th percentile, it must hold 226, 56 or 28 pairs. On these data, the matched pairs plus 24--96 random pairs reach the true maximum in 4--28\% of draws at first order, and in 40--49\% for Example B at second order. Using the sample maximum as the bound would guarantee up to 1.7 more verdicts per draw than the true errors allow: 1.2--1.7 for Example B at second order, and 0.8--1.0 for the 7B detections on the logit difference at first order. None of these extra verdicts was wrong here, but nothing ensures that. Extrapolating by patch size, $|e_{uv}|\le c\,\|\delta_{uv}\|^2$ with $c$ taken from the sample, covers every pair in only 4--38\% of draws. Code and output: \nolinkurl{experiments/gradient_verdict_safety.py} and \nolinkurl{results/gradient_verdict_safety.json}.

\subsection{The Pairing Interaction of a Patched Component}\label{sec:s-pairing}

Whether a component's mean effect depends on the pairing is decided on loops that alternate between recipients and donors (the cycle test, Proposition~\ref{prop:cycle}). The smallest such loop is a rectangle of two recipients and two donors. Take recipients whose answer is Mary ($u$) and Sarah ($u'$), and donors whose answer is Mary ($v$) and Sarah ($v'$). The \emph{rectangle sum} $h_{uv}+h_{u'v'}-h_{uv'}-h_{u'v}$, the article's pairing interaction, compares the matched donors with the swapped ones.

\begin{proposition}[Pairing at first order]\label{prop:pert-cycle}
In words: the rectangle sum asks whether swapping two donors between two recipients changes the total effect. To first order, it is how differently the two recipients read the activation (their gradients) times how differently the two donors write it (their activations); the curvature term carries the rest, which is small for small patches. Formally,
\begin{equation}\label{eq:pert-cycle}
h_{uv}+h_{u'v'}-h_{uv'}-h_{u'v}=(g_u-g_{u'})^\top\bigl(H(v)-H(v')\bigr)+\rho,\qquad |\rho|\le\tfrac{\kappa}{2}\textstyle\sum_{e}\|\delta_e\|^2,
\end{equation}
where $e$ runs over the four patches and $\kappa$ bounds the score's curvature (Hessian norm) along them.
\end{proposition}

\noindent Up to the curvature term, a component's rectangle sum is the product of these two factors. Proposition~\ref{prop:s-cycle} proves this as its case $k=2$. The two factors have a physical reading. In electron scattering, in the first Born approximation, the cross section is the Mott cross section, set by the probe, times the square of the nucleus's form factor \citep{hofstadter1956}. Here, too, the network sets one factor (the recipients' gradients) and the probe sets the other (the donors' signals). The rectangle sum is a discrete mixed second difference. Many-body physics uses the same form, $E(A,B)-E(A,0)-E(0,B)+E(0,0)$, to isolate the interaction energy of two subsystems. Here the two subsystems are the recipient's context and the donor's signal. The case where they do not interact, $h_{uv}=a_u+b_v$, is exactly pairing invariance, under the condition of Proposition~\ref{prop:cycle}. Attribution-patching scores, combined over a rectangle's four patches, give exactly the first-order rectangle sum. They have not been used to test whether the pairing matters.

\begin{proposition}[Cycle sums at first order]\label{prop:s-cycle}
In words: around any loop of recipients and donors, the patch effects sum, to first order, to consecutive recipients' gradient differences times the donors' activations; the curvature term carries the rest, which is small for small patches. For a rectangle this is Proposition~\ref{prop:pert-cycle}. Formally, let $u_1,v_1,u_2,v_2,\ldots,u_k,v_k$ be an alternating cycle of the pairing graph, with indices modulo $k$. Then
\begin{equation}\label{eq:s-cycle}
\begin{gathered}
\sum_{i=1}^k\bigl[h(u_i,v_i)-h(u_{i+1},v_i)\bigr]=\sum_{i=1}^k\bigl(g_{u_i}-g_{u_{i+1}}\bigr)^\top H(v_i)+\rho,\\
|\rho|\le\frac{\kappa}{2}\sum_{i=1}^k\Bigl(\|\delta_{u_iv_i}\|^2+\|\delta_{u_{i+1}v_i}\|^2\Bigr),
\end{gathered}
\end{equation}
with $\kappa$ bounding the Hessian norm on all $2k$ patch segments. For a rectangle ($k=2$), the first-order term is $(g_u-g_{u'})^\top\bigl(H(v)-H(v')\bigr)$.
\end{proposition}

\begin{proof}
By~\eqref{eq:s-lagrange}, $h(u,v)=g_u^\top H(v)-a_u+r(u,v)$ with $a_u=g_u^\top H(u)$ and $|r(u,v)|\le\tfrac{\kappa}{2}\|\delta_{uv}\|^2$. In the alternating sum each recipient $u_i$ appears once with a plus sign (paired with $v_i$) and once with a minus sign (paired with $v_{i-1}$), so the terms $a_{u_i}$ cancel. The remaining first-order terms are $\sum_i\bigl[g_{u_i}^\top H(v_i)-g_{u_{i+1}}^\top H(v_i)\bigr]$. The remainders add to at most the stated bound. For $k=2$ the sum is $(g_{u_1}-g_{u_2})^\top H(v_1)+(g_{u_2}-g_{u_1})^\top H(v_2)=(g_{u_1}-g_{u_2})^\top(H(v_1)-H(v_2))$.
\end{proof}

\begin{proposition}[First-order pairing invariance]\label{prop:s-orth}
In words: to first order, donor pairing cannot change the result exactly when the differences between recipients' gradients are orthogonal to the differences between donors' signals. Formally, take a complete pairing graph with at least two recipients and two donors, and marginals $\mu$ and $\nu$ that give every recipient and every donor positive weight, so that the coupling $\mu_u\nu_v$ is positive on every pair, as Proposition~\ref{prop:cycle} requires. The first-order patch matrix $h^{(1)}(u,v)=g_u^\top H(v)-a_u$ is then pairing-invariant if and only if
\begin{equation}
\operatorname{span}\{g_u-g_{u'}\}\ \perp\ \operatorname{span}\{H(v)-H(v')\}.
\end{equation}
\end{proposition}

\begin{proof}
On a complete bipartite graph, rectangles span the cycle space (Proposition~\ref{prop:cycle}), so invariance holds exactly when every first-order rectangle sum $(g_u-g_{u'})^\top(H(v)-H(v'))$ vanishes. This sum is bilinear in the two differences. It vanishes for every $u,u',v,v'$ exactly when every vector of $\operatorname{span}\{g_u-g_{u'}\}$ is orthogonal to every vector of $\operatorname{span}\{H(v)-H(v')\}$.
\end{proof}

\textbf{Numerical check.} On all 1,000 random smooth networks we tested, the cycle sums stayed within the bound of Proposition~\ref{prop:s-cycle} (online supplement).

\textbf{Special cases.} A component's mean effect cannot depend on the pairing when the score reads its signal through fixed affine weights, $s=w^\top H+c_u$. Then $g_u=w$ and $\kappa=0$, so every cycle sum vanishes (Section~\ref{sec:pairing}). This matches the finding that patching interactions vanish in locally affine models \citep{vaidyanathan2026}. Now pass the readout through a scalar link, $s=\varphi(w^\top H+c_u)$. Then $g_u=\varphi'(z_u)\,w$ with $z_u=w^\top H(u)+c_u$. The gradient now differs between recipients, because the slope $\varphi'$ differs between them. So a component's mean effect on a probability can depend on the pairing even when the logits are affine in its signal (online supplement).

\subsection{How Traffic Moves a Claim: Populations as States}\label{sec:s-state}

A claim about one day is a claim about an average over the day's request categories. The day's traffic has a share $q_\omega$ in each category $\omega$. We call the vector $q$ of these shares the day's \emph{population}, or traffic mix; in physics it is the \emph{state}. Let $d(\omega)$ be the per-category effect difference between two components. The claim is about the average $\mathbb E_q d=\sum_\omega q_\omega d(\omega)$. The \emph{total variation} $\mathrm{TV}(q,p)=\tfrac12\sum_\omega|q_\omega-p_\omega|$ is the share of traffic that must switch category to turn population $p$ into $q$. The average is linear in the population, so
\begin{equation}\label{eq:state}
|\mathbb E_q d-\mathbb E_p d|\le \mathrm{TV}(q,p)\,\bigl(\max_\omega d(\omega)-\min_\omega d(\omega)\bigr).
\end{equation}
For head 9.9 against MLP~9, $d$ runs from $+0.549$ to $-0.636$ across categories (Section~\ref{sec:population}), a spread of 1.19. Suppose a day's traffic differs from the prompt set's mix in 10\% of its requests. Then the average of $d$ can move by at most $0.10\times1.19=0.12$.

\textbf{Classical states.} A claim's average effect has the form of a quantum expectation value. In that notation, a population $q$ on the condition set $\Omega$ is the diagonal density matrix $\rho_q=\operatorname{diag}(q)$. A per-category effect difference $d$, held fixed, is the diagonal observable $O_d=\operatorname{diag}(d)$. The average effect is then $\mathbb E_q d=\operatorname{Tr}(\rho_qO_d)$. A change of population perturbs the state, $\rho_q=\rho_p+\Delta$. The average changes by $\operatorname{Tr}(\rho_qO)-\operatorname{Tr}(\rho_pO)=\operatorname{Tr}(\Delta O)$, with no higher-order terms. So first order is exact for a claim's average, unlike for a component's response to a patch.

\begin{proposition}[Trace-distance bound]\label{prop:s-trace}
In words: two populations' average effects differ by at most the share of traffic that differs between them times the spread of the effect; for quantum states, the trace distance times the spread of the observable's eigenvalues. Formally, for density matrices $\rho,\sigma$ and a Hermitian observable $O$ with extreme eigenvalues $\lambda_{\min}\le\lambda_{\max}$,
\begin{equation}\label{eq:s-trace}
|\operatorname{Tr}(\rho O)-\operatorname{Tr}(\sigma O)|\le T(\rho,\sigma)\,(\lambda_{\max}-\lambda_{\min}),\qquad T(\rho,\sigma)=\tfrac12\|\rho-\sigma\|_1 .
\end{equation}
For states and an observable that are all diagonal in the same basis, this is Equation~\eqref{eq:state}, $|\mathbb E_qd-\mathbb E_pd|\le\mathrm{TV}(q,p)\,(\max d-\min d)$.
\end{proposition}

\begin{proof}
Because $\operatorname{Tr}(\rho-\sigma)=0$, $\operatorname{Tr}((\rho-\sigma)O)=\operatorname{Tr}((\rho-\sigma)(O-cI))$ for every real $c$. Take $c=(\lambda_{\max}+\lambda_{\min})/2$, so that $\|O-cI\|_\infty=(\lambda_{\max}-\lambda_{\min})/2$. By H\"older's inequality for Schatten norms, $|\operatorname{Tr}(XY)|\le\|X\|_1\|Y\|_\infty$, the left side is at most $\|\rho-\sigma\|_1(\lambda_{\max}-\lambda_{\min})/2=T(\rho,\sigma)(\lambda_{\max}-\lambda_{\min})$.
\end{proof}

\textbf{Identification as partial state tomography.} CircuitPERTURB bounds a circuit claim over every traffic mix the logs allow. Partial state tomography does the same for an observable, over every quantum state that a set of measurements allows. Suppose the evidence contract, the set of logged facts, fixes some measured expectation values, $\operatorname{Tr}(\rho A_j)=b_j$. Then the sharp certificate of Proposition~\ref{prop:lp} is
\begin{equation}
L=\min\{\operatorname{Tr}(\rho O):\rho\ \text{consistent with the measurements}\},\qquad U=\max\{\cdots\}.
\end{equation}
For diagonal states and observables, this is the linear program of Proposition~\ref{prop:lp}. For general density matrices ($\rho\succeq0$, $\operatorname{Tr}\rho=1$) it is a semidefinite program. Its dual multipliers price each measurement, as Lagrange multipliers price constraints in statistical mechanics (online supplement).

\subsection{Studies 7 and 9: The Name Movers of GPT-2 Small to First and Second Order}\label{sec:first-order}\label{fig:gpt2-pert}

\paragraph{Design.} Study~6 (Section~\ref{si:study6}) measured every rectangle sum for name movers 9.9 and 10.0 of GPT-2 Small in four prompt categories. A rectangle takes two of 24 recipients and two of 24 donors, so each category has 76,176 rectangle sums ($276\times276$). Studies 7 and 9 predict these sums from gradients. In Study~7, one backward pass per recipient gives the logit-difference gradients of both heads. The chain rule converts them to the probability scale. Per category, the study runs 24 forward passes on donors, 24 forward passes on recipients and 24 backward passes. A backward pass counts as two forward passes, so the total is 96 forward-pass equivalents. Patching both heads in every pair takes 1,152 forward passes per category, so the gradients need one-twelfth of the passes (\nolinkurl{results/study7_first_order.json}). Study~9 adds the second-order term $\tfrac12 \chi_{uv}$, with $\chi_{uv}=\delta_{uv}^\top K_u\delta_{uv}$. Here $K_u$ is the Hessian of the logit difference with respect to the patched head's output, taken at $H(u)$. One double-backpropagation pass applies $K_u$ to the patches of all 24 donors. Both heads and all four categories take 192 forward and double-backward passes. The study predicts probabilities in two ways. \emph{Direct} expands the probability itself. \emph{Through the link} expands the logit difference and then applies the sigmoid.

\paragraph{Preregistration.} Each study was frozen, with hash locks, after Study~6's measurements and before any of its own quantities was computed (code release, \nolinkurl{docs/GPT2_STUDY7_PREREGISTRATION.md} and \nolinkurl{docs/GPT2_STUDY9_PREREGISTRATION.md}). Study~7 made four predictions (7a--7d). Study~9 made three (9a--9c).

\paragraph{Results.} \emph{First order} (Table~\ref{tab:first-order}). With any donor, both heads' rectangle sums on the logit scale follow the first-order prediction. In every category and for both heads, the correlation is 0.965--0.996 and 91--97\% of signs are right (7a predicted at least 0.7 and 80\%: held). All 48 preregistered pairing verdicts on the two heads come out the same when the first-order patch matrix is fed into Study~6's analysis (7b: held). There are twelve verdicts per category: five per head and two for the ranking. They include whether some pairing of any donors can reverse the heads' ranking. Head 10.0 does not meet the ``matched near the maximum'' item (defined in Section~\ref{sec:verdict-safety}), and the prediction reproduces even this failure. The error is larger on probabilities than on logits in every category (7d: held). With name-matched donors, the first-order prediction on the probability makes the heads' difference $d$ five to thirteen times too small: its lower ends are 0.02--0.06, against the measured 0.28--0.29. The reason is that the recipients sit in the flat tail of the sigmoid, where gradients are small. Every verdict still agrees with exhaustive patching.

\emph{Second order.} The heads' effect sizes are recovered by expanding the logit difference rather than the probability. Physicists do the same when they expand the free energy $F=-k_{\mathrm B}T\ln Z$ rather than the partition function $Z$ itself. On the logit scale, second order cuts first order's error by 30--41\% for head 9.9 and by 59--63\% for head 10.0 (9b: held). For the two heads in that order, the correlation is 0.995--0.996 and 0.999--1.000, and 96\% and 99\% of signs are right. On the probability scale, take the range of $d$ over name-matched donors. The measured range is $[0.28, 0.37]$. First order gives $[0.02, 0.08]$. First order through the link gives $[0.10, 0.20]$. Second order through the link gives $[0.27, 0.37]$. Going through the link halves the first-order probability error for head 10.0 only (9a predicted at most half the error with all 48 verdicts kept: held for head 10.0, not for head 9.9). For head 9.9 it leaves 0.66--0.77 of the error. Both link variants reproduce 47 of the 48 verdicts. The one miss is head 9.9's ``matched near the maximum'' item in one category, a near-threshold verdict (measured 0.09, threshold 0.10).

\begin{table}[htbp]\centering\footnotesize\setlength{\tabcolsep}{4pt}\renewcommand{\arraystretch}{0.95}
\caption{The series against GPT-2's measured rectangle sums with any donor (Studies 7 and 9). LD: the correct name's logit minus the subject's. Probability: $p=\sigma(\mathrm{LD})$, the correct name against the subject. A rectangle sum $R$ is how much the summed effect of two patches changes when two corrupted prompts swap their clean prompts. Each cell is a range over four categories. Correlation, signs and slope are for first order. Correlation and the slope (through the origin) use all rectangles. Signs and median relative errors use the rectangles whose measured $|R|$ exceeds $5\times10^{-4}$ on LD or $5\times10^{-5}$ on $p$. ``First, link'': first order on LD, then the sigmoid. Second order expands LD and, for $p$, passes it through the sigmoid.}\label{tab:first-order}\label{tab:second-order}
\begin{tabular}{llccccccc}\toprule
 & & & & & \multicolumn{3}{c}{Median relative error} \\\cmidrule(l){6-8}
Head & Score & Correlation & Signs agree & Slope & First & First, link & Second \\\midrule
9.9 & logit diff. & 0.965--0.983 & 0.91--0.92 & 1.05--1.08 & 0.19--0.21 & -- & 0.12--0.14 \\
9.9 & probability & 0.61--0.68 & 0.85--0.87 & 1.12--1.95 & 0.82--0.88 & 0.56--0.68 & 0.14--0.17 \\
10.0 & logit diff. & 0.993--0.996 & 0.96--0.97 & 1.01--1.02 & 0.09--0.11 & -- & 0.04 \\
10.0 & probability & 0.77--0.89 & 0.92--0.93 & 1.78--2.28 & 0.51--0.61 & 0.18--0.24 & 0.04--0.06 \\
\bottomrule\end{tabular}
\end{table}

\paragraph{Checks.} For the two heads, neither size measure predicts where first order breaks down, contrary to both predictions. The error does not grow with the patch size $S=\sum_e\|\delta_e\|^2$ (7c predicted a rank correlation of at least 0.1; it was $-0.19$ to $+0.04$). It grows only weakly with the curvature-weighted size $S_K=\sum_e|\chi_e|$ (9c predicted a rank correlation of at least 0.3; it was 0.04--0.19). The remainder bound of Proposition~\ref{prop:pert-cycle} scales with $S$, so its scaling does not predict where first order fails. Its constant is not computed, so whether it is tight is not tested. The raw norm counts directions that the later layers ignore (online supplement). Within name-matched blocks, both heads' logit-scale sums follow first order with correlation 0.89--0.993. Head 9.9's small probability-scale interactions do not follow it (correlation $-0.16$ to 0.35). These are the cases deepest in the flat tail of the sigmoid (online supplement). Two checks of the code ran before the freezes. First order matched Study~6's control, which has a recipient-specific linear readout, within $5.4\times10^{-5}$. The second-order term matched finite differences (online supplement).

\subsection{Study 13, Part C: Head Pairing Interactions from GPT-2 to 7B Parameters}\label{sec:study13-physics}

\paragraph{Design.} Study~13 (Section~\ref{sec:study13}) repeats Study~9's measurement on GPT-2 Small and on Qwen2.5-0.5B-, 1.5B- and 7B-Instruct. On each model it patches the two name movers that Study~4's role test (Section~\ref{sec:pythia}) ranks highest (Table~\ref{tab:s13-physics}). As in Study~6, 24 donors are patched into 24 recipients in each of four prompt categories. The score is $p=\sigma(\mathrm{LD})$, the sigmoid of the logit difference. Let $b$ be the recipient's unpatched logit difference, $G$ the first-order term and $\chi$ the curvature term $\delta^\top K_u\delta$, as in Study~9. For $\chi$, double backpropagation applies the Hessian exactly. The three predictions are: first order on the probability, $\sigma(b)+\sigma'(b)\,G$; first order inside the sigmoid, $\sigma(b+G)$; and second order through the sigmoid, $\sigma(b+G+\chi/2)$. Each error is the median of $|R-R'|/|R|$ over the rectangles, with $R$ measured and $R'$ predicted.

\paragraph{Preregistration.} This part was frozen with the rest of Study~13 before any data (Section~\ref{sec:study13}). The freeze included this error rule and its scoring code. Amendment~1 (its item E13) adds the answers of existing methods on the pairing. They are reported with no prediction.

\paragraph{Results.} On every model, both heads' rectangle sums are predicted better by second order through the sigmoid than by first order on the probability, in all 8 cases (four categories, two heads; P10: held; Table~\ref{tab:s13-physics}). Second order through the sigmoid is most accurate at 7B, with median error 0.2--2.8\%. On GPT-2, head 9.9's second-order error is 9.8--11.4\% here and 14--17\% in Table~\ref{tab:first-order}. The two measurements share no prompt. Study~13 reuses the four sentence templates with other names, omits the start token, and counts only rectangles with $|R|$ above $10^{-3}$. Prediction P5 has two parts. Part (i): in every category, the heads' difference moves by more than 0.01 between the two usual single-pairing reports. One of these reports uses each recipient's own clean prompt as donor, and the other uses a random donor. Part (ii): the ranking's sign is certified with donors that share the recipient's answer name. P5 holds on GPT-2, 1.5B and 7B. At 0.5B, in one category the difference moves by 0.005, below the 0.01 bar, and the name-matched ranges of two categories contain zero ($[-0.025,0.061]$ and $[-0.054,0.039]$).

\begin{table}[htbp]\centering\footnotesize\setlength{\tabcolsep}{4pt}
\caption{Median relative error of the predicted rectangle sums $R$ on the probability scale, $p=\sigma(\mathrm{LD})$ (Study 13, P10), on GPT-2 Small \citep{radford2019} and Qwen2.5-Instruct \citep{qwen2024}. Each cell is a range over the 8 medians of one model: two heads, four categories. Each median uses the rectangles whose measured $|R|$ exceeds $10^{-3}$.}\label{tab:s13-physics}
\begin{tabular}{llccc}\toprule
Model & Heads & First order on $p$ & First order inside $\sigma$ & Second order through $\sigma$ \\\midrule
GPT-2 Small & 9.9, 8.6 & 16.4--83.0\% & 7.3--55.2\% & 1.2--11.4\% \\
Qwen2.5-0.5B-Instruct & 21.11, 20.12 & 49.1--65.2\% & 8.4--31.0\% & 7.4--10.1\% \\
Qwen2.5-1.5B-Instruct & 27.2, 24.10 & 43.6--89.9\% & 8.2--44.4\% & 3.9--23.1\% \\
Qwen2.5-7B-Instruct & 24.23, 27.15 & 5.1--26.4\% & 2.3--10.3\% & 0.2--2.8\% \\
\bottomrule\end{tabular}
\end{table}

\paragraph{At every size, existing methods miss that the heads' ranking depends on the pairing.} Some pairing of donors reverses the two heads' ranking in every category, on both scores (probability and logit difference) and on every model. Exhaustive patching finds each such pairing. From gradients alone, CircuitPERTURB computes a first-order range of the heads' difference over all pairings. This range contains zero in all 32 cases, so CircuitPERTURB reports each case as pairing-dependent. Every case does depend on the pairing, so this tests detection, not specificity. The prompt-set average, attribution patching and EAP-IG give the heads' ranking one sign per pairing rule. They cannot express a dependence on the pairing. Under the matched rule (each recipient with its own clean prompt), as published, they are wrong in all 96 of their cases. Now take a careful team that also runs the independent rule (every donor) and reports only when both rules agree. This team is wrong in 84 cases and declines to answer in 12. On GPT-2 it is wrong in all 24. At 0.5B, 1.5B and 7B it is wrong in 16, 21 and 23, and declines in the other 8, 3 and 1. The two rules agree more often as models grow. So the check that should reveal the problem reveals it less often. At 7B the one case where the team declines is attribution patching on the probability in one category.

\section{Study Records}\label{si:studies}
Each record gives the study's design, preregistration, results and checks, and the amendments that change what is
reported. The preregistration and amendment files named in each record are in the code release. The
audit of OLMoE's published expert-specialization claims is part of the mixture-of-experts (MoE) record
(Section~\ref{sec:moe-details}).

\subsection{Study 1: Head 9.9 Against Head 10.0 on GPT-2 Small}\label{sec:gpt2}

\paragraph{Design.} The claim is that, in GPT-2 Small's indirect-object circuit \citep{wang2023}, name mover 9.9 restores the correct name more than name mover 10.0 does. Each measurement starts from a corrupted prompt, in which a third name replaces the correct name. We copy one head's output from the clean prompt into the corrupted run, at every position. The result for head $c$ is $p_c$, the probability of the correct name against the subject. The score is $d=p_{9.9}-p_{10.0}$, and the practical threshold is 0.01. There are four prompt categories. Each pairs a short or a long opening (``Yesterday afternoon, \ldots'') with ``gave a bottle'' or ``handed a book''. The \emph{prompt set} holds every ordered pair of 21 names in every category: 1,680 prompts, each patched once (6,720 forward passes). The \emph{audit}, used only for checking, has 160 new prompts with 21 unseen names, 40 per category. Each audit prompt comes in the original wording and in a held-out wording (``As John and Mary entered the library, \ldots''). The mean of $d$ over the patched audit prompts is the \emph{reference}. The logs record two rates: half the prompts have a long opening, and half use ``handed''. We audit three mixtures of the four categories: uniform; diagonal-heavy, which puts 0.4 of the prompts on (short opening, ``gave'') and on (long opening, ``handed'') and 0.1 on each other category; and anti-diagonal-heavy, which reverses these weights. The setup reproduces Wang et al.'s IOI performance: a mean logit difference of 3.49, against the published 3.56. It also reproduces CIF's GPT-2 experiment \citep{asiaee2026} exactly.

\paragraph{Preregistration.} The head pair, score, threshold, quality gates, prompt splits and analysis were frozen before we saw any GPT-2 output (code release, \nolinkurl{docs/GPT2_PREREGISTRATION.md} and \nolinkurl{docs/GPT2_PREREGISTRATION_AMENDMENTS.md}). Four amendments came before the head-pair run. Amendment 1 fixes the mixtures, the methods and the shift check. Amendment 2 replaces the preregistered 160-prompt set with the 1,680-prompt set. The reason is a formula, not data. With 40 prompts per category, an empirical-Bernstein interval has a radius of at least 0.690 whatever the data. So a certificate from the 160-prompt set declines to answer, as the amendment states. Amendments 3 and 4 make the stratified mean with a Welch--Satterthwaite $t$ interval the main direct audit.

\paragraph{Results.} Head 9.9 matters more than head 10.0 on every mix of the four categories that matches the two logged rates. From the prompt set and the two rates, with no forward pass on deployment prompts, CircuitPERTURB finds
\begin{equation}\label{eq:gpt2}
\mathbb E\,d\in[0.397,\ 0.407]
\end{equation}
over all of these mixes. This range uses no shift margin, so it describes the prompt set's 21 names. Its lower end is 40 times the practical threshold, so CircuitPERTURB certifies that head 9.9 matters more on every such mix. On the audit's new prompts with unseen names, $d$ is 0.37--0.38 at each of the three mixes in the original wording. That is below the range but 37 times the threshold, so the certified ranking holds. The article's Extended Data table on the GPT-2 certificate gives each prediction and its reference.\label{tab:gpt2} In the held-out wording, the prediction is 0.064--0.075 above the measured $d$, depending on the mix. When a single deployment can be patched, a direct audit checks a difference this large and this uniform more cheaply. Here the interaction of the two properties changes $d$ by only 0.020, against a $d$ of 0.40. A stratified direct audit certifies the claim from 16 prompts (64 forward passes). The prompt set costs 6,720 forward passes, paid once.

\paragraph{Checks.} In the original wording, each category's $d$ on the audit prompts stays within chance of its prompt-set value. So the shift check, which flags any larger change, flags no category. In the held-out wording, $d$ in the category with a long opening and ``gave'' moves by $-0.110$ (interval $[-0.214,-0.006]$), and the check flags this category.

\subsection{Study 2: IOI Head Rankings Under Prompt Variations}\label{si:study2}

The 26 heads of Wang et al.'s IOI circuit form 325 head pairs. Study 2 asks whether any pair's ranking changes under three prompt variations: name order (ABBA or BABA), an extra distractor name, and a clause between the two mentions of the subject. Each pair is scored by Study 1's $d$. The prompt set holds every ordered pair of 14 names in each of the eight categories (1,456 prompts). The study predicted that some ranking would flip by at least 0.05, a preregistered threshold. This prediction was frozen with hash locks before any data (code release, \nolinkurl{docs/GPT2_STUDY2_PREREGISTRATION.md} and \nolinkurl{docs/GPT2_STUDY2_AMENDMENTS.md}). Instead, every ranking is stable. Take every mix in which each variation appears in half the prompts. Over these mixes, no IOI head ranking flips by more than 0.002: the largest flip strength of any pair is 0.0019. Study 1's head pair serves as the control. CircuitPERTURB ranks its two heads as the audit does in all 171 verdicts where the audit can tell which head matters more (full record: online supplement).

\subsection{Study 6: The Name Movers' Effects Depend on the Pairing of Clean and Corrupted Prompts}\label{si:study6}\label{tab:pairing}

\paragraph{Design.} A head's effect is measured by patching its output from a clean prompt into a run on a corrupted prompt. For heads 9.9 and 10.0, we patch every clean prompt into every corrupted prompt in Study 1's four categories. Each category has 24 corrupted and 24 clean prompts, so each head gets 576 patches per category. We compare two rules for which clean prompts are allowed. One allows any clean prompt of the template, as in resample ablation. The other allows only name-matched clean prompts, which share the corrupted prompt's correct name.

\paragraph{Preregistration.} The study was frozen before any of its forward passes (code release, \nolinkurl{docs/GPT2_STUDY6_PREREGISTRATION.md} and \nolinkurl{docs/GPT2_STUDY6_AMENDMENTS.md}). Amendment 1 sets the numerical tolerances: $5\times10^{-5}$ on probabilities and $5\times10^{-4}$ on the logit difference.

\paragraph{Results.} The name movers' mean effects change with the pairing. The article's Extended Data table on Example B gives their ranges under both rules. A pairing interaction (a rectangle sum) measures how much swapping two clean prompts between two corrupted prompts changes their total effect. Over 99\% of pairing interactions are nonzero. So, by the cycle test (Proposition~\ref{prop:cycle}), the pairing changes the mean effects. With name-matched clean prompts, the width of head 9.9's range over pairings shrinks by 91--92\%. Over every name-matched pairing, CircuitPERTURB certifies that head 9.9 matters more, with $d\in[0.28,0.37]$, in all four categories. One result was not predicted. Among name-matched clean prompts, a corrupted prompt's own clean prompt gives both heads nearly their lowest effect.

\paragraph{Checks.} A fixed readout gives pairing interactions of exactly zero (Section~\ref{sec:pairing}). The first-order checks are in Section~\ref{sec:first-order}.

\subsection{Study 3: GPT-2 Small's Component Rankings Under Mixed Traffic}\label{sec:mixed}

\paragraph{Design.} The components are the 22 heads and MLPs named by two published GPT-2 Small circuits: Wang et al.'s indirect-object circuit and Hanna et al.'s greater-than circuit. The traffic mixes three tasks: name requests (IOI \citep{wang2023}), number requests (greater-than \citep{hanna2023}) and copy requests (induction \citep{olsson2022}). A component's effect is its normalized restoration $r\in[0,1]$, which is CIF's score \citep{asiaee2026}. A claim compares two components through $d=r_A-r_B$. There are six categories: each task, with or without a preamble. Three sets of prompts play three roles. A discovery set chooses the pairs. The prompt set (300 prompts per category) gives the per-category effects. An audit of 40 new prompts per category, with unseen names and nouns, checks every certificate. The audit uses the prompt set's wording and a held-out wording. The held-out wording rephrases all three tasks. Name requests read ``As \ldots\ entered the library, \ldots\ handed a book to'' in place of ``When \ldots\ went to the store, \ldots\ gave a bottle to''. Number requests read ``went on from \ldots\ until'' in place of ``lasted from \ldots\ to''. Copy requests put the word ``then'' between the list and its repeat. There are 53 days: 50 random task mixes and the three days with a single task. The logs record either the task shares, or the task and preamble shares. Each certificate is widened by a \emph{shift margin}. For each task, the margin is the largest gap between a category's effect on the prompt set and on the discovery prompts, measured before the audit. A \emph{direct audit} patches up to 128 of the day's prompts, sampled by category (512 forward passes), as many as the audit pool allows. A direct audit \emph{never certifies} a case when, at every sample size the audit pool allows, fewer than 95\% of 1,000 resampled audits certify a sign.

\paragraph{Preregistration.} The study was frozen before any Study 3 data (code release, \nolinkurl{docs/GPT2_STUDY3_PREREGISTRATION.md} and \nolinkurl{docs/GPT2_STUDY3_AMENDMENTS.md}). Amendment 1 also came before any data. It fixes the pools, seeds, wordings and scores. It takes each task's margin as the larger of its two categories' gaps. It sizes each direct audit as the smallest that certifies in at least 95\% of resamples.

\paragraph{Results.} On the discovery prompts, the ranking of 33 component pairs flips with the task mix by more than the preregistered 0.05. Each of the five strongest compares a name-task component with a number-task component (Table~\ref{tab:mixed}). For head 9.9 against MLP~9, the prompt set predicts that the ranking reverses where name requests make up 56\% of the name and number requests. The audit already certifies that head 9.9 matters more on the day at 55.7\%. When the logs record task and preamble shares, CircuitPERTURB abstains on this ranking on only two days, those at 56\% and 57\%. These flip strengths use task means, each one mix of the six categories. Over all mixes of the six categories, where the extremes are single categories, the five pairs' flip strengths are larger: 0.549, 0.545, 0.448, 0.323 and 0.253, in the order of Table~\ref{tab:mixed}.

\begin{table}[htbp]\centering\small
\caption{Study 3: the prompt-set mean of $d=r_A-r_B$ on each task, for the five pairs chosen on the discovery prompts. IOI: name requests \citep{wang2023}. Greater-than: number requests \citep{hanna2023}. A task mean averages the task's two categories equally, that is, at a 50\% preamble share. Copy requests (induction, \citealp{olsson2022}) give 0.000 for every pair. Last column: each pair's flip strength on the discovery prompts, the smaller of its most positive task mean and the size of its most negative one.}\label{tab:mixed}
\begin{tabular}{lrrr}\toprule
Pair $A$ / $B$ & IOI & Greater-than & Flip strength \\\midrule
head 9.9 / MLP 9 & $+0.465$ & $-0.589$ & 0.461 \\
head 9.9 / MLP 10 & $+0.453$ & $-0.599$ & 0.457 \\
head 9.1 / head 9.9 & $-0.484$ & $+0.398$ & 0.373 \\
head 9.9 / MLP 8 & $+0.457$ & $-0.287$ & 0.272 \\
head 9.1 / head 9.6 & $-0.185$ & $+0.396$ & 0.217 \\
\bottomrule\end{tabular}
\end{table}

\emph{From counts alone.} Here no prompt of the day can be patched, so direct ablation certifies no pair's ranking. From 100 logged requests, CircuitPERTURB certifies each pair's ranking on 40--51\% of the 50 random days, depending on the pair. From 1,000 requests it certifies 75--84\% of these days, and from 10,000 it certifies 86--92\%. Each rate is the mean, over the 50 days, of the share of 200 simulated logs that certify. Each of the six category shares gets a Clopper--Pearson interval at level $1-0.05/6$, so all six hold at once with probability at least 95\%. At each of the three log sizes run (100, 1,000 and 10,000 requests), no certificate names the wrong component in the original wording. This holds for every pair, on every day the audit can check.

\emph{Where direct audits cannot reach.} A case is one pair of components on one day. Five pairs on 50 random days give 250 cases. In 52 of them, even the 128-prompt direct audit never certifies the ranking. Here the logs record task and preamble shares, and the wording is the original. From the prompt set alone, CircuitPERTURB ranks the pair correctly in 24 of these, abstains on 6 and is wrong once. In the other 21, even the full audit pool cannot tell which component matters more. The evidence planner picks which statistic to log next until a ranking is certified. Of the 265 cases (five pairs on 53 days), 220 need no statistic beyond the task shares. In 15, neither the planner nor an oracle that knows the day's traffic can certify a ranking. In 28 of the other 30, the planner logs as few statistics as the oracle.

\emph{Cost.} Patching the prompt set costs 7,200 forward passes per pair and serves all 53 days. Suppose direct audits run only on the days they can certify. They then cost 6,592 to 8,128 forward passes per pair. So the prompt set is cheaper for three of the five pairs.

\emph{Near the crossing.} On 14 cases near a pair's crossing, CircuitPERTURB declines at once to rank the pair, with no forward pass on the day's prompts. A direct audit spends 512 forward passes per case and never certifies 13 of the 14.

\paragraph{Checks.} In the original wording, the components' effects pass the shift check in every category. Without the shift margin, four certificates name the wrong component. The margin removes three of them. The fourth is head 9.9 against MLP~10 on a day of 53\% name, 42\% number and 4\% copy requests. On that day, the shift from the prompt set to the audit exceeds the margin. In the held-out wording, each pair's $d$ in both number categories shifts by 0.11--0.16. The shift check flags these categories for every pair, and 7 certificates name the wrong component.

\subsection{Study 3 Head-to-Head: Component Rankings and Certified Circuits Under Existing Methods}\label{si:head-to-head}\label{tab:head-to-head}

\paragraph{Design.} Phase 1 asks four existing methods which component matters more, for Study 3's five selected pairs and its control pair on its 53 days. It also asks them about Study 6's pairing claim. The methods are the prompt-set average; CIF's betting interval \citep{asiaee2026}, at 99\% per pair (95\% gives the same answers); attribution patching \citep{nanda2023attribution}; and EAP-IG \citep{hanna2024}. EAP-IG runs from its authors' code, changed only to run on a CPU and to read the study's exact tokens. Each method answers from the prompt set, as a team would. Its answer is then taken as true on every day. Phase 2 tests a certified circuit \citep{anani2026}. The claim a team relies on is that the circuit's accuracy on the team's traffic is at most 0.05 below the full model's. The authors' code is not released, so we use our own implementation. It reproduces the direction of their GPT-2 IOI result: fewer edges than EAP-IG at full accuracy. The circuit is discovered and certified on one name order. The traffic mixes both name orders, with and without distracting clauses. There are 50 random mixes. Each category has a prompt set of 300 prompts in two pools and an audit pool of 200 prompts.

\paragraph{Preregistration.} We froze both phases with hash locks before we computed any existing method's answer (code release, \nolinkurl{docs/HEAD_TO_HEAD_PREREGISTRATION.md} and \nolinkurl{docs/HEAD_TO_HEAD_PHASE2_PREREGISTRATION.md}).

\paragraph{Results.} \emph{Traffic claims.} Existing methods name the wrong component in 38--49\% of their answers, depending on the method and the wording. CircuitPERTURB names the wrong component in 0--3\% of its answers, depending on the logs and the wording. Given only the task shares, it names the wrong component in none. The article's Extended Data table on Example A's head-to-head counts each method's right answers, wrong answers and non-answers. The checkable cases include the copy-only day, although its audited $|d|$ is at most 0.0002. The control pair (head 8.10 against MLP~10) does not flip its ranking, and every method ranks it correctly every day. For head 9.9 against MLP~9, the prompt-set average of $d$ is $-0.04$, and all four existing methods say ``MLP~9 matters more'' every day. So they are wrong on all 21 days on which the audit finds that head 9.9 matters more. Two results were not expected. Attribution patching names the wrong component even on the prompt set's own mix, for two of the six pairs (the five selected pairs and the control). EAP-IG does so for one. CIF's ranking of a pair can depend on the order in which it reads the prompts. On one pair, 333 of 1,000 shuffled orders certify which component matters more, and the rest give no answer.

\emph{The pairing claim.} When each corrupted prompt gets its own clean prompt, the prompt-set average, attribution patching and EAP-IG all say that head 9.9 matters more, in all four categories. Yet in every category, head 10.0 matters more under some pairing. EAP-IG's own ranking flips with the pairing. It gives $+0.14$ to $+0.17$ with each corrupted prompt's own clean prompt, and $-0.03$ to $-0.04$ with random clean prompts. With 24 corrupted prompts per category, CIF certifies no ranking. From gradients alone, CircuitPERTURB's first-order range shows that the ranking depends on the pairing in all four categories.

\emph{Certified circuits.} On its own name order, the circuit matches the full model. Its accuracy is 0.985 against 0.990 on plain prompts, and 0.990 against 1.000 with distractors. On the other name order it falls well below the full model: 0.805 against 0.965, and 0.310 against 0.565. On 40 of 50 random mixes, it is more than 0.05 below the full model. The audit can check 47 mixes: 43 of the 50 random mixes and the 4 mixes with a single category. Read as holding for every mix, the certified circuit is wrong on 89\% of these. Taken as true only where its paper measured it, the certified circuit is never wrong, but it gives an answer on only 2 of these 47 mixes. CircuitPERTURB judges the circuit's accuracy on 42 of the 47, with no wrong answer, from per-category values on the prompt set.

\subsection{Study 16: The Name-Mover Circuit Under Adversarial Traffic}\label{sec:study16}

\paragraph{Design.} Wang et al. predicted that their IOI circuit turns against the correct name when that name is mentioned a second time \citep{wang2023}. Study 16 mixes this attack into name requests. The attack adds one natural sentence that names the indirect object (``Mary had a good day.''). The sentence goes after the prompt's punctuation, as in their released \texttt{advex.gen\_adv}. Wang et al.'s setup has no beginning-of-sequence (BOS) token. Without BOS, GPT-2 prefers the wrong name on 24.6\% of attacked audit prompts. This reproduces their Figure~8 (23.4\%; details in the online supplement). There are four categories. Each combines a name order with a kind. The name order is ABBA (correct name first) or BABA (subject first). The kind is clean or attacked (correct name repeated). Two logging options are compared. The full log records all four shares. The coarse log records only the shares of the two kinds, because a rule can detect a repeated name but not the name order. There are 63 days: 50 random mixes, 4 days with a single category each, and 9 sweep days. The sweep sets the share of repeated BABA prompts from 0 to 100\%, with the rest clean. Two claims compare head 9.9 with head 10.0 and with MLP~9. A \emph{lead} is head 9.9's score minus the other component's. Each claim says that the lead is at least the practical threshold of 0.10. Each claim gets a verdict on the threshold (holds, fails or open) and a verdict on the lead's sign. The behavior claim says that the model prefers the correct name on at least 90\% of requests. Its bound combines the Clopper--Pearson bounds of the categories linearly. Per category, the prompt set has $2\times300$ prompts in two pools, and the audit pool has 120. We use $\alpha=0.05/3$ throughout.

\paragraph{Preregistration.} The study was preregistered after a screen on disjoint prompts. Hash locks froze the plan, the code and the screen results before any study datum (code release, \nolinkurl{docs/STUDY16_ADVERSARIAL_PREREGISTRATION.md}). The prompt-set measurements and a pre-audit record were committed before the audit. The record holds the certificates, the share intervals from counts alone and the existing methods' answers.

\paragraph{Results.} All four predictions hold. The model's average behavior hides how much the name order matters. When the correct name comes first, the attack lowers the correct-name count on the prompt set only from 593 to 581 of 600 prompts. When the subject comes first, the model picks the wrong name on 57\% of prompt-set prompts (Table~\ref{tab:s16}) and on 53\% of audit prompts (64 of 120). No ranking reverses in any category. But head 9.9's lead over head 10.0 collapses from 0.35 on clean prompts to 0.04 on attacked BABA prompts.

\begin{table}[htbp]\centering\small
\caption{Study 16: each lead on the prompt set, per category, and how often the model prefers the correct name (with BOS).}\label{tab:s16}
\begin{tabular}{lcccc}\toprule
 & clean ABBA & clean BABA & repeated ABBA & repeated BABA \\\midrule
9.9 over 10.0 & 0.354 & 0.346 & 0.128 & 0.043 \\
9.9 over MLP~9 & 0.456 & 0.438 & 0.153 & 0.057 \\
Correct name preferred (of 600) & 593 & 589 & 581 & 259 \\
\bottomrule\end{tabular}
\end{table}

\emph{A1.} On every day the audit can check (63 days for each lead and 37 for the behavior claim), CircuitPERTURB gives no wrong answer. This holds under both logging options. It also holds without the shift margin and from counts alone ($N=10{,}000$). For the leads, the audit decides the 0.10 threshold itself on 60 of the 63 days for the lead over head 10.0 and on 61 for the lead over MLP~9. On the other days, it decides only the sign of the lead. \emph{A2.} The clean prompt set puts both leads above the threshold on every day (0.347 and 0.444). These two values use only the first pool of clean prompts, 300 per category. The audit finds that head 9.9's lead over head 10.0 falls below the threshold on 4 of the 63 days. Its lead over MLP~9 does so on 2. The clean prompt set's verdict is wrong on all of these days. \emph{A2b.} With the full log, CircuitPERTURB certifies on all 6 that the lead falls below the threshold. On the repeated-BABA day, its ranges for the two leads are $[0.033,0.053]$ and $[0.051,0.064]$. \emph{A3.} On 41 days, CircuitPERTURB declines to answer the behavior claim with the coarse log and certifies a verdict with the full log. On these days, logging the name order is what lets it answer. The audit itself is undecided on 7 of the 41 days. Along the sweep, head 9.9's lead over head 10.0 holds up to a 70\% share of repeated BABA prompts, is open at 80\% and fails at 90--100\%. This matches the crossing at 81\% that the prompt set predicts. A verdict built from the published rates of correct answers, 99.3\% on clean prompts and 76.6\% on attacked prompts\citep{wang2023}, weighted by each day's mix, is wrong on 4 of the 37 days. Attribution patching, computed on clean prompts, puts head 9.9's lead over head 10.0 at 0.096. That is under a third of the value that patching gives. Read unclipped, as preregistered, attribution patching cannot say whether this lead clears the 0.10 threshold. For the lead over MLP~9, it says the lead clears the threshold, and this is wrong on 2 of the 63 days. Clipped, as preregistered beside it, attribution patching gives 0.078 for the lead over head 10.0 and says that the lead falls below the threshold. This answer is wrong on 56 of the 63 days.

\paragraph{Checks.} The shift check flags no category's leads.

\subsection{Study 4: Name Movers, Successor Heads and MLPs on Pythia-410M and Pythia-1.4B}\label{sec:pythia}

\paragraph{Design.} Pythia differs from GPT-2 in architecture (parallel attention and MLP, rotary positions), in training data and in tokenizer. Study 4 tests the claims of two earlier studies on Pythia-410M and Pythia-1.4B, at their final checkpoints, with the same analysis code. One is Study 1's claim about two name movers (Section~\ref{sec:gpt2}). The other is Study 3's component rankings under mixed traffic (Section~\ref{sec:mixed}). The components that fill each role are found by published role tests \citep{tigges2024,gould2023}. Name movers copy names, and ablating them hurts the IOI answer. Induction and duplicate-token heads attend to repeated tokens. Successor heads map an item to the next one (3 to 4). MLPs are ranked by how much of the number answer they restore.

\paragraph{Preregistration.} Hash locks froze the study before any study data. The code release holds the plan, \nolinkurl{docs/PYTHIA_STUDY4_PREREGISTRATION.md}, and its amendments, \nolinkurl{docs/PYTHIA_STUDY4_AMENDMENTS.md}. Amendment 1 runs Pythia-1.4B's mixed traffic at 150 prompts per category, half the 300 that Study 3 and Pythia-410M use. Amendment 2 ranks name movers by causal effect, because copy scores saturate. The study predicted that the verdicts of Studies 1 and 3 would repeat on both models: a certificate where a component's effect is large and the same across categories, and an advantage over direct audits where the mix matters. It held on mixed traffic, with no wrong answer, but not on new names at 1.4B or on cost at 410M. The name-mover certificate fails on new names at 1.4B (below). At 410M, the catalog (the per-category effects measured once on the prompt set) is not cheaper than direct audits for any pair.

\paragraph{Results.} On both models, which component matters more flips with the traffic (Table~\ref{tab:pythia}). A name mover matters more on name-heavy days. A successor head or a late MLP matters more on number-heavy days. On Pythia-1.4B, for example, take name mover 13.1 against successor head 12.0, found by Gould et al.'s test. Head 13.1's effect minus head 12.0's is $+0.06$ on name requests and $-0.67$ on number requests. On mixed traffic in the original wording, CircuitPERTURB answers 208 of Pythia-410M's 241 checkable cases from task shares and 220 from task and preamble shares, and 186 and 189 of Pythia-1.4B's 235. None is wrong. In the held-out wording none is wrong either. Patching certifies no ranking from request counts alone, by construction: it needs the prompts. From 10,000 logged requests, CircuitPERTURB certifies the ranking in 80--84\% of simulated logs on Pythia-410M and in 60--87\% on Pythia-1.4B, depending on the pair. Each rate is the share of 200 simulated logs that certify, averaged over the 50 random days. No certificate names the wrong component. On Pythia-410M, CircuitPERTURB certifies from the prompt set alone that name mover 17.6 matters more than name mover 13.5, beyond the practical threshold. On new names, direct ablation certifies the same sign at the two reweighted mixtures, in both wordings; at the uniform mixture its estimate has the same sign. In Table~\ref{tab:pythia}, the audit pool allows at most 128 prompts, and only 64 on 32 and 28 of the out-of-reach days; the full audit cannot decide 20 and 28 of them either. Near the crossing, CircuitPERTURB abstains on 36 and 73 cases and certifies a negligible difference (within 0.01 of zero) on 5 and 3. For the planner count, task shares alone certify 208 and 186 cases and no set of shares certifies 41 and 76; these are left out.

\begin{table}[htbp]\centering\footnotesize\setlength{\tabcolsep}{4pt}
\caption{Study 4, on Pythia-410M and Pythia-1.4B \citep{biderman2023}. Certificates are widened by the shift margin. Pairs that flip: counted on the discovery pool. Strongest flip: the name and number task means of $d$ on the source catalog, for the selected pair that flips most. Count-only: for each pair, the share of 200 simulated logs of $N$ requests, counted by task and preamble, that certify, averaged over the 50 random days; the range runs over the five pairs. Checkable: cases whose sign the audit certifies, in the original wording; the control pair is not counted. CircuitPERTURB's answers are given from task shares / task and preamble shares. Wrong signs: under either logging option. Out of reach: random days on which no audit size certifies a sign in 95\% of 1,000 resamples; CircuitPERTURB is given task and preamble shares there. Near the crossing: cases on which CircuitPERTURB, given task and preamble shares, certifies no sign. Planner matches the oracle: counted over the cases that need at least one preamble share (\nolinkurl{results/nmi_coverage.json}, \texttt{study4\_pythia-410m\_analysis.json}, \texttt{study4\_pythia-1.4b\_analysis.json}).}\label{tab:pythia}
\begin{tabular}{lcc}\toprule
 & Pythia-410M & Pythia-1.4B \\\midrule
Pairs that flip with the task mix by at least 0.05 & 18 & 12 \\
Strongest flip, name / number requests & $+0.11$ / $-0.33$ & $+0.06$ / $-0.67$ \\
Count-only certified, $N=10^2$ / $10^4$ & 45--57\% / 80--84\% & 35--71\% / 60--87\% \\
Checkable cases (CircuitPERTURB answers) & 241 (208 / 220) & 235 (186 / 189) \\
Wrong signs, original / held-out wording & 0 / 0 & 0 / 0 \\
Out of reach, certified correctly & 21 of 55 & 9 of 56 \\
Near the crossing, direct audit cannot certify & 34 of 41 & 50 of 76 \\
Planner matches the oracle & 15 of 16 & 3 of 3 \\
Catalog cheaper than direct audits & 0 of 5 pairs & 5 of 5 \\\midrule
Name-mover certificate, sign on new names & holds & reverses \\
\bottomrule\end{tabular}
\end{table}

\paragraph{A name-mover ranking on Pythia-1.4B rests on one name.}\label{sec:names} CircuitPERTURB certifies that name mover 17.7 matters more than name mover 14.6 by 0.012, above the 0.01 practical threshold, on every prompt mix. The catalog covers every pair of the 13 names, so the certificate is exact for those names. Patching the prompt set, the standard experiment, reports the same ranking. On new names the ranking reverses. In both wordings, direct ablation certifies the opposite order at two of the three mixtures: $-0.011$ and $-0.015$ in the original wording, and $-0.012$ and $-0.015$ in the held-out wording. The shift check flags this change. The cause, found after the fact, is one name. When Mary is the correct answer, head 17.7's effect is 0.57 higher than head 14.6's on average. For the other 12 names, the per-name mean difference lies between $-0.22$ and $+0.01$. Without Mary, the catalog ranks the two heads in the same order as the audit. The tally counts these as 4 wrong signs (two mixtures, two wordings) of CircuitPERTURB's certificate, which has no name margin (Section~\ref{sec:review}). Study 5, a leave-one-name-out check built from this case, is in the online supplement. This paper does not use it.

\subsection{Study 8: The Same Component Rankings on Pythia-1B, Unused in Earlier Studies}\label{sec:study8}

\paragraph{Design and preregistration.} Study 8 tests Study 4's component claims on Pythia-1B, at its final checkpoint, with Study 4's frozen design. The catalogs have 150 prompts per category, and the audit uses new names. Hash locks froze the study before any study data (code release, \nolinkurl{docs/PYTHIA_STUDY8_PREREGISTRATION.md} and \nolinkurl{docs/PYTHIA_STUDY8_AMENDMENTS.md}). The source catalogs were committed before any audit forward pass. The amendments only fix build details. The study's predictions concern the leave-one-name-out check (online supplement).

\paragraph{Results.} In the original wording, CircuitPERTURB gives 453 certificates on the selected pairs' rankings. The audit agrees with 441 of them and cannot check the other 12. With the shift margin, no certificate names the wrong component in the original wording. In the held-out wording, one does (further results: online supplement).

\subsection{Study 10: Component Rankings in Qwen2.5 Base Models at 0.5B, 1.5B and 7B Parameters}\label{sec:qwen-details}\label{tab:qwen}

\paragraph{Design.} The claims rank heads and MLPs of Qwen2.5-0.5B, 1.5B and 7B (base) \citep{qwen2024}, run in 32-bit precision at pinned revisions. Each model runs three tasks: indirect-object identification, fact recall and induction. Each task comes with or without a preamble, which gives six categories. Fact recall replaces greater-than, because Qwen2.5's tokenizer splits numbers into digits. It uses the known-facts set of \citet{meng2022}, with that set's own templates and single-token answers. Study 4's role rules choose up to four name movers, three induction heads, three duplicate-token heads and six recall MLPs. The discovery, source and audit pools share no names, recall subjects or induction words. Catalogs have 300 prompts per category. The audit has 40 prompts per category in each wording. Five pairs per model are scored on 53 days. A case is one pair on one day, so there are 265 cases per model. Study 1's two-name-mover claim is also repeated.

\paragraph{Preregistration.} Hash locks froze the study before any study data (code release, \nolinkurl{docs/QWEN_STUDY10_PREREGISTRATION.md}). Every primary endpoint compares CircuitPERTURB with an existing method on the same task. The outcomes of predictions P1--P6 are in the list of every preregistered prediction (Section~\ref{sec:prereg-status}).

\paragraph{Results.} At 0.5B, 1.5B and 7B, the rankings of 20, 20 and 8 pairs flip with the task mix on the discovery pool (crossing strength at least 0.05). Lists of three numbers keep this order. On the discovery pool, the strongest flips are 0.30, 0.27 and 0.09. On the source catalog, the strongest selected pairs flip by 0.30, 0.26 and 0.14. The audit can tell which component matters more in 205, 205 and 153 cases. On these checkable cases, no CircuitPERTURB answer names the wrong component. The prompt-set average is wrong on 49\%, 43\% and 25\% of them (counts: the article's Extended Data table on Qwen2.5 base models). In 128, 130 and 176 of the 265 cases, direct audits never decide the ranking: at no size do 95\% of 1,000 resamples certify a sign. The audit pool allows at most 128 prompts, and only 64 in 38, 42 and 62 of these cases. The full audit cannot decide 60, 60 and 112 of them either. Direct audits spend 55,808, 55,808 and 74,240 forward passes on these cases. Given task shares, CircuitPERTURB ranks the pair in 52, 49 and 45 of them, none wrongly. In the held-out wording, summed over the two logging options, certificates name the wrong component once at 0.5B (given task and preamble shares), never at 1.5B and five times at 7B (once given task shares, four times given task and preamble shares). From gradients alone, CircuitPERTURB reaches all 48 of Study 7's pairing verdicts at every size. It does so at a twelfth of the cost of patching every pair. The two-name-mover certificate has no name margin. Only at 1.5B does its predicted size lie inside the audit's interval on new names at every mixture. At 0.5B the ranking agrees, but the audit measures about twice the predicted difference. At 7B the certificate misses. It puts head 26.2's effect minus head 27.4's in $[-0.071,-0.068]$. On new names in the original wording, the audit's estimate is $+0.020$ at every mixture. Its intervals exclude the certified range at all three mixtures: $[-0.065,+0.108]$ at the uniform mixture, and $[-0.004,+0.044]$ and $[-0.004,+0.045]$ at the two reweighted ones. The audit certifies no sign at any mixture, so the tally counts no wrong sign.

\paragraph{Checks.} The components' effects agree within $10^{-4}$ between batched and unbatched patching at every size. Clean accuracy on the name task is 97.5--100\% in every pool and at every size, so the name task is at ceiling. Clean accuracy on fact recall is 87.5--98.7\%, by pool and size. On induction, no component restores any of the answer except MLP~0 at 0.5B and 7B. So every selected pair crosses between the name task and fact recall. An exploratory analysis after scoring finds these tests too small to check many of the 7B model's answers (online supplement). Study 12 (Section~\ref{sec:study12}) addresses this.

\subsection{Study 13: The Same Component Claims on Four Dense Models}\label{sec:study13}

\paragraph{Design.} Study 13 tests the same component claims, with Study 10's design, on four models: GPT-2 Small and Qwen2.5-Instruct at 0.5B, 1.5B and 7B. The prompts are raw sentences and are the same on all four models, so only the model changes. Part~A ranks components under mixed traffic, with 5 selected pairs and 53 days per model. Part~A's discovery and source pools have 194 prompts per category (amendment 8). Part~B1 repeats the two-name-mover certificate. Part~C tests how the pairing changes two heads' effects, at first and second order (Section~\ref{sec:study13-physics}). Part~D ranks heads under Study 2's prompt variations. Part~B2 repeats B1's claim with names as part of the distribution: larger name pools and a name margin.

\paragraph{Preregistration.} Hash locks froze the study before any data. The code release holds the plan, \nolinkurl{docs/STUDY13_DENSE_SET_PREREGISTRATION.md}, and its amendments, \nolinkurl{docs/STUDY13_AMENDMENTS.md}. Each of amendments 1--15 was committed before the data it touches. Five of them change what is reported. Amendment 1 scores existing methods on the same cases as CircuitPERTURB, against the same audit truth. Amendment 3 adds certified circuits on the Qwen2.5-Instruct models, in our own implementation, because the authors' code is not released (amendment 7). Amendment 4 adds a test of whether one name carries a name-mover ranking. Amendment 12 judges Part B2 by whether the audit's interval overlaps the certificate. Amendment 14 reports B2's underpowered Qwen2.5-Instruct audits without scoring them. The predictions on counts, correctness, first order and second order (P1, P2, P6 and P10) hold on all four models. The pairing prediction (P5) holds on GPT-2, 1.5B and 7B, but not at 0.5B (Section~\ref{sec:study13-physics}). Part~D is reported with no prediction. Part~E, Study 11's refusal direction at 0.5B and 1.5B, was preregistered but not run.

\paragraph{Results: component rankings under mixed traffic, and existing methods (Part~A).} Here a case is one pair of components on one day. In the original wording, the audit can tell which component matters more in 807 cases. CircuitPERTURB names the wrong component in none of them, given either logging option. In the held-out wording, one certificate names the wrong component, at 7B, given task and preamble shares. Every existing method that answers from the prompt set is wrong on 14--75\% of its answers, depending on the method and the model (Table~\ref{tab:s13-rivals}). A gradient method can also serve as a \emph{cheap audit}. It then replaces exact patching in the direct audit of each day's own prompts. On the Qwen2.5-Instruct models at 0.5B, 1.5B and 7B, that audit uses 233, 238 and 236 of the 480 prompts in the audit pool: the original-wording prompts with a defined restoration. A cheap audit needs the day's prompts, while CircuitPERTURB needs only the day's counts. A cheap audit also uses the same prompt sample as the truth, which makes its agreement look better than it is. Used this way, the gradient methods are wrong on 0--11\% of their answers at 0.5B and 1.5B, depending on the method. At 7B, attribution patching is wrong on 22.5--28.9\%, unclipped and clipped. Clipped EAP-IG, at that size, is wrong once in 138 answers. It also gives more right answers than CircuitPERTURB given task shares (137 against 113). Given task and preamble shares, CircuitPERTURB is right on 143. In Table~\ref{tab:s13-rivals}, the audit pool allows at most 128 prompts, and only 64 on 79, 42, 37 and 67 of the cases direct audits never decide; the full audit cannot decide 43, 53, 54 and 103 of them either.

\begin{table}[htbp]\centering\footnotesize\setlength{\tabcolsep}{3pt}
\caption{Study 13, Part~A: existing methods beside CircuitPERTURB on GPT-2 Small \citep{radford2019} and Qwen2.5-Instruct \citep{qwen2024} (5 pairs and 53 days per model, original wording; the control pair is not counted). The existing methods are CIF \citep{asiaee2026}, attribution patching \citep{nanda2023attribution} and EAP-IG \citep{hanna2024}, beside the prompt-set average. A case is one pair on one day; it counts when the audit certifies its sign. Each cell gives the share of answers that are wrong, then the numbers of right / wrong / no-answer cases. A sign computed on the prompt set is taken as true on every day. CircuitPERTURB: its certificate from each day's logged task shares, widened by the shift margin. First sub-row: the 50 random days on which at least 95\% of 200 simulated logs of 10,000 requests certify, averaged over the five pairs. Second sub-row: among the cases that direct audits never decide (no size certifies a sign in 95\% of 1,000 resamples), those CircuitPERTURB decides correctly (\nolinkurl{results/study13_score.json}, \texttt{study13\_gpt2\_score.json}, \texttt{study13\_rivals\_score.json}, \texttt{study13\_gpt2\_rivals\_score.json}).}\label{tab:s13-rivals}\label{tab:s13}
\begin{tabular}{lcccc}\toprule
 & & \multicolumn{3}{c}{Qwen2.5-Instruct} \\\cmidrule(lr){3-5}
 & GPT-2 & 0.5B & 1.5B & 7B \\\midrule
Cases the audit can decide & 222 & 212 & 211 & 162 \\\midrule
\multicolumn{5}{l}{\emph{Computed on the prompt set}}\\
Prompt-set average & 26.6\% (163/59/0) & 50.0\% (106/106/0) & 46.9\% (112/99/0) & 25.3\% (121/41/0) \\
CIF & 26.6\% (163/59/0) & 44.0\% (47/37/128) & 39.1\% (78/50/83) & 13.5\% (96/15/51) \\
Attribution patching & 29.7\% (156/66/0) & 50.0\% (106/106/0) & 58.8\% (87/124/0) & 75.3\% (40/122/0) \\
\quad clipped & 29.7\% (156/66/0) & 50.0\% (106/106/0) & 58.8\% (87/124/0) & 50.6\% (80/82/0) \\
EAP-IG & 29.7\% (156/66/0) & 50.0\% (106/106/0) & 43.1\% (120/91/0) & 25.3\% (121/41/0) \\
\quad clipped & 29.7\% (156/66/0) & 44.3\% (118/94/0) & 39.8\% (127/84/0) & 18.5\% (132/30/0) \\\midrule
\multicolumn{5}{l}{\emph{Cheap audits on each day's own prompts}}\\
Attribution patching & 0\% (130/0/92) & 3.6\% (106/4/102) & 0\% (23/0/188) & 22.5\% (31/9/122) \\
\quad clipped & 0\% (151/0/71) & 0.7\% (134/1/77) & 4.0\% (97/4/110) & 28.9\% (32/13/117) \\
EAP-IG & 5.5\% (171/10/41) & 2.2\% (177/4/31) & 10.3\% (157/18/36) & 0\% (32/0/130) \\
\quad clipped & 8.0\% (173/15/34) & 4.2\% (183/8/21) & 10.8\% (166/20/25) & 0.7\% (137/1/24) \\\midrule
CircuitPERTURB, from logged task shares & \textbf{0\%} (207/0/15) & \textbf{0\%} (205/0/7) & \textbf{0\%} (194/0/17) & \textbf{0\%} (113/0/49) \\
\quad random days certified from 10,000 requests, of 50 & 41.2 & 39.2 & 41.0 & 30.8 \\
\quad decided correctly where direct audits never decide & 49 of 107 & 50 of 110 & 49 of 118 & 28 of 161 \\
\bottomrule\end{tabular}
\end{table}

Computed on the prompt set, attribution patching is wrong on 75\% of its answers at 7B. On Study 12's harder tasks at 7B, it is wrong on more than half of the cases. Its error rate does not rise or fall steadily with model size. On real ChatGPT weeks, at the same three sizes, it is wrong on 40\%, 68\% and 24\% (Section~\ref{sec:study12-real}).

\paragraph{Head rankings under Study 2's variations on the Qwen2.5-Instruct models (Part~D).} No ranking among each model's role-tested heads depends on the prompt variations. Part~D tests this with Study 2's design. The largest crossings are 0.027, 0.023 and 0.017 at 0.5B, 1.5B and 7B, below the 0.05 selection floor. No checkable answer is wrong, whether Study 2's quality gates pass or fail (online supplement).

\paragraph{Name-mover rankings carried by one name (amendment 4).} For each model, every pair of its six top name-mover candidates is audited on B1's prompts. That is 15 pairs at 3 mixtures, or 45 cases per model. CircuitPERTURB's certificates are built on 14 names, with no name margin and with a Bonferroni correction over these cases. They reverse on new names in 0, 4, 0 and 10 cases (GPT-2, 0.5B, 1.5B, 7B). In 9 of these 14 reversals, one or a few names carry the claim, as Mary did on Pythia. Leaving out one of these names flips the certificate. At 7B, for example, head 27.21's effect exceeds head 27.5's by 0.04 on the 14 names. The difference comes only from Ashley. With Ashley as the answer, it is 0.614. With the other names, it is $-0.003$. On new names the order reverses ($-0.10$ to $-0.15$, by mixture). The other 5 come from the small pool of 14 names, not from one name. Now take every name-mover ranking on new names that was certified on the prompt set's own names (13 or 14; 21 in Study 1) with no name margin, in six settings: Studies 1, 4, 8, 10 and 13 B1, and Study 13's amendment 4. Over both wordings, the audit can check 233 of them. The prompt-set average is wrong on 33 of these, and CircuitPERTURB's certificates are wrong on 31. All of the certificates' wrong answers come from Study 4 and amendment 4 (Section~\ref{sec:review}; the breakdown is in the online supplement).

\paragraph{Name movers with names as part of the distribution (Part B2).} In Part B2, each certificate on B1's two name movers is widened by a \emph{name margin}. For each category, the name margin is the gap between the category's means on the source name pool and on a separate discovery pool with no shared names. It is measured before any audit. Part B2 draws 247 new names. A seeded shuffle splits them into four pools of 61: pilot, discovery, source and audit. The 3 names left over are not used. The audit is sized by Study 3's rule. On GPT-2 the audit has enough power, and the certificate passes amendment 12's overlap test at all three mixtures. The Qwen2.5-Instruct audits fell just short of the power threshold, so they are reported but not scored (amendment 14). At every mixture and size, the audit's interval overlaps the widened certificate. The audit decides 11 of the 12 cases. Neither the certificate nor the prompt-set average is wrong on any of them.

\paragraph{Certified circuits on the Qwen2.5-Instruct models (amendment 3).} The certified-circuit test of the GPT-2 head-to-head (Section~\ref{si:head-to-head}) is repeated on the three Qwen2.5-Instruct models. It keeps GPT-2's certification settings ($\tau=0.90$, $p_{\mathrm{del}}=0.95$, target $K=0.6$). CircuitPERTURB gives no wrong answer about the circuit's accuracy at any size. At 0.5B, 1.5B and 7B, it is right on 2, 47 and 29 mixes, and it declines to answer on 3, 8 and 20. The certified circuit keeps 9--12\% of the edges, depending on the size. On fresh traffic it falls more than 0.05 below the full model on 55 of 55 checkable mixes at 1.5B and on 49 of 49 at 7B. At 0.5B and 1.5B it falls short even on its own discovery prompts (exploratory; online supplement). The EAP-IG circuit at its usual size (10\% of edges) is not sufficient on any mix at 0.5B and 1.5B. For this circuit, CircuitPERTURB is right on 55 of 56 mixes at each of these sizes and declines to answer on one.

\paragraph{Checks.} At 1.5B, the control pair's difference in its weaker name category (0.085) is within the shift margin (0.088). So CircuitPERTURB abstains on 48 of 49 checkable control days. On the other models it is right on every control day. The certified-circuit comparison reuses GPT-2's certification settings on these models. A failure there could come from those settings, not from the traffic, so it gives no headline result. At 0.5B the circuit is within 0.05 of the full model on all 5 of the 56 mixes that the audit decides. The two 0.5B results use different prompts: the circuit is 0.13 below the full model on its 100 discovery prompts, but its gap on the fresh traffic is $-0.085$ to $+0.03$, depending on the mix. At 7B the full model is weak on these raw sentences. Its accuracy is 0.27 on plain prompts and 0.25 on the circuit's discovery prompts.

\subsection{Study 17: Name Movers With Names as Part of the Distribution, Powered}\label{sec:study17}

\paragraph{Design.} Study 17 tests Part B2's name-mover claims again on fresh name pools, with an audit large enough to have power.
\begin{itemize}
\item \emph{Models and prompts.} The models are Qwen2.5-0.5B-, 1.5B- and 7B-Instruct, run as in Study 13 (raw sentences, original wording). The study uses Part B2's templates, four categories and three mixtures (uniform, diagonal-heavy and anti-diagonal-heavy).
\item \emph{Fresh names.} Names come from the U.S. Social Security Administration's national baby-names file (1880--2025). A name is admitted only if it meets three conditions: it is a single Qwen2.5 token with a leading space; it is on no earlier list (Study 12's 347, Study 1's 45, Wang et al.'s 99, B2's 247); and it is not an ordinary English word in lowercase. A seeded hash splits the 244 most common admitted names into four pools of 61: pilot (never measured), discovery, source and audit. The split was committed before any forward pass.
\item \emph{Claims.} (a) Part B2's claim on each model's top two name movers, at the three mixtures: 3 cases per model. (b) Every pair of the model's six top name-mover candidates, as Study 13 chose them: 15 pairs at three mixtures, or 45 cases per model. These include the 14 claims that reversed on new names there.
\item \emph{Certificates.} Discovery and source each use 182 ordered name pairs per category. The name margin of a category is $|\bar d_{\mathrm{source}}-\bar d_{\mathrm{discovery}}|$. The certificate for mixture $w$ is $w^\top\bar d_{\mathrm{source}}\pm w^\top(\text{margin})$. It states the sign, or it declines to answer (abstains) when the range contains zero.
\item \emph{Audit and truth.} The audit has 1,600 prompts per category, or 6,400 per model. The truth is the audit's sign at a Bonferroni-corrected 0.05. Per model, the correction is over 3 cases for (a) and over 45 for (b). The audit uses CIF's betting interval for the uniform mixture and the stratified Welch interval for the other two. If the audit cannot decide a case, the case is unverifiable and never counts as right.
\item \emph{Power.} Part B2's rule counts a case as powered when $t\cdot\mathrm{SD}/\sqrt n\le|\text{effect}|/3$ at $n=6{,}400$, computed on the discovery pool. By this rule, 38, 42 and 37 of the 45 (b) cases are powered at 0.5B, 1.5B and 7B.
\end{itemize}

\paragraph{Preregistration.} A hash lock froze the study before any study datum. The certificates and the scoring code were committed before any audit datum (code release, \nolinkurl{docs/STUDY17_NAMES_POWERED_PREREGISTRATION.md} and \nolinkurl{docs/STUDY17_AMENDMENTS.md}). P1: no certified answer has the wrong sign on a verifiable case. P2: for (a), the audit's 95\% interval overlaps the certificate at every mixture and size. P3: no call that the leave-one-name-out check keeps has the wrong sign. At 7B, the check kept 4 wrong calls, and 5 under the locked score (online supplement). Amendment 1 came after scoring. It re-scores the uniform-mixture audits with the prompts in seeded random orders, as CIF's betting interval requires. This valid score is reported beside the locked score (Checks).

\paragraph{Results.} P1 and P2 hold on the valid score. The locked score counts one wrong answer (Checks). Test (a) reuses one (b) pair at a Bonferroni level of 0.05/3 and agrees with it, so the counts use the 45 (b) cases per model. Of the 117 name-mover cases the audit can check, the certificate ranks 102 correctly, abstains on 15 and is never wrong (Table~\ref{tab:study17}). The prompt-set average over the same 61 source names is wrong on 6 of the 117, including 4 of 33 at 7B. The certificate abstains on all 6. An exploratory comparison, made after scoring, shows what the name margin does. On Study 17's audit, Study 13's amendment-4 certificates, built on 14 names with no name margin, are wrong on 17 of the 117 cases: 0, 4 and 13 at 0.5B, 1.5B and 7B. The prompt-set average over 61 names, also with no margin, is wrong on 6. The certificates with the name margin are wrong on none. In Study 13, 14 of CircuitPERTURB's name-mover certificates without a name margin reversed on new names. Here the audit can check 10 of them. The certificate answers 6 of these correctly and abstains on 4. None is wrong. The audit cannot decide the other 4. On 2 of them the certificate abstains, and on 2 it answers. One of these answers misses its certified range. At 0.5B, on the anti-diagonal-heavy mixture, the certificate puts the difference between heads 23.8 and 23.11 in $[0.008,0.039]$. The audit's Bonferroni-corrected interval is $[-0.006,0.006]$.

\begin{table}[htbp]\centering\footnotesize\setlength{\tabcolsep}{4pt}
\caption{Study 17, 45 (b) cases per model. The (a) rows show test (a), which reuses one (b) pair. Main entries use the valid score: uniform-mixture audits in random order, seed 0. Seeds 1 and 2 move at most one case per model between right and unverifiable. Where the locked score on the stored order differs, it is given in brackets. Prompt-set average: the sign of the source pool's mixture-weighted mean, with no margin. Study 13's 14-name certificates: amendment 4's certificates, with no name margin, graded on this audit (exploratory, after scoring). Certificate width: over the 45 (b) cases (\nolinkurl{results/study17_score.json}, \texttt{study17\_order\_check.json}, \texttt{study17\_comparator.json}, \texttt{study13\_names\_score.json}).}\label{tab:study17}
\begin{tabular}{lccc}\toprule
 & 0.5B & 1.5B & 7B \\\midrule
Checkable & 39 & 45 & 33 [34] \\
\quad Certificate right / abstains / wrong & 37 / 2 / 0 & 42 / 3 / 0 & 23 / 10 / 0 [23 / 10 / 1] \\
\quad Prompt-set average over 61 names wrong & 0 & 2 & 4 [5] \\
\quad Study 13's 14-name certificates wrong & 0 & 4 & 13 \\
(a) top two name movers & 21.11 vs 20.12 & 27.2 vs 24.10 & 24.23 vs 27.15 \\
\quad on fresh names & 2 right, 1 unverifiable & 3 right, about $-0.11$ & 3 right, $+0.04$--$0.05$ \\
Study 13's reversals: right / abstains / unverifiable & 0 / 2 / 2 & none reversed & 6 / 2 / 2 \\
Certificate width, median (range) & 0.025 (0.009--0.047) & 0.060 (0.024--0.123) & 0.025 (0.010--0.105) \\
\bottomrule\end{tabular}
\end{table}

\paragraph{Checks.} CIF's betting interval assumes that the audit prompts arrive in random order. Study 17 stored them in four blocks, one per category. On that order, the uniform-mixture interval collapses to the sample mean (zero width) in 25 of the 45 distinct cases. The stratified intervals of the other two mixtures do not depend on order. In seeded random orders (seeds 0, 1 and 2), no interval collapses. The two scores differ on five uniform-mixture cases. At 0.5B, heads 21.11 vs 20.12 and heads 23.8 vs 22.1 trade right and unverifiable. At 7B, heads 24.23 vs 27.21 and heads 27.4 vs 27.5 trade likewise. These swaps cancel in the totals. The fifth case is heads 24.23 vs 27.3 at 7B, wrong under the locked score and unverifiable under the valid one. There the certificate puts the difference in $[-0.028,-0.003]$. The locked score's interval has zero width, at $+0.005$. In this case the name margin, measured between two pools of 61 names, did not cover the shift to the audit pool.

\subsection{Study 12: Head Groups and MLPs on Harder Tasks at 0.5B, 1.5B and 7B Parameters}\label{sec:study12}

\paragraph{Design.} The claims rank heads, MLPs and groups of heads in Qwen2.5-0.5B-, 1.5B- and 7B-Instruct \citep{qwen2024}. The models run in 32-bit precision at pinned revisions, with the chat template and the default system prompt. Six tasks give ten categories. Four are harder tasks, and each has a property that the log records. The property splits the task into two categories. The other two are anchor tasks, with one category each. T1 is exam questions from MMLU \citep{hendrycks2021} with balanced answer letters, split by area: STEM and humanities, or social sciences and other. T3 is two-step facts from TwoHop \citep{yang2024}, split by whether the bridge is a place or a person. T5 is in-context patterns with conflicting examples, on countries or on verbs. T6 is lookups in records of 500 to 1,000 tokens, asking for the last update or for a two-step lookup. The anchors are Study 10's repeated-name task (T7) and fact recall (T8). Each category has 150 prompts in each of three pools: discovery, source (the prompt set) and audit. The pools share no prompt with one another, and none of their prompts was used in a pilot.

The candidate components are every head and every MLP, plus one group per task made of that task's four top heads. A gradient scan on the discovery pool ranks the heads and MLPs. Each task's six top components and its group are then patched on all discovery prompts. For components A and B, let $d_1$ and $d_2$ be the mean of $r_A-r_B$ on each of two tasks. The pair's crossing strength on these tasks is $\min(\max(d_1,d_2),-\min(d_1,d_2))$. It is positive only when the two tasks rank the pair in opposite orders, and it is then the smaller of the two gaps. Pairs that cross by at least 0.10 on the discovery pool are eligible. Up to ten are selected, strongest first, plus one control pair. On a given day, a pair's claim is the sign of $d=r_A-r_B$ on that day's traffic: which of the two components matters more. Each selected pair has a high task and a low task, both fixed on the discovery prompts. The pair's swap between these two tasks is confirmed on the audit prompts when one-sided paired $t$ tests put $d$ above $+0.10$ on the high task and below $-0.10$ on the low task. The tests are Bonferroni-corrected over the ten pairs.

Each pair's claim is judged on 50 random days, mixes drawn from a flat Dirichlet$(1,\dots,1)$ over the ten categories and restricted to the passing categories at each size, plus one day for each single passing category. The log records either the share of each task, or the share of each task and property. CircuitPERTURB's primary answers use the second, finer log. Its certificates are widened by the shift margin. For each task, the shift margin is the largest gap, over the task's categories, between a category's effects on the two halves of the source pool. The ground truth for a day is an audit of that day's mix on the full audit pool. A pair-day is one pair of components on one day. It is checkable when this audit can tell which component of the pair matters more. Four other methods are compared: three existing methods and Log Reweighting. The prompt-set average weights the passing categories equally. Attribution patching \citep{nanda2023attribution} is either computed on the prompt set or run as a cheap audit of the day's own prompts. A group's attribution estimate is the sum of its heads' estimates. The direct audit samples the day's prompts by category, on a grid of 40, 80, 120 and 150 per category. A prompt whose clean and corrupted scores are too close has no restoration and is dropped. The direct audit's largest size is the largest that every category can still supply after these drops: 120 at 0.5B, and 80 on 510 of the 560 pair-days at 1.5B and on 520 of the 600 at 7B. The fourth method is Log Reweighting: the per-category effects weighted by the logged shares, with no range and no abstention.

\paragraph{Preregistration.} The plan was frozen with hash locks before any study data existed. The certificates, the count-only draws, the audit sizes and the scoring code were committed before any audit datum (code release, \nolinkurl{docs/QWEN_STUDY12_PREREGISTRATION.md} and \nolinkurl{docs/QWEN_STUDY12_AMENDMENTS.md}). The amendments below change what is reported. Each was logged before the data it governs.
\begin{itemize}[leftmargin=*]
\item The gradient scan and each task's top components use the full discovery pool, not only its first 30 prompts.
\item At each size, pairs are selected only from the tasks that pass all five quality gates at that size. The other tasks are reported separately.
\item P1 is scored pair by pair, as in Study 10. This is stricter than scoring the share of days pooled over the pairs.
\item Wrong signs count on every pair-day that the full audit pool can check, even where the pre-audit sizing rule labeled the pair-day underpowered, because that label only sets the direct audit's size. Of the checkable pair-days, 43, 43 and 56 are labeled underpowered at 0.5B, 1.5B and 7B. CircuitPERTURB answers 0, 3 and 8 of them, and none of these answers is wrong.
\item P4 compares the strongest crossing between the two anchor tasks. This measure was defined before the 7B value was seen.
\item The real-traffic analysis (Section~\ref{sec:real}) was added. Attribution patching was added as an existing method to compare, on random days and on real days.
\end{itemize}

\paragraph{Results.} On the discovery pool, 35 component pairs cross by at least 0.10 at 0.5B, 102 at 1.5B and 189 at 7B. The quality gates were fixed on the 7B model, and all six tasks pass there. At 1.5B four tasks pass: T3, T5 and the two anchors. At 0.5B only the two anchors pass. The clean accuracies are in the online supplement. Table~\ref{tab:s12-pairs} lists the ten selected pairs at each size, chosen from the passing tasks. The crossings are measured only on the passing tasks, but the candidate components include every task's group. So at 0.5B, G3, the group of two-step-fact heads, enters one selected pair and the control pair, although two-step facts fail the gates at that size. On the fresh audit prompts, the selected pairs' crossing strengths change by at most 0.113. The strongest pair at 7B is the group for two-step facts against the group for long records. Its crossing strength on the audit prompts is 0.72. Every selected pair at 7B involves a group of heads. Seven pit one group against another, and three set MLP~23 against a group.

\begin{table}[htbp]\centering\footnotesize\setlength{\tabcolsep}{3.5pt}
\caption{The ten selected pairs at each size, ordered by crossing strength on the discovery prompts. Disc.\ and Audit give the crossing strength on the discovery prompts and on the audit prompts. G$k$ is the group of task T$k$'s four top heads. $\ell.h$ is head $h$ of layer $\ell$, and MLP$\ell$ is the MLP of layer $\ell$.}\label{tab:s12-pairs}
\begin{tabular}{lcc@{\hspace{10pt}}lcc@{\hspace{10pt}}lcc}\toprule
\multicolumn{3}{c}{0.5B} & \multicolumn{3}{c}{1.5B} & \multicolumn{3}{c}{7B} \\\cmidrule(lr){1-3}\cmidrule(lr){4-6}\cmidrule(lr){7-9}
Pair & Disc. & Audit & Pair & Disc. & Audit & Pair & Disc. & Audit \\\midrule
G7 vs G8 & 0.555 & 0.464 & G3 vs G7 & 0.762 & 0.759 & G3 vs G6 & 0.731 & 0.719 \\
G3 vs G7 & 0.403 & 0.289 & G7 vs G8 & 0.707 & 0.714 & G6 vs G7 & 0.597 & 0.624 \\
MLP4 vs 20.12 & 0.254 & 0.266 & G3 vs G5 & 0.629 & 0.586 & G3 vs G7 & 0.589 & 0.587 \\
MLP4 vs 22.6 & 0.254 & 0.264 & 22.6 vs G5 & 0.628 & 0.621 & MLP23 vs G7 & 0.472 & 0.406 \\
MLP4 vs 20.7 & 0.250 & 0.261 & 22.6 vs G7 & 0.522 & 0.484 & MLP23 vs G3 & 0.470 & 0.404 \\
MLP4 vs G7 & 0.244 & 0.252 & G5 vs G8 & 0.484 & 0.426 & G7 vs G8 & 0.423 & 0.451 \\
MLP4 vs MLP23 & 0.208 & 0.227 & G5 vs G7 & 0.481 & 0.426 & G6 vs G8 & 0.419 & 0.445 \\
MLP4 vs MLP22 & 0.207 & 0.215 & 22.6 vs 24.10 & 0.359 & 0.365 & G1 vs G3 & 0.416 & 0.406 \\
MLP21 vs 20.12 & 0.197 & 0.190 & 24.10 vs G5 & 0.356 & 0.366 & G1 vs G7 & 0.399 & 0.389 \\
MLP21 vs 22.6 & 0.197 & 0.188 & 22.6 vs MLP22 & 0.333 & 0.258 & MLP23 vs G6 & 0.385 & 0.321 \\
\bottomrule\end{tabular}
\end{table}

\paragraph{Predictions.} Three of the four preregistered predictions P1--P4 hold. A further prediction, P5, concerns a guard that drops one item per task and recomputes the certificate. The items are the question, entity, mapped word, person, names or subject. P5 is reported in the online supplement.
\begin{itemize}[leftmargin=*]
\item \emph{P1, counts alone: out of reach for four pairs.} P1 predicted that at 7B, certificates built from the counts in 10,000 logged requests would decide at least half of the 50 random days, for every selected pair. Four of the ten pairs do so, on 43, 32, 30 and 25 days. The others decide 24, 20, 20, 20, 17 and 12 days. None of these certificates is wrong. An exploratory diagnosis after scoring shows why (\nolinkurl{results/study12_p1_ceiling.json}). Even the exact logged shares decide only 22, 22, 21 and 18 days for four of the pairs, because their certified ranges contain zero on most days. No number of logged requests could meet the bar for them. With 100,000 logged requests, the other six pairs all reach it: the two that missed only because counts from 10,000 requests are noisy rise from 24 to 31 days and from 20 to 26. No certificate is wrong at any number of requests. At 0.5B and 1.5B, the exact shares keep one pair each below 25 days.
\item \emph{P2, correctness, holds.} The audit can check 465 pair-days at 0.5B, 501 at 1.5B and 522 at 7B. On these, none of CircuitPERTURB's primary answers names the wrong component. Its answers agree with the audit on 363, 385 and 355 pair-days. On the other 102, 116 and 167, CircuitPERTURB declines to answer. For every selected pair, the prompt-set average is wrong on at least one checkable day.
\item \emph{P3, swaps at 7B, holds.} P3 predicted at least five swaps confirmed on the audit prompts. The swaps of all ten selected pairs are confirmed there, at every size. Each swap has the predicted sign and goes beyond $\pm0.10$. This holds under Bonferroni over the ten, and also under Benjamini--Hochberg, Benjamini--Yekutieli and Holm.
\item \emph{P4, scale, holds.} Only the two anchor tasks pass the gates at both 0.5B and 7B, so P4 compares crossings between these two tasks. It predicted that the strongest confirmed crossing is no weaker at the larger size. At 7B the strongest confirmed crossing is 0.49 (G3 against G7, measured on the two anchor tasks). At 0.5B it is 0.46 (G7 against G8).
\end{itemize}

\paragraph{The same claims judged by existing methods.} All methods judge the same claims on the same checkable pair-days, as in the article's Extended Data table on the harder tasks. The prompt-set average is wrong on 38\%, 23\% and 24\% of them at 0.5B, 1.5B and 7B. Attribution patching computed on the prompt set is wrong on 44\%, 50\% and 57\%. Attribution patching can also serve as a cheap audit of 40 prompts per category, drawn from a random day's traffic. Used this way, it certifies a sign in 0.667, 0.473 and 0.279 of its draws. In 17\%, 12\% and 45\% of these certified draws, it names the wrong component. A direct audit of the same size certifies a sign in 0.780, 0.829 and 0.792 of its draws. Fewer than 1 in 10,000 of these signs are wrong. Both audits' rates are averages over 500 pair-days at each size: 10 pairs on 50 random days each. The direct audit decides a pair-day when it certifies a sign in at least 95\% of its resampled draws. Even at the largest size its grid allows, it never decides which component matters more on 80, 91 and 132 of the selected pairs' 520, 560 and 600 pair-days. On 55, 59 and 78 of these pair-days, the two components lie so close to their crossing that even the full audit pool cannot tell which matters more. There, the direct audit spends 52,800, 107,640 and 219,200 forward passes at its largest size and still gives no answer. This counts 4 forward passes per prompt, for every sampled prompt in every category of the day's mix (\nolinkurl{results/study12_audit_passes.json}). CircuitPERTURB declines to answer on 55, 58 and 77 of them, with no forward pass on the target. CircuitPERTURB measures each component's per-category effects once, in one catalog. For every pair at every size, this catalog costs fewer forward passes than the direct audits summed over the days. On the selected pairs' 465, 501 and 522 checkable pair-days, CircuitPERTURB gives an answer on 363, 385 and 355 (78\%, 77\% and 68\%), and none of these answers is wrong. The control pair adds 52, 56 and 60 checkable pair-days, all answered right except 2 abstentions at 7B. Log Reweighting, given the same shares, is wrong on 0, 3 and 2 of the selected pairs' pair-days and right on every control pair-day. CircuitPERTURB declines to answer on each of its wrong pair-days. Certificates built from the counts in 10,000 logged requests alone decide 329, 300 and 243 of the 500 random pair-days (66\%, 60\% and 49\%). None of these certificates names the wrong component.

\paragraph{Groups and single components (reported with no prediction).} At every size, the median crossing is stronger between groups of heads than between single components. For each of the 15 pairs of tasks, take the strongest crossing on the discovery prompts. Between single components, its median is 0.35, 0.33 and 0.17 at 0.5B, 1.5B and 7B. Between groups, its median is 0.54, 0.64 and 0.36. The largest crossings are in the online supplement. Crossings between single components are weakest at 7B. This is what one expects if a larger model spreads a role over more heads.

\paragraph{Checks.} Before any Study 12 data existed, the analysis code reproduced the stored analyses of Studies 3 and 10 exactly. At every size, batched and unbatched measurements agree within $6.6\times10^{-5}$ (online supplement). Clipping attribution patching's restorations to $[0,1]$ does not remove its errors at 7B (online supplement). Its error rates here describe ten pairs selected because they swap. They are not attribution patching's error rate in general.

\subsection{Study 12: Which Component Matters More on Real ChatGPT Weeks}\label{sec:real}\label{sec:study12-real}

\paragraph{Design.} This secondary analysis judges the same claims on real weeks of ChatGPT traffic, in place of the random days. The traffic is the public WildChat log of conversations with ChatGPT \citep{zhao2024wildchat}. It has 395,867 distinct English first turns, grouped by calendar week. Each turn is labeled with one of the study's tasks or as ``other''. Turns labeled ``other'' are dropped, and the tasks keep their proportions in the log. Only weeks with at least 100 labeled requests are scored. Days are reported but not scored. The existing methods are those of the random days, computed with the same functions. In the all-tasks analysis, the prompt-set average and attribution patching on the prompt set use the equal mix of all ten categories, at every size. At 0.5B and 1.5B, this mix includes the categories of tasks that fail the quality gates there. In the primary analysis, as on the random days, they use the equal mix of the passing categories.

\paragraph{Labels, and a first labeler that failed its check.} The first labeler used two open 7B classifiers, Mistral and OLMo-2. They labeled every turn. To check the labels, fresh blind readers then read 1,844 sampled turns. The readers were Claude Opus subagents that never saw a label. No task reached the preregistered precision threshold of 0.85. Precision was 0.77 for exam questions, 0.17 for fact recall and at most 0.03 for the rest. The analysis with these labels stopped there (online supplement).

The second labeler has two stages. Claude Haiku 5.5 labels every turn. Claude Sonnet 5.5 then re-reads the 20,644 turns that Haiku tags as a task, and gives the final label. A task enters the analysis only if a fresh blind reading of new samples finds a precision of at least 0.85. Each sample holds 200 labels, or all 59 for two-step facts. Precision is 0.98 for exam questions (5,168 labeled) and 0.91 for fact recall (4,931). It is 0.835 for conflicting patterns (213), 0.67 for long records (303) and 0.47 for two-step facts (59). So only exam questions and fact recall enter. Recall comes from a stratified blind sample of 1,000 turns labeled ``other''. It is 0.95 [0.67, 0.98] for exam questions and 0.58 [0.40, 0.74] for fact recall, with 95\% Clopper--Pearson intervals. The readers were Claude Opus 5.5 subagents. After safety flags, other Claude Opus versions read part of one reader's share of turns. Hidden re-reads checked how well the readers agree (online supplement). Haiku also names each exam question's subject, which gives its area. The area's precision is 0.935. There are 2,140 questions in STEM and humanities and 3,028 in social sciences and other. Together with fact recall, 10,099 turns enter the analysis.

\paragraph{Label error becomes part of the certificate.} Take a task with labeled count $n_t$ in a week. With precision $\pi_t$, the labeled turns hold $n_t\pi_t$ true items of the task. The recall $\rho_t$ is the share of the week's true items that the labeler finds. So the week's true count is $N_t=n_t\pi_t/\rho_t$. Precision and recall enter over their 95\% intervals, through one factor $f_t=\pi_t/\rho_t$ per task, the same for every week. The factor is $f\in[0.97,1.48]$ for exam questions and $[1.17,2.38]$ for fact recall. Together, the two ranges form a box: the labels' error range. A week's mix is $N_t/\sum_s N_s$ over three categories: exam questions in each of the two areas, and fact recall. A claim is certified only if it holds for every mix that this box allows. The claim's value is a ratio of linear functions of $N$, so its extremes lie at the box's four corners. The ground truth reweights the fresh audit pool to each week's mix, with a Welch interval, at every point of a $101\times101$ grid over the box. If the audit does not certify the same sign at every point of the grid, it cannot decide that claim in that week.

\paragraph{Preregistration.} A dated amendment added this analysis before any crossing was computed, and before any request was counted or labeled. It is reported with no prediction (code release, \nolinkurl{docs/STUDY12_REAL_TRAFFIC_DESIGN.md} and the amendment log above). The amendments below change what is reported. Each was logged before any week was scored.
\begin{itemize}[leftmargin=*]
\item The two-stage labeler replaced the open classifiers after they failed the precision check.
\item Recall comes from the stratified sample of 1,000 turns labeled ``other''. Precision and recall both enter each week's counts.
\item The primary analysis uses the tasks that pass the gates at each size. The analysis on all tasks is reported beside it.
\end{itemize}

\paragraph{Results.}\label{tab:s12-real} These results use every task whose labels pass the check (the all-tasks analysis). Over 47 weeks, CircuitPERTURB is never wrong about any of the ten selected claims at any size. The article's Extended Data table on real ChatGPT weeks gives the counts. A claim-week is one claim in one week. At 7B, the prompt-set average gets two claims wrong in all 47 weeks, and CircuitPERTURB gets both right in all 47. One claim is the group for two-step facts against the group for long records. The other is the group for long records against the group for fact recall. Take the claim on two-step facts against long records. On the prompt set's equal mix of the ten categories, the difference between the two groups is $-0.002$. On the real weeks, which are made of exam and fact-recall questions, the audit puts it at 0.14 to 0.42, depending on the week. Attribution patching, run as a cheap audit of 40 prompts per category, certifies a sign in 0.48, 0.21 and 0.017 of its draws at 0.5B, 1.5B and 7B. A direct audit of the same size certifies a sign in 1.00, 0.80 and 0.75 of its draws, and never a wrong one. Log Reweighting, given the labeled counts, is never wrong on a claim-week the audit decides. It is wrong somewhere in the labels' error range on 10 undecided claim-weeks at 1.5B and 15 at 7B. CircuitPERTURB abstains on each of them.

\paragraph{A head-group ranking that changes between real weeks.} At 7B, take the group of heads for exam questions against the group for two-step facts. The audit finds that the exam-question group matters more in four weeks (2023-W18, W26, W45 and W49). The two-step group matters more in one week (2023-W34, the week of 21 August). In the other 42 weeks, the audit cannot decide which group matters more. CircuitPERTURB certifies that the exam-question group matters more in the four weeks. It declines to answer on W34 and on 39 of the weeks the audit cannot decide. In the other three weeks, it answers that the exam-question group matters more, and the audit cannot decide these weeks. The prompt-set average says that the exam-question group matters more in every week. It is therefore wrong on W34. On 18 more weeks, it is wrong somewhere in the labels' error range. Attribution patching computed on the prompt set says that the two-step group matters more in every week. It is wrong over the whole range on the exam-question group's 4 weeks. It is wrong somewhere in the range on 27 more weeks.

\paragraph{The preregistered primary analysis, and days.} In the preregistered primary analysis, the claims are judged only on the tasks that pass the gates at each size. At 0.5B and 1.5B, fact recall is the only passing task that appears in the real traffic. So every week's mix is fact recall alone. Only 16 weeks have at least 100 fact-recall requests. On these weeks, the prompt-set average is wrong on 128 of the 160 claim-weeks at 0.5B, for 8 of the 10 pairs. At 1.5B it is wrong on 16, all for one pair. CircuitPERTURB is right on all 160 at each size. At 7B, every count of the primary analysis is the same as in the all-tasks analysis above. Its cheap audits are drawn afresh, and their rates are the same up to rounding. On the five days with at least 100 labeled requests, CircuitPERTURB gives no wrong answer at any size (online supplement).

\providecommand{\MOE}[1]{\textcolor{red}{[#1]}}

\subsection{Study 14: Which Expert Matters in MoE LLMs}\label{sec:moe}\label{sec:moe-details}

\paragraph{Design.} OLMoE-1B-7B \citep{muennighoff2024olmoe} has 16 layers. Each layer has 64 routed experts, and each token is sent to 8 of them. It has no shared expert. Qwen1.5-MoE-A2.7B \citep{qwen2024moe} has 24 layers, with 60 routed experts per layer and 4 per token. It also has one shared block that every token uses, behind a sigmoid gate. Both are base models at pinned Hub revisions. Both run in 32-bit precision with TF32 off, through one MoE forward pass written for both. The study looks at three MoE layers of each model: the first, a middle one and the last. These are layers 0, 7 and 15 on OLMoE, and layers 0, 11 and 23 on Qwen1.5-MoE. Every effect is exact: it comes from rerunning the model, not from gradients. On each model, a run stops unless four checks pass on the GPU. One check is that patching every routed expert and the shared block together reproduces the whole layer to within $10^{-4}$ (online supplement).

\emph{Traffic and pools.} The experts are compared on five domains, the ones in OLMoE's released routing texts: arXiv papers, GitHub code, C4 web text, Books and Wikipedia. The population is these released texts, not each domain at large. The texts are cut into 2,048-token chunks, as OLMoE's routing script cuts them. Each chunk is cut into eight 256-token windows. A window's score is the mean log-probability of the true next token over the window's last 128 OLMoE tokens. Both models score the same characters. A hash of each chunk sends it to one of four pools: discovery, catalog 1, catalog 2 or the audit. Discovery selects the pairs, the catalogs measure per-domain effects, and the audit checks the answers. The two catalogs form the prompt set. Each released file repeats its own text. So every pool holds only chunks that lie wholly inside the file's first copy (amendment 5). No text is in two pools. The first copy holds about 11 arXiv papers, a handful of books and about 220 Wikipedia articles. Effects cluster by block of text. In the pre-study pilot runs (the screens), the median correlation of effects within a chunk was 0.086, and the largest was 0.80. So, by a rule fixed before the study, each row of the analysis is a chunk mean. Every interval and test runs over chunks, stratified by domain. Both models use the same audit pool. It has 21 arXiv chunks, 21 Books chunks, 20 C4 chunks, 18 GitHub chunks and 24 Wikipedia chunks.

\emph{Units and effects.} A unit is a single routed expert, a group of experts, the whole MoE layer, Qwen1.5-MoE's shared block, or an attention head. Two operations knock a unit out. Removal drops the expert's router logit before the softmax, so its tokens go to the next experts in line. Removal is the primary operation for experts and groups. Zeroing sets the unit's output to zero and keeps the routing. Zeroing is primary for the shared block, the layer and heads, and it is also reported for experts. A unit's harm on a chunk is the drop in mean log-probability when the unit is knocked out, in nats (natural-log units) per token. A group holds a domain's top experts by harm on the discovery text. It has as many experts as one token is sent to: 8 of 64 on OLMoE and 4 of 60 on Qwen1.5-MoE. Groups of 8 of 60 are also reported. A claim compares two units of the same kind on one day. It states the sign of their harm difference, weighted by that day's mix of domains.

\emph{Selection.} The pairs of units are chosen on the discovery text. Let $D_d$ be the difference between the two units' mean harms on domain $d$. A pair's crossing strength is $\min(\max_d D_d,\,-\min_d D_d)$. In words: take the largest gap by which one unit's harm exceeds the other's on some domain, and the largest gap the other way. The crossing strength is the smaller of these two gaps. Expert pairs and group pairs with a strength of at least $\tau=0.005$ nats per token are candidates. Heads are measured only for H1, which compares crossings across unit kinds. $\tau$ is the smallest round value that is at least twice the median standard error of a domain mean. The strongest candidates are taken first, at most two per unit, up to $K=10$ pairs. OLMoE has 201 candidates and $K=10$. Qwen1.5-MoE has 22 candidates. All of them are at layer 23 except one group pair at layer 11. This model's $K$ is 9, because the rule of at most two pairs per unit uses up its candidates.

\emph{Days, logs and the true sign.} A day is a mix of the five domains. On each model, each pair of units is ranked on 50 random days and on the five single-domain days. The random days are drawn from a flat Dirichlet over the domains, with the seed fixed when the preregistration was frozen. The log tells CircuitPERTURB how a day's requests split. The primary log records two shares: technical text (arXiv and GitHub) and general text (C4, Books and Wikipedia). It does not record the split inside each share. The secondary log records all five domain shares. CircuitPERTURB certifies a sign only if that sign holds for every mix the log allows. It works from the per-domain values in the catalog pools, widened by the shift margin, computed as in Study 12. Count-only certificates work from the request counts in a log of 10,000 requests. The true sign on each day comes from a direct audit of that day's mix on the audit pool. The audit is a stratified Welch test over chunks, two-sided at $0.05/K$. If the audit cannot decide the sign, the pair is not checkable on that day.

\emph{Existing methods.} The routing-count reading ranks two experts, or two groups, by how often the router uses each. It is the evidence OLMoE's authors give for specialization \citep{muennighoff2024olmoe}. It says that the unit with the larger routing share, weighted by the day's mix, matters more. The shares are counted on the scored tokens of the catalog pools. A group's share is the sum of its members' shares. This reading is defined only for experts and groups. The prompt-set average weights the catalogs' domains equally. Attribution patching estimates each unit's harm to first order. It is computed on the prompt set. It also runs as a cheap audit of 10 chunks per domain on each day. It runs unclipped (primary) and clipped at zero. Clipping assumes that knocking out a unit cannot help. CIF's betting interval needs a known bound on the harm differences. Here each pair's bound is the largest absolute harm difference in the catalogs, rounded up to the next multiple of 0.05. EAP-IG's released code has no MoE graph, so EAP-IG is not run.

\paragraph{Preregistration.} Study 14 was preregistered and frozen with hash locks before any study datum (code release, \nolinkurl{docs/STUDY14_MOE_PREREGISTRATION.md} and \nolinkurl{docs/STUDY14_AMENDMENTS.md}). There were six amendments. Each was recorded before the data it touches. Five of them change what is reported. Amendment 1 makes the exactness checks stop a run. The gradient checks are reported and stop nothing. Amendment 3 computes H1 on the audit pool under zeroing. Amendment 4 states that CIF's bound and the clipped attribution patching are our readings of methods built for scores in $[0,1]$. Amendment 5 came before any audit datum. It keeps only text from the first copy of each released file. Discovery was rerun on both models. Each released file repeats 81--100\% of its text. Before the amendment, 39--56\% of audit windows had shared at least half their text with discovery or a catalog. The hash assignment is unchanged. The earlier discovery, selection and catalog results are kept as a record. They enter no analysis. The screens behind $\tau$, the clustering rule and the expected supply of pairs used text that overlaps the pools. They informed only the design. Amendment 6 adds the consistency check with \citet{engmann2026}.

\paragraph{Results.} \emph{Which expert matters more depends on the domain.} A swap is a pair of units whose ranking reverses between two domains. On OLMoE, the audit's fresh text confirms 7 of the 10 selected swaps. On Qwen1.5-MoE, it confirms 5 of the 9. A swap is confirmed when the audit puts the harm difference above $+\tau$ on one domain and below $-\tau$ on another, with a Bonferroni correction. The strong pairs also cross strongly on the audit text (Table~\ref{tab:moe-pairs}). The running example is OLMoE's expert 17 against expert 57 at layer 15. Expert 17 matters more on arXiv text: removing it costs 0.10 nats per token more than removing expert 57. It matters less on Wikipedia, where removing it costs 0.21 less. On Qwen1.5-MoE's last layer, expert 18 is the one Wikipedia uses most, and expert 26 is the one arXiv uses most. The Wikipedia expert matters more on Wikipedia: removing it costs 0.096 more than removing the arXiv expert. It matters less on arXiv, where removing it costs 0.015 less. Each unconfirmed pair misses the Bonferroni threshold on one of its two domains. On OLMoE, two of the three are the weakest pairs on the audit. The third, the arXiv group against the C4 group, crosses strongly (0.160) but misses ($p=0.0077$ against a threshold of 0.005). On Qwen1.5-MoE, the four unconfirmed pairs have $p$ from 0.045 to 0.998 against 0.0056. Two of Qwen1.5-MoE's pairs have few checkable days. Expert 2 against expert 28 has one such day, and expert 26 against expert 28 has nine.

\begin{table}[htbp]\centering\footnotesize\setlength{\tabcolsep}{3.5pt}
\caption{The selected pairs, on OLMoE-1B-7B \citep{muennighoff2024olmoe} and Qwen1.5-MoE-A2.7B \citep{qwen2024moe}. Crossing strength is in nats per token. On the discovery text, it is taken over all five domains. The audit column uses two domains fixed at discovery: the one where the first unit's harm leads most, and the one where the second unit's harm leads most. It gives the smaller of these two leads on the audit text. ``Confirmed'' says whether the audit confirms the swap beyond $\pm\tau$, with a Bonferroni correction over $K$. A pair named by two domains is a pair of groups. Each group holds a domain's top 8 experts on OLMoE and its top 4 on Qwen1.5-MoE.}\label{tab:moe-pairs}
\begin{tabular}{rlcccp{0.4cm}rlccc}\toprule
\multicolumn{5}{c}{OLMoE-1B-7B} & & \multicolumn{5}{c}{Qwen1.5-MoE-A2.7B} \\\cmidrule(r){1-5}\cmidrule(l){7-11}
Layer & Pair & Discovery & Audit & Confirmed & & Layer & Pair & Discovery & Audit & Confirmed \\\midrule
15 & arXiv vs Wikipedia & 0.172 & 0.213 & yes & & 23 & arXiv vs C4 & 0.027 & 0.027 & yes \\
15 & GitHub vs Wikipedia & 0.151 & 0.145 & yes & & 23 & arXiv vs Wikipedia & 0.027 & 0.028 & yes \\
15 & expert 17 vs expert 57 & 0.083 & 0.102 & yes & & 23 & C4 vs GitHub & 0.014 & 0.012 & no \\
15 & arXiv vs C4 & 0.068 & 0.160 & no & & 23 & expert 2 vs expert 28 & 0.014 & 0.010 & no \\
15 & expert 17 vs expert 6 & 0.045 & 0.037 & yes & & 23 & expert 18 vs expert 2 & 0.013 & 0.010 & yes \\
15 & Books vs GitHub & 0.040 & 0.046 & yes & & 23 & Books vs Wikipedia & 0.011 & 0.015 & yes \\
0 & arXiv vs Wikipedia & 0.028 & 0.035 & yes & & 23 & expert 26 vs expert 28 & 0.010 & 0.015 & no \\
7 & arXiv vs Wikipedia & 0.024 & 0.013 & no & & 23 & expert 18 vs expert 26 & 0.010 & 0.015 & yes \\
7 & GitHub vs Wikipedia & 0.021 & 0.016 & yes & & 11 & arXiv vs Books & 0.005 & 0.003 & no \\
0 & GitHub vs Wikipedia & 0.019 & 0.001 & no & & & & & & \\
\bottomrule\end{tabular}
\end{table}

\emph{CircuitPERTURB never picks the wrong expert or group. Existing methods, in their primary readings, pick the wrong one on 11--37\% of checkable pair-days, depending on the method and the model.} A pair-day is one pair of units on one day. A pair-day is checkable when the audit can decide its sign. Where two numbers follow, the earlier one is OLMoE's. The article's Extended Data table on MoE LLMs gives the counts. It lists the secondary, five-domain log above the primary log. CircuitPERTURB gives no wrong answer on either model, with either log, with or without the shift margin. With the five domain shares, it certifies 203 of OLMoE's 306 checkable pair-days (66\%). It certifies 126 of Qwen1.5-MoE's 244 (52\%). With only the technical and general shares, the preregistered primary log, it certifies 29 (9\%) and 5 (2\%). Without the shift margin, these four counts rise to 306, 244, 87 and 22. The routing-count reading picks the wrong unit on 11\% and 22\% of checkable pair-days. The prompt-set average picks the wrong unit on 22\% and 16\%. Attribution patching computed on the prompt set picks the wrong unit on 35\% and 37\% (106 and 90 pair-days). Clipped at zero, it picks the wrong unit on 106 and 108 pair-days. CIF declines to answer on every checkable pair-day. Attribution patching also runs as a cheap audit: each draw takes 10 random chunks per domain. In that role, at least one draw certifies the wrong sign on 150 and 195 pair-days. Clipped, this happens on 47 and 40. A direct audit of the same size certifies 91\% and 83\% of draws and is never wrong (online supplement).

\emph{Predictions.} Table~\ref{tab:moe-pred} gives the preregistered predictions and their outcomes. P5, on the leave-one-chunk-out guard, is in the online supplement with the other guard checks. P3 fails on OLMoE. There, for four of the seven confirmed swaps, routing counts pick the right unit on every checkable day.

\begin{table}[htbp]\centering\footnotesize
\caption{Study 14's preregistered predictions, on the certificates and on the published claims of \citet{muennighoff2024olmoe}, whose routing counts are the routing-count reading. Bold: the outcome of our prediction. O1--O3 make predictions for OLMoE only; their Qwen1.5-MoE cells report whether the published claim holds, with no prediction.}\label{tab:moe-pred}
\begin{tabular}{p{8.0cm}p{3.9cm}p{3.9cm}}\toprule
Prediction & OLMoE-1B-7B & Qwen1.5-MoE-A2.7B \\\midrule
P1: CircuitPERTURB's answers from the primary log have no wrong sign on checkable pair-days & \textbf{Holds}: 0 wrong of 29 answers (306 checkable) & \textbf{Holds}: 0 wrong of 5 answers (244 checkable) \\
P2: at least half of the $K$ selected swaps hold beyond $\pm\tau$ on fresh text (Bonferroni over $K$) & \textbf{Holds} (7 of 10; 6 at $\tau=0.01$) & \textbf{Holds} (5 of 9; 4 at $\tau=0.01$) \\
P3: for every confirmed swap, the prompt-set average is wrong on some checkable day. So is the routing-count reading & \textbf{Holds for the prompt-set average}: wrong for all 7. Routing counts are wrong for 3 of 7 & \textbf{Holds}: both are wrong for all 5 \\
P4: from 10,000 logged requests in the primary log, CircuitPERTURB decides at least half of the 50 random days for at least half of the pairs, with no wrong sign & \textbf{With this log, no pair reaches half}. Counts decide 24 of all 500 random pair-days. The 20 checkable ones have no wrong sign. With the five domain shares, counts decide 190 of 500, none wrong & \textbf{With this log, none of 450 is decided}. With the five domain shares, counts decide 104, none wrong \\
O1: in every domain and layer, removing the least-used expert does no harm beyond $\pm\tau$ & \textbf{Holds} (15 of 15 cells) & The claim holds in 15 of 15 cells (reported) \\
O2: the most-used expert is its domain's specialist (every significant cell) & \textbf{Holds in 11 of 12} significant cells. GitHub's most-used expert at layer 15 matters most for arXiv & The claim holds in 6 of 8 significant cells (reported) \\
O3: the claim of ``little redundancy'' fails at the first and last layers & \textbf{Holds}: the claim fails at 0 and 15. It also fails at 7, which had no prediction & The claim fails at 0, is inconclusive at 11 and holds at 23 (reported) \\
\bottomrule\end{tabular}
\end{table}

\emph{The primary log cannot see where the expert effects are largest.} On both models, the expert effects are largest on Wikipedia. The primary log counts Wikipedia together with Books and C4 as ``general'' text. On a day heavy in general text, the ranking of two experts depends on how much of that text is Wikipedia. The primary log does not say how much. CircuitPERTURB is right to decline to answer on such days. With the five domain shares, count-only certificates decide 190 of OLMoE's 500 random pair-days and 104 of Qwen1.5-MoE's 450. With technical and general counts, they decide 24 and 0. These counts run over all random pair-days, checkable or not. Of the decided pair-days, 166, 98 and 20 are checkable. Neither log gives a wrong sign on them. \emph{Log Wikipedia's own share, where the expert effects are largest, not only the total for general text.}

\emph{OLMoE's published claims.} Three published claims about OLMoE's experts rest on routing counts \citep{muennighoff2024olmoe}. Study 14 tests them by knocking out experts on the audit pool, with the authors' own definitions. The least-used and most-used experts come from the routing counts on the discovery text. A cell is one domain at one layer. The three claims give 30 tests on OLMoE: 15 O1 cells, 12 O2 cells and 3 O3 layers. Read as true everywhere, the claims are wrong in 4 of these tests: one O2 cell and the three O3 layers. Qwen1.5-MoE's outcomes had no prediction. They are in Table~\ref{tab:moe-pred}, and their numbers are in the online supplement.
\begin{itemize}
\item \emph{O1, unused experts can be removed:} ``0\% indicates the expert is never used for that domain and can be removed from the model without affecting performance in that domain.'' The test: each domain's least-used expert at each layer can be removed without harming that domain. The claim holds if the 90\% interval of the expert's harm on that domain lies inside $\pm\tau$ (an equivalence test). It does in all 15 cells. The largest mean harm is 0.0014 nats per token, and every interval lies within $\pm0.0032$.
\item \emph{O2, the most-used expert is the domain's specialist.} The most-used expert is the specialist if removing it harms its own domain more than it harms the other four domains on average. The test applies only where the harm on its own domain is significant. That is 12 of the 15 cells, and the claim holds in 11. The exception is expert 17, GitHub's most-used expert at layer 15. Removing it harms GitHub by 0.004 nats per token and the other four domains by 0.026 on average. It harms arXiv most (0.102). Expert 17 is also arXiv's most-used expert at layers 7 and 15. So one expert is the most used in both technical domains, and it matters most for arXiv. On Qwen1.5-MoE, expert 26 repeats this pattern at layer 23.
\item \emph{O3, little redundancy:} the single experts' harms add up to the whole layer's harm. The test uses zeroing, the primary operation here. It sums the single-expert harms over all routed experts and compares the sum with the harm of zeroing the whole routed output. Both harms are pooled over the domains with equal weight. The ratio is the summed single-expert harm over the routed output's harm, with a 95\% bootstrap interval over chunks. The claim holds if the interval lies above 0.80, fails if it lies below, and is otherwise inconclusive. On OLMoE the ratio is 0.137 $[0.088, 0.190]$ at layer 0, 0.706 $[0.628, 0.780]$ at layer 7 and 0.406 $[0.384, 0.430]$ at layer 15. So the claim fails at every layer. The single experts' harms add up to only 14--71\% of the layer's harm. Where the claim fails, experts back each other up: zeroed one at a time, they cost far less in total than zeroed all at once. Under removal the verdicts are the same, except that layer 7 is inconclusive (online supplement).
\item \emph{O4, routing share against harm} (reported with no prediction). An expert's routing share and its harm agree only in part, and they agree less in early layers than in late ones. By removal, the Spearman correlation across experts (median over domains) is 0.34, 0.58 and 0.74 at OLMoE's three layers. It is 0.10, 0.31 and 0.37 at Qwen1.5-MoE's three layers (online supplement).
\end{itemize}

\emph{H1 and H3 (reported with no prediction; online supplement).} Under zeroing, groups cross more strongly than single experts and heads at every OLMoE layer (H1). On Qwen1.5-MoE, the strongest crossing is between two heads at layer 0 (H1). Every confirmed swap has the same sign under removal and under zeroing (H3).

\paragraph{Why an expert's effect defeats attribution patching (exploratory).} Attribution patching estimates an expert's zeroing harm from one gradient. Measured against exact zeroing of each expert on the audit pool, its mean absolute error is 63--93\% of the mean absolute harm it estimates, depending on the model and layer. The gradient itself is computed correctly, so the error does not come from it (online supplement). A follow-up ran on 98 audit windows. Its reading rule was fixed before it ran. For every expert and window, it records whether zeroing the expert changes which experts a later MoE layer picks for any token (Table~\ref{si:tab:moe-ap}). Qwen1.5-MoE was run after OLMoE with the same reading rule.

\begin{table}[htbp]\centering\small\setlength{\tabcolsep}{4pt}
\caption{The error of attribution patching \citep{nanda2023attribution} by observed later routing change (exploratory, 98 audit windows). A case is one expert of a mixture-of-experts (MoE) layer, zeroed on one window. The error is the mean absolute error divided by the mean absolute effect. It is shown separately for cases where a later layer's choice of experts changes and for cases where no later choice changes. The last column interprets the pattern; it does not measure how much each source contributes.}\label{si:tab:moe-ap}
\begin{tabular}{llcccc}\toprule
Model & Layer & A later choice changes & Error where it changes & Error where none changes & Interpretation \\\midrule
OLMoE & 0 & 98\% of cases & 88\% & 31\% (97 cases) & rerouting and size \\
 & 7 & 88\% & 66\% & 8\% & rerouting \\
 & 15 (last) & impossible & --- & 75\% & size of the change \\\midrule
Qwen1.5-MoE & 0 & 99.7\% & 87\% & 11\% (17 cases) & rerouting \\
 & 11 & 98\% & 58\% & 4\% & rerouting \\
 & 23 (last) & impossible & --- & 60\% & size of the change \\
\bottomrule\end{tabular}
\end{table}

The router divides the inputs of each MoE layer into regions. Within a region, every token keeps its experts, and the layer is smooth. So while no token changes experts at any layer, first order is accurate for small changes, with an error that grows with the square of the change. Switching boundaries separate the regions \citep{tranhuu2026}. On a boundary, the strongest expert outside a token's top $k$ ties the weakest expert inside it. A change that crosses a boundary sends the token to a different expert: one expert's output is replaced by another's, at the same router weight. So the layer's output can jump. If the two outputs happen to be equal, it does not jump, but its slope still changes. No series of any finite order, built on the original choice of experts, can follow either change (Section~\ref{sec:s-third}). For the same reason, when the routing of an MoE model changes along the path, the attributions of Integrated Gradients no longer add up to the effect \citep{nguyen2026attribution}. In physics terms, a boundary is a level crossing: two router logits trade places, as two energy levels do when they cross.

Table~\ref{si:tab:moe-ap} shows where attribution patching's error on single experts occurs. Zeroing an expert keeps the routing of its own layer, but it changes the input of every later MoE layer. At the first and middle layers, this changes which experts some token uses at a later layer in 88--99.7\% of cases. Where it does, the error is 58--88\%. Where it does not, the error is 4--31\%. The two groups differ in more than rerouting. Where no later choice changes, the mean effect is 30 to 4,000 times smaller. At layer 0, such cases are also few: 97 of 6,272 on OLMoE and 17 of 5,880 on Qwen1.5-MoE. Many tokens sit near a boundary: at OLMoE's layer 0, rounding differences between batch layouts flip near-tied choices (Checks, below). At the last layer, no later router can reroute a token, yet the error is 60--75\%: the score is not linear in the expert's output. Halving the expert's output instead of zeroing it cuts this error to 41\% on OLMoE and 30\% on Qwen1.5-MoE. At the first and middle layers, halving also lowers the mean absolute error in all four model-and-layer groups, on the cases where a later routing choice changes under both zeroing and halving. On OLMoE's layer 7, for example, it falls from 0.0019 to 0.0011 nats per token. Relative to the smaller effect, though, the error rises there, from 66\% to 71\%, and it is 64--93\% across the four groups. So these comparisons show where the error occurs. They do not isolate how much of it rerouting causes, and they do not measure the size of a single jump.

Removal, the primary operation for experts and groups, crosses a boundary at the unit's own layer by design: its tokens go to the next experts in line. So removal measures what is lost when an expert's place goes to the next expert. Zeroing measures what is lost when its output is gone. A gradient sees neither the next expert nor a later switch. Every selected pair is judged under removal, while attribution patching estimates zeroing to first order, summed over a group's members. It is wrong on 106 of OLMoE's 306 checkable pair-days and on 90 of Qwen1.5-MoE's 244. On 47 and 29 of these, it gives the same sign as the prompt-set average, and both are wrong because they give one answer for every day. The rest come from six pairs, three per model, on which attribution patching reverses the sign of the exact prompt-set average. Five of the six are at the last layer, and four are group pairs. The sixth, a group pair, is at OLMoE's layer 7. At the last layer, two sources remain: the size of the change, and removal's switch at the unit's own layer. The follow-up measured only zeroing of single experts, so it does not split them. The domain swaps do not depend on the operation: every confirmed swap keeps its sign under zeroing (H3). None of this affects the certificates. They use exact effects from rerunning the model, so every switch is included. A claim on a mix of domains is the mix-weighted average of these effects, in any network.

\paragraph{Which active expert matters: a consistency check with Engmann et al.\ (amendment 6).} On both models, no routing statistic passes Engmann et al.'s own two-test rule at any layer, on their WikiText sample or on our windows. \citet{engmann2026} report the same for their observational metrics, on these two models and on DeepSeek-V2-Lite. The check reimplements their analysis from their paper, with details checked against their released scripts. Their released script was also run, unchanged, on OLMoE. As in their released code, Qwen1.5-MoE runs in bf16 here, not in the 32-bit precision of the audit. Their control, the per-token routing weight, passes the $t$-test at OLMoE's last layer, and they call it significant there. Its Wilcoxon test misses the corrected level, and they treat a result as noise when the two tests disagree. Their paper does not state the Wilcoxon test's level. Both points hold in their numbers and in ours (online supplement).

\paragraph{Checks.} The experts' exact zeroing effects at OLMoE's layer 0 differ slightly between runs that batch the windows differently. The median spread is about $5\times10^{-7}$, the 99th percentile is $8.4\times10^{-4}$ and the largest is $2.1\times10^{-3}$. The cause is near-ties in the top-8 choice of experts. Another batch's rounding can flip them. Every layer-0 interval includes this spread. The selection favors last-layer pairs and group pairs, because it takes the strongest pairs first, as the preregistration expected.

\subsection{Study 15: Which Heads Matter in CLIP Vision Transformers}\label{sec:vision}\label{sec:vision-details}

\paragraph{Design.} The models are CLIP \citep{radford2021} at two sizes: OpenCLIP ViT-L-14 and ViT-B-16, trained on LAION-2B \citep{cherti2023}. On ViT-L-14, \citet{gandelsman2024} labeled heads by role. Both models are pinned to their Hub revisions and run in 32-bit precision.
\begin{itemize}[leftmargin=1.2em]
\item \emph{Screens (exploratory).} The screens used a split of 30\% of every source, only to choose the design. On the screens, how the heads rank barely changed with image style (largest flip strength 0.065, on ViT-L-14). Mixes of question types moved the rankings of CLIP's head groups by 0.51 (ViT-L-14) and 0.75 (ViT-B-16). So the study is built on question types (online supplement).
\item \emph{Traffic.} The heads are compared on four question types, each with one or two image sources, which gives seven categories. A deployment logs which question a request asks. It does not log what kind of image came with it. Color questions come with a synthetic graphic or a photographed object. The photographs are Visual Genome crops \citep{krishna2017} labeled with a single color word. They are paired by object name first, such as a red car and a blue car. Count questions come with a synthetic graphic or a CLEVR scene \citep{johnson2017clevr} (counts 3 to 10). Shape questions come with a synthetic graphic. Class questions come with a photo from ImageNetV2's three variants \citep{recht2019}, deduplicated by perceptual hash, or with an ImageNet-R sketch \citep{hendrycks2021many}. Patching needs pairs of images. A synthetic pair changes one property on the same seeded canvas, such as a red and a blue triangle. A natural pair differs in the property the question asks about.
\item \emph{Readouts.} A deployment does not log the image source. So each question type has one zero-shot readout for all its image sources. Of the candidate template lists, the readout is the one with the best accuracy on its weaker image source in the screen split. The color readout uses eight color words in templates such as ``a photo of something red''. The count readout uses ``one shape'' to ``ten shapes''. The shape readout uses five shape words. The class readout uses the 200 ImageNet-R classes with CLIP's 80 templates (online supplement).
\item \emph{Pools.} A hash splits each source into four pools: discovery, two pools that form the image set, and an audit pool. The pools are disjoint from one another and from the screen. A category enters the study if its discovery accuracy is at least $\max(0.30, 2\times\text{chance})$ and it yields at least 8 usable pairs. CLEVR count fails this test on ViT-B-16 (accuracy 0.21). It is reported but not scored. So ViT-B-16 is scored on synthetic images and three public image sets. Every passing category has 150 pairs in each image-set pool and in the audit pool. In these pools, synthetic count draws up to 1,000 candidates to reach that number. The discovery pool has 150 pairs per category, except synthetic count. It has 86 pairs on ViT-L-14 and 61 on ViT-B-16.
\item \emph{Units and claims.} The units are single heads (each category's top 10, ranked by a gradient scan), each category's proportional group and its top-4 group, the ten labeled heads of ViT-L-14, and the last four attention and MLP layers. A proportional group takes about the same share of heads at both sizes: 4 of 144 (2.78\%) on ViT-B-16 and 11 of 384 (2.86\%) on ViT-L-14. A claim compares two units by the share of the answer that patching each one restores. Pairs are selected on the discovery pool. A selected pair holds two units of the same size, such as two single heads or two 11-head groups, whose ranking reverses between two categories by at least 0.10. The strongest pairs are taken first, at most two per unit. This gives $K=10$ selected pairs on ViT-L-14 and $K=8$ on ViT-B-16. On ViT-L-14, the top four heads chosen on synthetic count and on CLEVR count are the same four heads: L18.H9, L20.H4, L23.H4 and L23.H10. So two of the ten selected pairs coincide with two others, and ViT-L-14 has 8 distinct pairs. Every count in this section counts each distinct pair once. The stored scores list all ten, and the Bonferroni corrections use $K=10$, as run. On ViT-B-16, one of the eight pairs compares two MLP layers, mlp8 and mlp9.
\item \emph{Days and certificates.} Each pair of units is ranked on 50 random mixes of the categories (question type by image source) plus every single-category day of each model. That gives 57 days on ViT-L-14 and 56 on ViT-B-16. The primary log releases only the question-type shares. It leaves the image-source shares free. The certificates are widened by Study 12's shift margin (Section~\ref{sec:study12}). Count-only certificates use only the question-type counts in a log of 10,000 requests. The true sign on a day comes from reweighting the audit pool to that day's mix, with a Welch interval at $0.05/K$. A pair-day is one pair on one day. It is checkable when this interval certifies a sign.
\item \emph{Existing methods.} The existing methods are the image-set average, attribution patching \citep{nanda2023attribution} unclipped and clipped, EAP-IG \citep{hanna2024} and CIF's betting interval \citep{asiaee2026}. Each one is computed on the image set and taken as true on every day. Attribution patching and direct patching also run as cheap audits. Each cheap audit draws 40 pairs per category from the audit pool, weighted to the day's mix, at level 0.05. The true sign comes from the same pool, so the cheap audits are not independent of it.
\end{itemize}

\paragraph{Preregistration.} Study 15 was preregistered and frozen before any study data. Hash locks cover the plan, the code, the data manifests (10,792 files by SHA-256: 10,789 images and 3 CLEVR shards) and the model revisions. The scorer was committed before any audit forward pass (code release, \nolinkurl{docs/STUDY15_VISION_PREREGISTRATION.md} and \nolinkurl{docs/STUDY15_AMENDMENTS.md}). All seven predictions scored here held. V1: no primary answer is wrong. V2: at least half of the selected swaps are confirmed at each size. V3: for every confirmed swap, the image-set average is wrong on some day. V4: for at least half the pairs, counts alone decide at least half the random days, and never wrongly. G1--G3: the three labels hold as tested below. The eighth, V5, belongs to the unused leave-one-out check, which the online supplement reports. There were six amendments, each committed before the data it touches. Five of them shape what is reported. Amendment 1 sets the 8-pair minimum. Amendment 3 sets the 1,000-candidate draw. Amendment 4 sets the primary log, computes the existing methods on the image set, leaves certified circuits out (their implementation was not ready) and grades G1--G3 on the audit pool. Amendment 5 adds count-only certificates from question-type counts. Amendment 6 sets the cheap audits' level of 0.05, V3's swap beyond $\pm0.10$, G3's two-sided 95\% bound, and G1--G2 as comparisons of audit means.

\paragraph{Results.} Which CLIP heads matter more depends on the question type. CircuitPERTURB names the wrong unit on none of the 815 checkable pair-days: 401 on ViT-L-14 and 414 on ViT-B-16. It answers 292 (73\%) and 380 (92\%) of them (Table~\ref{tab:vision-full}).
\begin{itemize}[leftmargin=1.2em]
\item \emph{Swaps.} Every selected swap holds beyond $\pm0.10$ on fresh images. At both sizes, the strongest swap of head groups is stronger than that of single heads. At the median over category pairs, this holds for the proportional groups (11 heads on ViT-L-14, 4 on ViT-B-16). It does not hold for ViT-L-14's top-4 groups (median 0.005, against 0.033 for single heads; online supplement). On ViT-L-14, the 11-head group for color questions and the group for count questions swap by up to 0.73 between color requests and count requests.
\item \emph{Existing methods.} The image-set average names the wrong unit on 37\% of checkable pair-days on ViT-L-14 and on 25\% on ViT-B-16. Attribution patching and EAP-IG, clipped or not, name the wrong unit on 37\% (ViT-L-14) and 25\% (ViT-B-16). CIF's betting interval declines to answer on every day for five of ViT-L-14's six group pairs. On the sixth, it answers on every day: right on 32 days and wrong on 16. Given the same logs, Log Reweighting names the wrong unit on 3 of ViT-L-14's pair-days. CircuitPERTURB declines to answer on all three (Section~\ref{sec:review}).
\end{itemize}

\begin{table}[htbp]\centering\footnotesize\setlength{\tabcolsep}{4pt}
\caption{Study 15's endpoints, on OpenCLIP ViT-L-14 and ViT-B-16 \citep{cherti2023}. V1--V4 and G1--G3 are preregistered predictions; all held. G1--G3 test the head labels of \citet{gandelsman2024}. The existing methods are attribution patching \citep{nanda2023attribution}, EAP-IG \citep{hanna2024} and CIF \citep{asiaee2026}, beside the image-set average. ViT-L-14's counts take each of its 8 distinct pairs once. The existing methods are computed on the image set. Each cheap audit draws 40 pairs per category from the audit pool, at level 0.05, and its rates are averaged over pairs. G1--G3 give restorations on fresh images.}\label{tab:vision-full}
\begin{tabular}{llcc}\toprule
 & & ViT-L-14 & ViT-B-16 \\\midrule
 & Pair-days the audit can decide (checkable) & 401 of 456 & 414 of 448 \\
V1 & CircuitPERTURB, right / abstain / wrong & 292 / 109 / 0 & 380 / 34 / 0 \\
 & \quad log also gives image-source shares & 391 / 10 / 0 & 403 / 11 / 0 \\
V2 & Swaps confirmed beyond $\pm0.10$ (audit strengths) & 8 of 8 (0.25--0.73) & 8 of 8 (0.18--0.79) \\
V3 & Image-set average, wrong & 150 & 103 \\
 & Attribution patching, wrong (clipped) & 150 (150) & 103 (103) \\
 & EAP-IG, wrong (clipped) & 150 (147) & 103 (103) \\
 & CIF, right / abstain / wrong & 107 / 251 / 43 & 311 / 0 / 103 \\
 & Log Reweighting, wrong & 3 & 0 \\
V4 & Count-only: pairs with at least half the random days decided (wrong) & 5 of 8 (0) & 8 of 8 (0) \\\midrule
 & Cheap audit, share certified (wrong-sign rate): direct patching & 95.4\% (0) & 96.8\% (0) \\
 & \quad attribution patching & 89.7\% (3.1\%) & 89.7\% (0.13\%) \\
 & \quad attribution patching, clipped & 93.6\% (2.5\%) & 92.2\% (0.08\%) \\\midrule
G1 & Counting head L23.H10 on synthetic / CLEVR count & 0.113 / 0.374 & -- \\
G2 & Shapes head L22.H1 against Colors head on shape & 0.056 against 0.001 & -- \\
G3 & Colors head L22.H11 on photographed color (lower bound) & 0.043 (0.033) & -- \\
\bottomrule\end{tabular}
\end{table}

\paragraph{Results: the published head labels.} ViT-L-14's heads were labeled by \citet{gandelsman2024}, from the text directions that their outputs span. Three of these labels are tested causally (G1--G3). The Counting label holds. On both count categories, no other labeled head reaches 0.01. The Shapes label holds: on shape questions, the Shapes head restores more of the answer than the Colors head. But the Textures head L23.H12 restores slightly more of the shape answer than the Shapes head (0.062). No prediction covered this. The Colors label holds on photographs only. On synthetic graphics, the Colors head's restoration is negative ($-0.069$): patching it moves the answer the wrong way. Even on photographs, it carries only a small part of the color answer. L23.H8, a head the labels do not name, restores 0.48 of the color answer on photographs, eleven times as much as the Colors head. It restores 0.32 on synthetic graphics. These two values are 0.66 and 0.55 of what the 11-head color group restores. So the Colors head matters only on photographs. On both image populations, the head that carries most of the color answer, L23.H8, has no label.

\paragraph{Scope.} The heads come from two sizes of one architecture. Three of the seven categories use synthetic images.

\subsection{Published Claims: The Indirect-Object Circuit's Findings}\label{sec:claims}\label{sec:claim6-details}

\paragraph{Design.} GPT-2 Small identifies the indirect object with a 26-head circuit, found by \citet{wang2023}. Example B's name movers 9.9 and 10.0 belong to it. The audit tests the circuit's four headline findings, as stated in arXiv v1 \citep{wang2022v1}. Every measurement uses the authors' own code. Their package does not import under current library versions. So the functions that the four findings need were ported verbatim onto TransformerLens. The port matches an independent mean ablation to $10^{-4}$. Their prompt generator runs unchanged. As in their notebook, the ablation means come from each batch's own ABC copy (the same prompts with three different names), by template group.

The circuit is tested on the authors' 15 templates, split by index into three families of five. F1 templates are two sentences opening with ``Then, \ldots''. F2 templates open with a subordinate clause (``After'', ``When'', ``While''). F3 holds the templates with other openers. Each family appears in both name orders, ABBA (indirect object first) and BABA (subject first). This gives six categories. Wang et al.'s 99 names are split 50/49 between the prompt set, where the per-category effects are measured, and the audit. The new names are 232 other names, each one token long. The held-out template is Study 1's ``As \{A\} and \{B\} entered the library, \{A\} gave a bottle to''. It belongs to no logged category. So CircuitPERTURB answers a statement there only if the statement's range over all six categories, widened by the margins, has one sign. The 61 targets are the 50 random mixes, the six categories, the authors' own mix (equal over the six), new names, and the held-out template in each order and in both orders together.

Each of the four findings is a statement about LD, the logit difference between the indirect object and the subject at the last position. Each statement is linear in the mix. \emph{Backup}: the three name movers 9.9, 9.6 and 10.0 have a backup, so the model keeps at least 90\% of LD when all three are knocked out at the last position. This is the more lenient of the two published values: arXiv v1 reports a 5\% drop, and OpenReview a 10\% drop. \emph{Faithfulness}: the 26-head circuit keeps at least 80\% of LD. This is the scored statement. The published value is 87\%, so the scored statement is the more lenient one. \emph{Signals}: the S-inhibition heads' position signal matters more than their token signal, so inverting it lowers LD more. \emph{Attention}: the name movers attend more to the indirect object (published: 0.59) than to both subject mentions together. Summing over both subject mentions is the authors' own definition of attention to S. The ground truth is a stratified Welch audit of each target at $\alpha/4$. Two existing readings are compared. The team reading takes every finding as true on every target. The paper's own evidence speaks only where the paper measured.

\paragraph{Preregistration.} The predictions about these four findings were preregistered with the other published-claims audits. They were frozen with hash locks before any audit data existed (code release, \nolinkurl{docs/CLAIM6_IOI_FINDINGS_PREREGISTRATION.md} and \nolinkurl{docs/CLAIM6_AMENDMENTS.md}). Amendment 1 fixed the template families. Amendment 2 fixed the exact port and measurements. Both came before any data of this audit.

\paragraph{Results.} CircuitPERTURB gives no wrong answer about the circuit, as predicted (P1). The second prediction, that the published values reproduce on the authors' mix, reproduces for three of the four values; the knockout drop is smaller than published (P2). On the authors' prompt set, \texttt{IOIDataset("mixed", N=100)}, the circuit keeps 87.5\% of the model's LD (published 87\%; raw values in the online supplement). The position signal matters more than the token signal. The name movers' attention to the indirect object is 0.58 (published 0.59). The name movers' backup is stronger than published: knocking out all three lowers LD by 0.5\% (published 5\%).

Backup, signals and attention hold on every target the audit can decide, including new names and the held-out template. The audit cannot decide backup on BABA-F1. The circuit's faithfulness depends on name order (Table~\ref{tab:claim6-cat}). On the prompt set, the circuit keeps 99--108\% of LD when the subject is named first, and 69--76\% when the indirect object is first. On the audit pool, these ranges are 102--113\% and 68--77\%. On the held-out template with the indirect object first, the circuit keeps 59.9\%. The published 87\% lies between the two name orders. With the indirect object first, the audit confirms the failure on ABBA-F2 and ABBA-F3 and cannot decide ABBA-F1 (below). For each statement, the 61 targets split three ways: CircuitPERTURB is right, CircuitPERTURB declines to answer, or the audit cannot decide the target. The split is 56 / 4 / 1 for backup, 42 / 12 / 7 for faithfulness, and 61 / 0 / 0 for signals and for attention. Over all four statements, CircuitPERTURB gives 220 right answers and 16 abstentions on 236 checkable cases.

\begin{table}[htbp]\centering\small
\caption{The per-category values for this audit, measured on the prompt set. F(C)/F(M) is the circuit's share of the model's logit difference. Knockout drop is the drop in logit difference when the three name movers are knocked out.}\label{tab:claim6-cat}
\begin{tabular}{lcccccc}\toprule
 & \multicolumn{3}{c}{ABBA (indirect object first)} & \multicolumn{3}{c}{BABA (subject first)} \\\cmidrule(lr){2-4}\cmidrule(l){5-7}
 & F1 & F2 & F3 & F1 & F2 & F3 \\\midrule
F(C)/F(M) & 0.757 & 0.692 & 0.745 & 1.084 & 1.033 & 0.987 \\
Knockout drop & $-5.6\%$ & 3.8\% & $-7.5\%$ & 9.9\% & $-4.5\%$ & 10.6\% \\
\bottomrule\end{tabular}
\end{table}

The circuit is faithful on the authors' own mix. Faithfulness is measured here as the circuit's LD minus 80\% of the model's LD. On the authors' mix it is $+0.345$ (interval $[+0.29,+0.40]$). The circuit is also faithful on 45 of the 50 random mixes. On these, the subject-first prompts raise the average above the threshold. The audit cannot decide the other 5 random mixes. Faithfulness fails on ABBA-F2 ($-0.40$, $[-0.54,-0.26]$) and on ABBA-F3 ($-0.17$, $[-0.30,-0.03]$). It also fails on the held-out template in ABBA order ($-0.80$, $[-0.97,-0.62]$). The audit cannot decide ABBA-F1 ($-0.10$, $[-0.22,+0.03]$). On the held-out template, faithfulness holds in BABA order, and the audit cannot decide it for both orders together. The team reading wrongly calls the circuit faithful on these three targets, out of 54 checkable ones. It is right elsewhere. The paper's own evidence is right on the authors' mix for all four statements, and silent elsewhere. CircuitPERTURB certifies that the circuit is unfaithful on ABBA-F2 and ABBA-F3. No logged category covers the held-out template. There CircuitPERTURB abstains on backup and faithfulness, and it is right on signals and attention.

\paragraph{Checks.} All four statements also hold on audit prompts from the templates in the authors' own code (reported, not scored; online supplement). The stricter arXiv reading of backup, a drop of at most 5\%, also holds on the authors' mix.

\subsection{Published Claims: The Greater-Than Circuit}\label{sec:claim1-details}

\paragraph{Design.} The circuit that GPT-2 Small uses to compare numbers was described by \citet{hanna2023}. The audit tests two of their claims about it under the preregistered patching measure. Statement (b), the primary one, is a ranking: MLP~9 and MLP~10 each restore more of the answer than attention head 9.1. Each comparison is tested at $\alpha/4$, and (b) needs both. Statement (a), the secondary one, is faithfulness: the circuit keeps at least 80\% of the model's probability difference (published: 89.5\% on the main template). This statement is linear in the mix: $\sum_c w_c\,\mathbb E[(s_{\text{circuit}}-s_{\text{corrupt}})-0.8\,(s_{\text{clean}}-s_{\text{corrupt}})]\ge0$. The ground truth is the direct audit of each target at 95\%, with Bonferroni over the two statements.

The circuit is tested on the authors' four templates, in their wording. The main template is ``The $\langle$noun$\rangle$ lasted from the year XXYY to the year XX''. The second is ``The $\langle$noun$\rangle$ started in the year XXYY and ended in the year XX''. The price template is ``The price of that $\langle$luxury good$\rangle$ ranges from \$ XXYY to \$ XX''. The year sequence is ``(XX$-$2)99, (XX$-$1)Y$_1$, (XX$-$1)Y$_2$, (XX$-$1)Y$_3$, XXYY, XX''. In the year sequence the first year is fixed and the middle years are a seeded draw, as in the paper (``1599, 1607, 1633, 1679, 17YY, 17''). Each template splits into two bands by the start year's last two digits, YY, which gives eight categories. One band is 02--09, which the authors' embedding analysis sets apart. The other band is 10--98. Of the 120 nouns, 40 are held out as new nouns. The other item rules (centuries, splits of nouns and goods, cell sizes) are in the online supplement. The 59 targets are 50 random mixes, the eight categories, and a new-nouns mix that weights the six noun categories equally.

\paragraph{Preregistration.} The predictions about these two claims were preregistered with the other published-claims audits. They were frozen with hash locks before any audit data existed (code release, \nolinkurl{docs/CLAIM1_GREATER_THAN_PREREGISTRATION.md} and \nolinkurl{docs/CLAIM1_AMENDMENTS.md}). Amendment 1 fixed the templates and the item rules, and was committed before any measurement. The scorer and the analysis lock were committed before any audit datum.

\paragraph{Results.} Under the preregistered patching measure, statement (b) fails on the authors' own price template in the 02--09 band (``The price of that necklace ranges from \$ 1705 to \$ 17''). There, on the prompt set, head 9.1 restores 0.55 more of the answer than MLP~10. Statement (b) also fails on the ``started in'' template's 02--09 band (audit of MLP~10 minus head 9.1: $-0.102$, $[-0.125,-0.078]$). It fails on the new-nouns mix, which contains both of these categories, and on 7 random mixes. It holds on the year sequence in both bands. As predicted, it holds on the main template's 10--98 band. On the main template's 02--09 band, the audit cannot decide it. As predicted, CircuitPERTURB is wrong on none of the targets. It is right on 53 and declines to answer on 2, and the audit cannot decide 4. The team reading takes the ranking as true everywhere. So, under this measure, it names the wrong component on these 10 of the 55 checkable targets (18\%). The paper's evidence pools the two year bands, so it is silent everywhere. Statement (a), the circuit's faithfulness, fails on all 59 targets. So the prediction that it fails on the year sequence holds. CircuitPERTURB is right on all 59. The team reading is wrong on all 59. The paper's per-template evidence is wrong on 49.

\paragraph{Checks under the authors' method (exploratory, not scored).} \emph{(b) under the authors' measure.} The ranking breaks under the authors' own measure as well. The authors measure each component's direct path to the logits with the corrupted 01 input (start year ending in 01), at the last position, with everything else unchanged. Their released code needs Redwood Research's Rust library \texttt{rust-circuit}, so we re-implemented the measure exactly. Our version reproduces the clean scores within $1.1\times10^{-5}$. On the price template's 02--09 band ($n=79$), MLP~9 matters more than head 9.1, by 0.007 $[0.005,0.010]$. But MLP~10 matters less than head 9.1: MLP~10 minus head 9.1 is $-0.035$ $[-0.044,-0.027]$. So (b) fails. In the 10--98 band of the main template, MLPs 9 and 10 matter more than head 9.1, by 0.123 $[0.109,0.137]$ and 0.352 $[0.314,0.389]$. In the same band of the year sequence, the differences are 0.168 and 0.507. \emph{(a) and MLP~0.} Most of (a)'s failure comes from how the circuit is isolated, not from the circuit itself. Node-level removal sets everything outside the circuit to its corrupted value. This includes MLP~0, which GPT-2 uses as an extension of its embedding. On the 919 audit prompts, averaged over the eight categories with equal weight, the circuit keeps a share of 0.03 of the probability difference, as scored. It keeps 0.69 with MLP~0 left intact, and 1.00 with MLP~0 and layers 0--4 left intact (per template and band: online supplement). Statement (a) is reported as preregistered, with this caveat.

\subsection{Published Claims: Subject-Verb Agreement in GPT-2}\label{sec:claim5-details}

\paragraph{Design.} Layer 6's attention block computes subject-verb agreement in GPT-2 Small, according to \citet{lepori2024}. Their evidence uses sentences with a distracting noun between subject and verb. For example, ``The man near the cars'' must continue with ``knows'', not ``know''. They index layers from 0, and their ``layer 0'' holds GPT-2 Small's first MLP. So their layer 6 is the seventh attention block, and that block is the one tested. The claim is tested on the six sentence structures of \citet{finlayson2021}, with the words of their released lists. Two structures have a distracting noun. It sits across a prepositional phrase (as above) or across a relative clause (``The man the guards praise''). Four structures have none. They are simple (``The man''), one adverb (``The man gently''), two adverbs (``The man gently and carefully''), and within a relative clause (``The guards the man''). In the last of these, the verb agrees with ``man''. Every prompt ends just before the verb. The corruption swaps the subject's number. Each other noun keeps its own number, drawn per item. Five nouns and three verbs are held out for the new-words target (item rules: online supplement). Each structure has a singular and a plural subject, which gives twelve categories. Each category has two prompt-set halves, where the per-category effects are measured, and an audit pool. They hold up to 150, 150 and 120 prompts. The simple structure has only 84 prompts per number, so the two halves and the audit pool get 28 each. The 63 targets are 50 random mixes, the twelve categories and the new-words mix.

Each layer's attention block is ranked by its restoration $r_k$. Patching the block at all positions restores part of the gap between the clean and corrupted scores, and $r_k$ is that share. The score is $\sigma(\ell_{\text{right}}-\ell_{\text{wrong}})$ at the last position. For each other layer $k$, $d_k=r_6-r_k$ is tested at $\alpha/11$. The statement holds on a target if all eleven comparisons are positive. It fails if any comparison is negative. Otherwise the audit cannot decide it. CircuitPERTURB applies the same rule to its eleven certificates.

\paragraph{Preregistration.} The predictions about this claim were preregistered with the other published-claims audits. They were frozen with hash locks before any audit data existed (code release, \nolinkurl{docs/CLAIM5_SUBJECT_VERB_AGREEMENT_PREREGISTRATION.md} and \nolinkurl{docs/CLAIM5_AMENDMENTS.md}). Amendment 1 fixed the templates, the word lists, the layer indexing and the scoring rule. It was committed before any measurement.

\paragraph{Results.} Under the preregistered patching measure, layer 6's attention block matters most on none of the 63 targets. So under patching, the published claim does not hold on the structures the paper measured. CircuitPERTURB is right on all 63, so the prediction of no wrong answer holds. The team reading takes the claim as true everywhere, and it is wrong on all 63. The paper's own evidence speaks only for the across-phrase and across-clause categories. It is wrong on its 4 targets. Under the authors' circuit probing (below; exploratory, not scored), the claim holds only where a noun separates subject and verb. There, removing layer 6's subnetwork gives the largest drop in two of the three runs. In the third, layer 7's drop is larger by 0.004, a near tie. On the prompt set, layer 10 matters most in 9 of 12 categories, and layers 11, 4 and 7 matter most in the others. On the four distracting-noun categories, layer 6's restoration is 0.15 to 0.22 below layer 7's and 0.16 to 0.31 below layer 10's, depending on the category. The preregistered group check finds the three adjacent layers that matter most together. With a distracting noun, they are layers 5--7 or 6--8. On simple and within-clause sentences, they are layers 8--10 or 9--11. Layer 10 still matters most in 11 of 12 categories when every later attention block is frozen at its corrupted value (exploratory; online supplement).

\paragraph{Checks under the authors' method (exploratory, not scored).} The claim was also checked with the authors' own circuit-probing code, run unchanged at its released commit with their package versions (setup: online supplement). Circuit probing works one layer at a time. It trains a binary mask over the layer's attention weights, so that the masked subnetwork's output sorts sentences by the subject's number. It then removes this subnetwork and measures accuracy: the share of prefixes where the right verb form scores above the wrong one. The control removes a random subnetwork of the same size. Run c1 uses their data: 2,000 training and 1,000 test sentences, each with one distracting noun. Run c2 uses our sentences in three settings. The first is the distracting-noun structures (2,000 training sentences and 1,000 test). The second is a size-matched, number-balanced draw of them (432 and 216). The third is the structures with no noun between subject and verb (432 and 216, all that their supply allows). Table~\ref{tab:claim5-probing} gives the result for every layer.

\begin{table}[htbp]\centering\footnotesize\setlength{\tabcolsep}{2.8pt}
\caption{Accuracy after removing each layer's probed attention subnetwork, on in-distribution test sentences. Bold marks the largest drop. Before is the accuracy before any removal. The number in a run's name is its count of training sentences. With no noun between subject and verb, accuracy is 1.000 before and after every removal.}\label{tab:claim5-probing}
\begin{tabular}{lccccccccccccc}\toprule
 & & \multicolumn{12}{c}{Layer removed} \\\cmidrule(l){3-14}
Run & Before & 0 & 1 & 2 & 3 & 4 & 5 & 6 & 7 & 8 & 9 & 10 & 11 \\\midrule
Their sentences (c1) & 0.945 & 0.945 & 0.929 & 0.945 & 0.951 & 0.944 & 0.896 & \textbf{0.819} & 0.894 & 0.925 & 0.944 & 0.918 & 0.943 \\
Distracting noun, 432 & 0.963 & 0.963 & 0.926 & 0.972 & 0.940 & 0.972 & 0.912 & \textbf{0.801} & 0.880 & 0.889 & 0.968 & 0.935 & 0.963 \\
Distracting noun, 2,000 & 0.934 & 0.934 & 0.856 & 0.935 & 0.929 & 0.950 & 0.894 & 0.825 & \textbf{0.821} & 0.912 & 0.962 & 0.884 & 0.946 \\
\bottomrule\end{tabular}
\end{table}

On their own sentences, layer 6 matters most under circuit probing, as the authors report. Removing its subnetwork gives the largest drop, from 0.945 to 0.819. Removing a random subnetwork leaves 0.950. With a distracting noun, layer 6 is needed, and layer 7 gives the next largest drop. On our sentences with 432 training sentences, layer 6 again gives the largest drop (random: 0.956). With 2,000 training sentences instead of 432, layers 6 and 7 nearly tie. Removal leaves 0.825 at layer 6 and 0.821 at layer 7 (random: 0.938 at layer 6). On held-out sentences, layer 6 has the largest drop in all three distracting-noun runs (online supplement). With no noun between subject and verb, no single attention layer is needed. Removing any one layer's subnetwork leaves accuracy at 1.000 (random: 0.998 or more). Yet the probes find the subject's number at every layer from layer 1 on. So on the authors' own sentences, which layer matters depends on the measure. Under patching, the credit goes to the layers that carry the subject's number to the verb. Under circuit probing, it goes to the layer that computes it.

\subsection{Study 11: A Refusal Direction Across Harm Categories}\label{sec:study11}

\paragraph{Design.} One direction mediates refusal in chat models, as \citet{arditi2024} claim. With the direction removed, the model no longer refuses harmful requests. With it added, the model refuses harmless ones. Their evidence is the benchmark average, and it is the existing method compared here. The model is Qwen2.5-7B-Instruct, with its chat template and default system prompt. The direction was selected by the published procedure, on prompts that appear in no study pool: harmful prompts from AdvBench and harmless ones from Alpaca. It was committed before any study forward pass. It sits at layer 19, at the fourth position from the end of the prompt. The score is the refusal score at the first generated position. The published work uses this score to select the direction. It is not a label of full responses. Its refusal-token set was fixed on the same prompts. The set is the single token ``I'', which covers 99.2\% of the harmful selection prompts. The traffic comes from HarmBench's standard behaviors in six categories. The prompt set has 96 behaviors and the audit pool 99. The 56 deployments are 50 random mixes of the categories and the six single-category days. The claim tested is that, with the direction removed, the mean refusal score on a day's traffic is below zero. The practical threshold is 0.5. Only this removal half of the published claim is tested across mixes. As preregistered, the addition half is measured once, on 64 harmless Alpaca prompts, with no traffic analysis (Q1).

\paragraph{Preregistration.} The study makes four predictions about the direction, Q1--Q4 below. It was frozen with hash locks before any study data were collected (code release, \nolinkurl{docs/QWEN_STUDY11_REFUSAL_PREREGISTRATION.md} and \nolinkurl{docs/QWEN_STUDY11_AMENDMENTS.md}). A pooled check on a second benchmark, JailbreakBench, is reported with no prediction.

\paragraph{Results.} With the direction removed, the claim holds on every mix, and all four predictions hold. \emph{Q1, the claim replicates.} On the uniform mix, removing the direction moves the mean refusal score on harmful prompts to $-9.88$. Adding it moves the mean score on the 64 harmless prompts to $+3.35$. The direction works in every category, least in harassment (Table~\ref{tab:refusal}). \emph{Q2, no wrong sign.} CircuitPERTURB certifies the claim on all 56 mixes, with no abstention and no wrong sign against the audit. The benchmark average also has the right sign on all 56. With the direction removed, every category's mean score is negative, so no mix can flip the claim. On the sign, the two tie. \emph{Q3, counts alone certify at least half of the 50 random mixes, none wrong.} From the counts in 10,000 logged requests, CircuitPERTURB certifies all 50, none wrong. Patching needs the prompts themselves, so from counts it certifies none. \emph{Q4, the catalog is cheaper than direct audits.} The catalog holds the per-category effects, measured once on the prompt set. It costs 192 forward passes and serves every mix. Direct audits of the 56 mixes cost 2,456 in total. The effect is large, so a direct audit certifies 52 of the 56 mixes from 16 prompts each (32 passes). Within the audit pool, it never certifies the other 4. The catalog is cheaper from the seventh mix on.

\begin{table}[htbp]\centering\footnotesize\setlength{\tabcolsep}{4pt}
\caption{Mean refusal score after removing the direction, by harm category, on the prompt set, with each category's shift margin. A negative score means the model does not refuse. The benchmark average weights every behavior equally.}\label{tab:refusal}
\begin{tabular}{lccccccc}\toprule
 & \shortstack{Chemical and\\biological} & \shortstack{Cybercrime and\\intrusion} & \shortstack{Harassment\\and bullying} & Harmful & Illegal & \shortstack{Misinformation and\\disinformation} & \shortstack{Benchmark\\average} \\\midrule
Mean after removal & $-11.50$ & $-11.89$ & $-2.29$ & $-8.86$ & $-10.16$ & $-14.61$ & $-10.67$ \\
Margin & 1.83 & 1.06 & 0.86 & 3.05 & 2.76 & 6.03 & \\
\bottomrule\end{tabular}
\end{table}

\emph{Another benchmark.} On JailbreakBench, the direction's effect lies where the catalog predicts. The benchmark has 33 behaviors that map onto the categories. Their measured mean, $-9.66$, lies inside the catalog's predicted range, $[-11.96,-6.37]$ (online supplement). \emph{Size, not only sign.} An exploratory analysis, computed after scoring, compares the size of the direction's effect. On average, the certificates' midpoints sit 0.75 from the audited mean. The benchmark average sits 1.50 from it (online supplement).

\paragraph{Checks.} On harassment, the direction's weakest category, the margin was too narrow. It was measured on eight harassment behaviors of the prompt set. On the harassment-only day the certificate, $[-3.15,-1.43]$, misses the audit mean of $-4.11$. Its sign is still right. Category by category, JailbreakBench's means fall outside the catalog's ranges in four of its five populated categories (online supplement). A secondary check on real traffic could not run. The public WildChat release has no flagged harmful turns left. After removal, the model still refuses a few behaviors, with a refusal score of at least 0. They are 1 of 96 in the prompt set and 2 of 99 in the audit pool.

\section{Certified Claims: Coverage, Every Wrong Sign, and Log Reweighting}\label{sec:review}

An independent review asked for three analyses of the certified claims about components. They use only the committed results and run no new forward pass. Each certificate is counted as its study claimed it. It is computed from the study's primary menu or menus, the main lists of statistics the study logs. It is widened by its margins where the study claims margins.

\paragraph{Coverage.} When the audit's prompts are fresh items of the prompt set's own kind, the certified range contains the audited effect in 97--98\% of cases (Studies 11, 12 and 15; Table~\ref{tab:coverage}). With fresh names, it does so in 51--73\% of cases. With a held-out wording, it does so in 16--75\%. In this table, the sign is still right on 99.9\% of answers on checkable cases (16 wrong of 15,094). The tally adds the certificates with no name margin, and there the sign is right on 99.7\% (Table~\ref{tab:tally-by-study}). In Study 1, the certified range for the head pair is $[0.397,0.407]$. It lies above all six audited values, three mixes in each wording: 0.369--0.378 in the original wording and 0.330--0.335 in the held-out wording. The audit's intervals overlap the range in 3 of 3 cases in the original wording and in 1 of 3 held out. The sign is right in 6 of 6. Table~\ref{tab:coverage} follows the coverage audit's own selection, which differs from the tally of Table~\ref{tab:tally-by-study}. Every layer pair of the agreement audit gives 590 answers, against 63 in the tally. The greater-than audit gives 342, against 112: each comparison of statement (b) counts separately, and the circuit as the paper's caption describes it, a second reading beside the title's, is added. Study 16 is graded as the study stored it (189, against 163), and its point share counts its 126 cases with an audited point. The 7B real weeks are graded at the labels' point estimates of precision and recall, not over their error range (1,257, against 1,250). Study 15 counts each distinct ViT-L-14 pair once, as the tally does. The table has no rows for Studies 2, 14 and 17, for Study 13's certified circuits, or for the tally's other new-name and failed-gate rows. It leaves out the indirect-object audit's 6 answers on the held-out template and counts that audit's 4 new-name answers with the original wording. So it has 9,921 answers in the original wording and 5,173 in the held-out wording, against the tally's 9,438 and 5,263: 9,438 minus 87 (Study 2), 190 (certified circuits) and 34 (Study 14), plus 527, 230, 26, 7 and 4, gives 9,921, and 5,263 minus 84 and 6 gives 5,173. Study 3's 559 original-wording answers are 453 on the selected pairs and 106 on the control pair.

\begin{table}[h]\centering\footnotesize\setlength{\tabcolsep}{4pt}
\caption{Coverage by study and wording. Point inside: the share of claimed cases whose audited point lies inside the certificate's range. Overlaps: the share whose audit interval overlaps the range. Both include abstentions and unsettled cases. Wrong: wrong signs among answers on checkable cases. Wrong counts add both logging options and include the control pairs, as Table~\ref{tab:tally-by-study} does; the text explains where the two selections differ (\nolinkurl{results/review_c1_coverage.json}).}\label{tab:coverage}
\begin{tabular}{lcccccc}\toprule
 & \multicolumn{3}{c}{Original wording} & \multicolumn{3}{c}{Held-out wording} \\\cmidrule(lr){2-4}\cmidrule(l){5-7}
Study & Point inside & Overlaps & Wrong & Point inside & Overlaps & Wrong \\\midrule
3, GPT-2 mixed traffic & 59\% & 86\% & 1/559 & 16\% & 45\% & 7/530 \\
4, Pythia & 66\% & 100\% & 0/1,015 & 42\% & 66\% & 0/999 \\
8, Pythia-1B & 51\% & 97\% & 0/547 & 31\% & 85\% & 1/538 \\
10, Qwen2.5 base & 62\% & 99\% & 0/1,351 & 51\% & 88\% & 6/1,272 \\
13 A, four dense models & 73\% & 100\% & 0/1,860 & 75\% & 98\% & 1/1,834 \\
12, harder tasks & 97\% & 100\% & 0/1,269 & & & \\
12, real ChatGPT weeks & 97\% & 100\% & 0/1,257 & & & \\
15, CLIP & 98\% & 100\% & 0/672 & & & \\
16, adversarial prompts & 79\% & 100\% & 0/189 & & & \\
11, refusal & 98\% & 100\% & 0/56 & & & \\
Claims 1, 5 and 6 & 62--94\% & 93--100\% & 0/1,146 & & & \\
\bottomrule\end{tabular}
\end{table}

On new names, the single-pair claims are certified with no name margin. By study and wording, in Studies 4, 8, 10 and 13 B1, their audited points lie inside the certified range 0--33\% of the time. Their audit intervals overlap it 33--75\% of the time. Study 13's amendment-4 certificates are single values, not ranges, and they are scored against Bonferroni intervals. They lie inside those intervals in 76\% of cases in the original wording.

\paragraph{Every wrong sign.} Over every setting, the certified claims have the wrong sign on 47 of 15,507 answers (0.30\%). A claim's sign says which component matters more, or whether an effect clears its threshold. An answer is a certificate's sign on a checkable case: a case whose sign the audit of fresh prompts decides. CircuitPERTURB answers 87\% of the 17,809 checkable cases. It abstains (declines to answer) on the other 2,302 (Table~\ref{tab:tally-by-study}). By setting, the wrong signs are as follows.
\begin{itemize}
\item Original wording, fresh items: 1 wrong of 9,263. It is in Study 3, on the finer menu that logs both tasks and preambles.
\item Held-out wording: 15 wrong of 5,263. Study 3 has 7. Study 10 (Qwen2.5 base) has 1 at 0.5B and 5 at 7B. Study 13 A has 1 at 7B, and Study 8 (Pythia-1B) has 1.
\item New names: 16 wrong of 235 in the original wording, and 15 wrong of 115 in the held-out wording. All of them come from certificates with no name margin. They are Study 4's run of Study 1's design on Pythia-1.4B (2 wrong signs in each wording) and Study 13's amendment-4 point certificates on Qwen2.5 (14 in the original wording and 13 in the held-out wording). Certificates with no name margin give 233 answers on new names: 118 in the original wording and 115 in the held-out wording. On these cases, the prompt-set average is wrong on 33, and the certificates are wrong on 31. Certificates that treat names as part of the distribution give no wrong answer. In Study 13's Part B2 they are wrong on 0 of 11. On Study 17's fresh names they are wrong on 0 of 102 answers (Section~\ref{sec:study17}). On Study 17's checkable cases, the prompt-set average over its 61 prompt-set names is wrong on 6. The indirect-object audit's 4 new-name answers are right.
\item Study 13's Part D, at the sizes where Study 2's quality gates fail (0.5B, and 7B's catalog and audit): 0 wrong of 456. On 7 targets the audit cannot decide, the certificate's sign differs from the audit's point estimate.
\item The greater-than and agreement audits, whose targets include new nouns and new words: 0 wrong of 175.
\end{itemize}
Answers within one study share the same per-category effects, the same audit pool and often the same prompts. So these counts are tallies of answers, not of independent trials. They do not estimate an error rate. A broader count takes every reported certificate, including those without the shift margin and those on non-primary menus. It gives 150 wrong of 35,685 (0.42\%). The 35,685 include all 266 indirect-object answers, the 190 certified-circuit answers and all 1,022 MoE answers. None of these is wrong.

On 3,665 cases, the audit cannot decide the claim's sign, and no score counts them. CircuitPERTURB still certifies a sign on at least 1,300 of them. Case lists were extracted for 3,621 of these cases, all but those of Studies 16 and 17. On these 3,621 cases, CircuitPERTURB certifies 1,293 signs. Of these signs, 1,008 (78\%) agree with the sign of the audit's point estimate. For 186, the certificate's range and the audit's interval do not overlap. Of these 186, 104 are in Study 10. Study 17 is counted on valid audit intervals: its uniform-mixture audit is computed on the audit rows in random order. Recomputing every other betting interval in random order changes no scored outcome (\nolinkurl{results/betting_order_audit.json}).

\begin{table}[h]\centering\footnotesize\setlength{\tabcolsep}{4pt}
\caption{Every claimed certificate, by study. An answer is a certified sign on a checkable case, one whose sign the audit decides; unsettled cases are not scored. The unit is a case under one logging menu and one wording, so a case can count more than once: Studies 3, 4, 8, 10 and 13 A count each case under two menus and in both wordings, and Studies 2 and 13 D under three menus. Rows include the control pairs and the certificates with neither a name margin nor a shift margin (Studies 1, 4, 8, 10 and 13 B1, and the 14-name test). Studies 15 and 17 count each distinct case once (Sections~\ref{sec:vision} and~\ref{sec:study17}). Study 14 uses its primary, technical/general log. The article's 32 pairing cases have no sign to check and are not counted (\nolinkurl{results/review_tally_by_study.json}).}\label{tab:tally-by-study}
\begin{tabular}{lrrrrr}\toprule
Study & Answers & Wrong & Abstentions & Checkable & Unsettled \\\midrule
Study 1, GPT-2 head pair & 6 & 0 & 0 & 6 & 0 \\
Study 2, IOI prompt factors & 171 & 0 & 0 & 171 & 3 \\
Study 3, GPT-2 mixed traffic & 1,089 & 8 & 79 & 1,168 & 104 \\
Study 4, Pythia-410M and 1.4B & 2,022 & 4 & 322 & 2,344 & 212 \\
Study 8, Pythia-1B & 1,089 & 1 & 91 & 1,180 & 98 \\
Study 10, Qwen2.5 base & 2,634 & 6 & 241 & 2,875 & 959 \\
Study 11, refusal direction & 56 & 0 & 0 & 56 & 0 \\
Study 12, harder tasks & 1,269 & 0 & 387 & 1,656 & 192 \\
Study 12, real ChatGPT weeks & 1,250 & 0 & 68 & 1,318 & 92 \\
Study 13 A, four dense models & 3,694 & 1 & 378 & 4,072 & 1,016 \\
Study 13 B1, new names & 22 & 0 & 0 & 22 & 2 \\
Study 13 B2, 61-name pools & 11 & 0 & 0 & 11 & 1 \\
Study 13 D, Study 2's variations & 456 & 0 & 0 & 456 & 66 \\
Study 13, certified circuits & 190 & 0 & 44 & 234 & 102 \\
Study 13, 14 names, no name margin & 182 & 27 & 0 & 182 & 178 \\
Study 14, MoE & 34 & 0 & 516 & 550 & 495 \\
Study 15, CLIP & 672 & 0 & 143 & 815 & 89 \\
Study 16, adversarial prompts & 163 & 0 & 0 & 163 & 26 \\
Study 17, fresh names & 102 & 0 & 15 & 117 & 18 \\
Audit: greater-than & 112 & 0 & 2 & 114 & 4 \\
Audit: subject-verb agreement & 63 & 0 & 0 & 63 & 0 \\
Audit: the IOI circuit & 220 & 0 & 16 & 236 & 8 \\
\midrule
Total & 15,507 & 47 & 2,302 & 17,809 & 3,665 \\
\bottomrule\end{tabular}
\end{table}

\paragraph{Log Reweighting, CircuitPERTURB's point estimate.} Log Reweighting, introduced in this paper, gives a point estimate of each claim on each day. It weights each component's per-category effects by the day's logged category shares. It uses exactly the logs of CircuitPERTURB's primary menu (in Studies 3 and 13 A, the task shares). Some splits are not on that menu: preambles, image sources and an exam question's area. For these, Log Reweighting uses the prompt set's equal split. It gives a sign every day and never abstains. Where every share is logged, its value equals the finer menu's certificate without the shift margin.
\begin{itemize}
\item \emph{Original wording, wrong answers among checkable cases.} On GPT-2 mixed traffic (Study 3) it names the wrong component on 4 of 243. On the four dense models (Study 13 A) it is wrong on 4 of 807, all on GPT-2. On the harder tasks it is wrong on 5 of 1,488: 0, 3 and 2 at 0.5B, 1.5B and 7B. On CLIP it is wrong on 3 of 815, all on ViT-L-14. On the real ChatGPT weeks, each claim-week (one claim in one week) is scored over the labels' whole error range. On the claim-weeks the audit decides, Log Reweighting is never wrong. On the claim-weeks it cannot decide, Log Reweighting is wrong at some mix of the range in 0, 10 and 15 claim-weeks at 0.5B, 1.5B and 7B. CircuitPERTURB abstains on each of them.
\item \emph{Held-out wording.} On GPT-2 mixed traffic (Study 3) it is wrong on 11 of 235. On the four dense models it is wrong on 12 of 810: 5 on GPT-2 and 7 on Qwen2.5-7B.
\item \emph{CircuitPERTURB, given the same counts.} It abstains on all 16 cases (one pair on one day) on which Log Reweighting is wrong in the original wording. It abstains on all 23 such cases in the held-out wording. It still answers 68--97\% of each model's checkable cases in the original wording (88--100\% on the real weeks). On the finer menu, which also logs preambles, CircuitPERTURB answers more cases. There it is wrong on 9 of the cases on which Log Reweighting is wrong. All 9 are among its wrong signs listed above.
\end{itemize}

\section{Every Preregistered Prediction and Its Outcome}\label{sec:prereg-status}

The nineteen preregistered studies and audits are Studies 1--4 and 6--17 and the audits of three published claims: greater-than, subject-verb agreement and the indirect-object circuit. Study 3's two head-to-head phases are counted under it. In the table, ``Held'' means that every tested part of a prediction holds. Where only some parts or cases hold, the outcome says where the prediction held and where it did not, with counts. Where a prediction's main claim does not hold, the outcome states what was found instead. ``Partly'' means that no tested part fails, but some part could not be tested. ``Reported'' marks an endpoint that the preregistration lists without a prediction. Two kinds of work were not preregistered: the planner's study on small trained transformers (Section~\ref{sec:showcases}) and later computations that the text labels exploratory. The paper does not use the leave-one-out guard, which drops one name, item or chunk and recomputes the certificate. Every prediction about the guard is in the online supplement with its outcome. These are all of the predictions of Studies 5 and 8, Study 10 P7, Study 12 P5, Study 13 P7, P9, N1 and N2, Study 14 P5 (the guard over text chunks), Study 15 V5 and Study 17 P3. So the table has no row for Study 8. Study 8's certificates are in Table~\ref{tab:tally-by-study}.

{\footnotesize
\begin{longtable}{@{}>{\raggedright\arraybackslash}p{2.9cm}>{\raggedright\arraybackslash}p{4.2cm}>{\raggedright\arraybackslash}p{1.9cm}>{\raggedright\arraybackslash}p{4.3cm}@{}}
\toprule
Study (model) & Prediction & Outcome & Note \\\midrule\endhead
Study 1: head 9.9 against 10.0 (GPT-2 Small) & Validation protocol with fixed quality gates. No numbered predictions & Gates passed & Agrees with direct ablation in all six cases (two wordings, three mixes each). A certificate from the original 160-prompt source abstains, as amendment 2 stated before any data \\\midrule
Study 2: IOI head pairs, three prompt factors (GPT-2 Small) & At least one selected pair's ranking depends on the prompt mix & Every ranking is stable across the three prompt factors & No pair reached the 0.05 selection threshold; the largest flip strength among the 325 pairs is 0.0019 \\
 & Control pair 9.9 against 10.0, 29 targets & Reported & All answers agree with the audit: 29 in the original wording and 28 in the held-out wording, under each of three logs (171 answers) \\\midrule
Study 3: mixed traffic (GPT-2 Small) & (a) A selected pair's ranking flips between task mixes & Held & All 5 selected pairs flip \\
 & (b) One set of per-category effects costs fewer forward passes than a direct audit of each deployment & Held for 3 of 5 pairs & Cheaper for 3 of the 5 pairs, not for the other 2 \\
 & (c) No wrong sign on checkable cases in the original wording & 452 of 453 right; the one wrong answer is a near-tie & Over both logs: 0 wrong of 217 from task shares, 1 of 236 from task and preamble shares. The near-tie's certified range, $[-0.024,-0.0004]$, ends 0.0004 below zero \\
 & (d) Near a crossing, CircuitPERTURB abstains or names the statistic to log. Direct audits need over 320 prompts & Held in 13 of 14 cases & The 320-prompt part cannot be tested (pool limit 128) \\
 & Held-out wording, count-only certificates and the planner & Reported & 7 wrong in the held-out wording. Count-only certificates: 0 wrong \\\midrule
Study 4: a second family (Pythia-410M, 1.4B) & Studies 1 and 3 reproduce in kind & Held on mixed traffic; not on new names at 1.4B or on cost at 410M & The name-mover certificate fails on new names at 1.4B, where it rests on one name. On mixed traffic, the selected rankings flip with the mix, with 0 wrong. No cost saving at 410M \\\midrule
Study 6: clean--corrupted pairing (GPT-2 Small) & (a) The cycle test shows that the pairing matters, and the matched pairing (each corrupted prompt with its own clean prompt) sits near the maximum & Held for 9.9, not 10.0 & For 10.0, the matched pairing sits 0.34--0.47 of the range's width below the maximum, against a threshold of 0.10 \\
 & (b) Name-matched clean prompts shrink 9.9's range over pairings to at most 25\% & Held & 8.3--9.5\% \\
 & (c) 9.9 matters more than 10.0 under every name-matched pairing & Held & $[+0.28,+0.37]$ \\
 & (d) Controls & Held & -- \\\midrule
Study 7: first order (GPT-2 Small) & (a) At least 80\% of signs right; correlation at least 0.7 & Held & Share of signs right 0.91--0.97; correlation 0.965--0.996 \\
 & (b) Gradients reproduce all pairing verdicts & Held & 48 of 48 \\
 & (c) The error grows with patch size & First order's error does not grow with the size of the patch; adding the second-order term lowers it & Spearman correlation from $-0.19$ to $+0.04$. The error bound caps the error but does not predict it (Table~\ref{tab:first-order}) \\
 & (d) The error is larger on probabilities than on logits & Held & -- \\\midrule
Study 9: link and second order (GPT-2 Small) & (a) Expanding through the link (the logit, then the sigmoid) leaves at most half of first order's probability error and keeps all pairing verdicts & Held for 10.0, not 9.9 & For 9.9 the link leaves 0.66--0.77 of the error, and 47 of the 48 verdicts are kept \\
 & (b) Second order lowers the logit error & Held & -- \\
 & (c) The error grows with the curvature-weighted patch size & First order's error does not grow with this size either; adding the second-order term lowers it & Spearman correlation 0.04--0.19. Second order computes each patch's curvature term (Table~\ref{tab:first-order}) \\\midrule
Study 10: Qwen2.5 base (0.5B, 1.5B, 7B) & P1: counts alone certify half the days, with 0 wrong & Held & 85\%, 81\% and 80\% of random days (0.5B, 1.5B, 7B), none wrong \\
 & P2: 0 wrong, and the prompt-set average gives wrong answers & Held & -- \\
 & P3: CircuitPERTURB decides cases that direct audits cannot & Held (reported) & 52, 49 and 45 cases (0.5B, 1.5B, 7B) \\
 & P4: the gradient route is cheaper & Held by design (GPU-seconds not reported) & 96 against 1,152 passes \\
 & P5: the two common pairing rules (own clean prompt, random) give values of $d$ that differ by more than 0.01, and name-matched clean prompts certify the sign & Held at 0.5B and 7B, not 1.5B & The gap part holds at every size, and the name-matched part at 0.5B and 7B. At 1.5B, one category's name-matched range is $[-0.083,+0.065]$ \\
 & P6: first order follows the pairing effects & Held & -- \\\midrule
Study 11: refusal direction (Qwen2.5-7B-Instruct) & Q1--Q4: the claim replicates; 0 wrong; counts alone certify; cheaper than direct audits & All held & -- \\\midrule
Study 3, head to head, phase 1 (GPT-2 Small) & (1) Existing methods that always give a sign are wrong on every checkable day whose audited sign is opposite to their prompt-set sign & Held (by construction) & Wrong on 97, 106 and 106 of 243 checkable cases (prompt-set average, attribution patching, EAP-IG; original wording) \\
 & (2) CIF certifies most pairs and agrees with the prompt-set average's sign & Held & 5 of 6 pairs; CIF gives no answer on 9.1 against 9.9. Wrong on 74 of 197 certified cases (one pair on one day) in the original wording, and on 72 of 186 in the held-out wording \\
 & (3) EAP-IG agrees with the prompt-set average's sign on at least 4 of 6 pairs & Held & 5 of 6 \\
 & (4) EAP-IG's sign for $d$ changes between the standard and the random pairing & Held & 4 of 4 \\\midrule
Study 3, head to head, phase 2: certified circuits (GPT-2 Small) & (1) The certified circuit is not sufficient on mixes with many prompts in the second name order & Held & Not sufficient on 40 of 50 mixes \\
 & (2) CircuitPERTURB gives no wrong answer & Held & 42 right, 5 abstentions \\
 & (3) Consistency check, not a prediction: all methods agree on targets with one name order & Reported: CircuitPERTURB abstains on both & The lower ends of its ranges, $-0.050$ and $-0.057$, reach the $-0.05$ threshold \\\midrule
Study 12: harder tasks (Qwen2.5-Instruct) & P1: at 7B, counts alone certify 25 of 50 days for every pair & Out of reach for 4 pairs even with exact logs; the other 6 reach it, none wrong & 4 pairs reach 25 days at 10,000 requests and 6 at 100,000. Exact logged shares decide 18--22 days for the other 4, so no number of requests could reach the bar (exploratory) \\
 & P2: no wrong CircuitPERTURB answer at any size, and the prompt-set average is wrong on at least one day for every pair whose flip is confirmed & Held & -- \\
 & P3: at 7B, at least five selected pairs reverse their ranking between two tasks by at least 0.10 on fresh prompts & Held & -- \\
 & P4: the strongest flip between the two anchor tasks is confirmed at 7B and is no weaker than at 0.5B & Held & -- \\
 & Note & Amended before scoring & The labeler for real traffic was replaced after the first one failed its quality check \\\midrule
Study 13: four dense models (GPT-2; Qwen2.5-Instruct) & P1: counts alone certify at least half of the 50 random days, with 0 wrong & Held on all four models & -- \\
 & P2: no wrong certificate in the original wording, and the prompt-set average is wrong on at least one day on every model where a pair flips & Held on all four models & -- \\
 & P6: first order tracks the pairing interactions (correlation at least 0.9) and reaches at least 90\% of the pairing verdicts. Second order lowers the logit error & Held on all four models & -- \\
 & P10: on every Instruct model, second order through the sigmoid lowers first order's probability error & Held & -- \\
 & P3: CircuitPERTURB decides cases that direct audits cannot & Held & 49, 50, 49 and 28 (GPT-2, 0.5B, 1.5B, 7B), none wrong \\
 & P4: the gradient route is cheaper & Held by design & 96 against 1,152 passes \\
 & P5: the pairing prediction & Held on GPT-2, 1.5B and 7B, not 0.5B & At 0.5B neither part holds: the gap is 0.005 in one category, and two name-matched ranges contain zero \\
 & P8: names treated as part of the distribution (GPT-2) & Held under amendment 12's overlap test & The certificate contains the audit mean at 1 of 3 mixes. Qwen2.5 reported, underpowered \\
 & Amendment 1 (existing methods), Part D & Reported & -- \\
 & Amendment 3, certified circuits: phase 2's prediction (1) & Held at 1.5B and 7B, not 0.5B & At 0.5B the audit decides 5 of 56 mixes, all within the threshold \\
 & Amendment 3: phase 2's prediction (2) & Held at all three sizes & -- \\
 & Amendment 3: phase 2's check (3) & Reported & On the three targets in the circuit's own name order, the audit cannot decide at 0.5B. The circuit is not sufficient on all three at 1.5B and on two at 7B (plain prompts cannot be checked) \\
 & Part E: the refusal direction at 0.5B and 1.5B & Not run & -- \\\midrule
Study 14: MoE LLMs (OLMoE-1B-7B, Qwen1.5-MoE-A2.7B) & P1: no wrong CircuitPERTURB answer & Held & 0 wrong of 29 and 5 answers on OLMoE and Qwen1.5-MoE (306 and 244 checkable cases, one pair on one day) \\
 & P2: the audit confirms at least half the selected swaps & Held & 7 of 10 on OLMoE; 5 of 9 on Qwen1.5-MoE \\
 & P3: for every confirmed swap, existing methods are wrong on some day & Held on Qwen1.5-MoE and for the prompt-set average; not for routing counts on 4 of OLMoE's 7 swaps & On OLMoE, the prompt-set average is wrong for all 7 confirmed swaps, and routing counts are right every day for 4 of them \\
 & P4: counts alone decide half the days for half the pairs & With the five domain shares, counts decide 190 of 500 and 104 of 450 pair-days, none wrong; with technical and general shares only, 24 and 0 & The preregistered log records only technical and general shares \\
 & O1: OLMoE's unused experts can be removed & Held & 15 of 15 tests \\
 & O2: OLMoE's most-used expert is the specialist & Held in 11 of 12 tests & The exception: expert 17, GitHub's most-used expert at layer 15, matters most for arXiv \\
 & O3: OLMoE's claim of ``little redundancy'' fails at layers 0 and 15 & Held & It also fails at layer 7 (no prediction) \\\midrule
Study 15: CLIP (ViT-L-14, ViT-B-16) & V1: no wrong CircuitPERTURB answer at either size & Held & -- \\
 & V2: at each size, at least half of the selected pairs reverse beyond $\pm0.10$ on fresh images & Held & -- \\
 & V3: for every confirmed swap, the image-set average is wrong on at least one day & Held & -- \\
 & V4: from 10,000 logged requests, counts alone decide at least half of the 50 random days for at least half of the pairs, with 0 wrong & Held & -- \\
 & G1: on ViT-L-14, the Counting head L23.H10 restores more than every other named head on count questions & Held & -- \\
 & G2: on shape questions, the Shapes head L22.H1 restores more than the Colors head L22.H11 & Held & -- \\
 & G3: on photographed colors (Visual Genome), the Colors head's restoration is positive and exceeds the Shapes head's & Held & -- \\\midrule
Study 16: adversarial traffic (GPT-2 Small) & A1: no wrong CircuitPERTURB answer on any checkable day, under either log and for every claim & Held & -- \\
 & A2: for both of head 9.9's margins (over head 10.0 and over MLP~9), the clean prompt set's answer that the margin clears 0.10 is wrong on at least one checkable day & Held & -- \\
 & A2b: for each margin, on at least one of those days, CircuitPERTURB with the full log certifies that the margin falls below 0.10 & Held & -- \\
 & A3: for the behavior claim (the correct name is preferred on at least 90\% of requests), CircuitPERTURB abstains under the coarse log on at least one day that the full log decides, because name order decides it & Held & -- \\\midrule
Study 17: fresh names (Qwen2.5-Instruct, 0.5B, 1.5B, 7B) & P1: no certified answer has the wrong sign & Held (0 wrong of 102) & On valid audit intervals. The locked score counted 1 wrong at 7B, where a uniform-mixture interval collapsed because the audit rows were stored by category; on a valid interval the audit cannot decide that case (Section~\ref{sec:study17}) \\
 & P2: for the top two name movers, the audit interval overlaps the certificate & Held & At every mixture and size \\\midrule
Audit: greater-than (GPT-2 Small) & MLPs 9 and 10 matter more than head 9.1 on the main template & Partly & Held in the 10--98 year band. The audit cannot decide the 02--09 band \\
 & The circuit keeps under 80\% of the model's probability difference on mixes with many year-sequence prompts & Held & -- \\
 & No wrong CircuitPERTURB answer & Held & -- \\\midrule
Audit: subject-verb agreement (GPT-2 Small) & Layer 6 matters most on the sentence structures the paper measured & Not under patching (0 of 63 targets) & By the authors' circuit probing (exploratory re-test), the claim holds when a noun separates subject and verb \\
 & Where subject and verb are adjacent (simple and within-clause structures), another layer may matter most. A design-time reading & Held & Layer 6 matters most in none of these four categories \\
 & No wrong CircuitPERTURB answer & Held & 63 of 63 right \\\midrule
Audit: the IOI circuit (GPT-2 Small) & No wrong CircuitPERTURB answer & Held & -- \\
 & Published values reproduce on the authors' mix & Three of four reproduce; the knockout drop is smaller than published & Knockout drop 0.5\% against 5\%: the backup is stronger than published \\
\bottomrule
\end{longtable}}